%% file: main.tex
\ifdefined\pdfminorversion
\fi
\PassOptionsToPackage{pdfversion=1.7}{hyperref}
\documentclass[10pt,letterpaper]{style}
\input{preamble}
\input{metadata}
\title{\ReportTitle}
\author{\ReportAuthorNames}
\affiliation{\ReportAffiliation}
\abstract{\input{sections/abstract}}
\checkdata[Project Page]{\ReportResourceURL{\ReportProjectPageURL}}
\checkdata[Code]{\ReportResourceURL{\ReportCodeURL}}
\checkdata[Weights]{\ReportResourceURL{\ReportWeightsURL}}
\titleteaser{\input{sections/benchmark_overview}}
\begin{document}
\maketitle
\clearpage
\savegeometry{reportbody}
\newgeometry{top=7mm,bottom=20mm,left=13mm,right=13mm,footskip=15.77362pt}
\blfootnote{\ReportContributionNote}
\input{sections/teaser}
\loadgeometry{reportbody}
\input{sections/introduction}
\input{sections/related_work}
\input{sections/method}
\input{sections/experiments}
\input{sections/semantic_comparison}
\input{sections/limitations}
\input{sections/conclusion}
\FloatBarrier
\bibliographystyle{plainnat}
\begingroup
\setlength{\bibsep}{1.5pt plus 0.5pt}
\bibliography{references,benchmark_references}
\endgroup
\appendix
\input{sections/appendix}

\end{document}

%% file: preamble.tex
\usepackage{amsmath,amssymb,booktabs,multirow,tabularx,graphicx}
\usepackage{longtable}
\DeclareCaptionFont{reporttable}{\fontsize{8.5}{10}\selectfont}
\usepackage{enumitem,needspace}
\ifPDFTeX\usepackage{lmodern}\fi
\newcommand{\model}{WeGen2}

\setlist[itemize]{leftmargin=*,nosep}
\newlength{\wegencomparisonwidth}
\newlength{\wegenteaserwidth}
\newcommand{\platescale}{\fpeval{\unitlength/(1bp)}}
\newcommand\blfootnote[1]{%
  \begingroup\renewcommand\thefootnote{}%
  \begin{NoHyper}\footnotetext{#1}\end{NoHyper}\endgroup}

\renewcommand{\TableTextBold}[1]{{\sffamily\bfseries #1}}

%% file: metadata.tex
\newcommand{\ReportTitle}{WeGen2: Native Pixel-Space Modeling for Unified Multimodal Creation}
\newcommand{\ReportAuthorNames}{%
Shaobin Zhuang\textsuperscript{1,*},\quad%
Zhipeng Huang\textsuperscript{3,*},\quad
Canmiao Fu\textsuperscript{3,\ensuremath{\dagger}},\quad
Xiaoqiang Zhou\textsuperscript{3},\\[5pt]
Hao Lu\textsuperscript{3},\quad 
Ying Zhang\textsuperscript{3},\quad
Chen Li\textsuperscript{3,\ensuremath{\ddagger}},\quad 
Jing LYU\textsuperscript{3},\quad
Yali Wang\textsuperscript{2,\ensuremath{\ddagger}}}
\newcommand{\ReportAffiliation}{%
\textsuperscript{1}SJTU \quad%
\textsuperscript{2}MMLab @ SIAT\quad
\textsuperscript{3}WeChat Vision, Tencent Inc.}
\newcommand{\ReportContributionNote}{\fontsize{7.3}{8.5}\selectfont%
\textsuperscript{*}Equal contribution.\enspace
\textsuperscript{\ensuremath{\dagger}}Project leader.\enspace
\textsuperscript{\ensuremath{\ddagger}}Corresponding authors.\enspace
}
\hypersetup{
  pdftitle={WeGen2: Native Pixel-Space Modeling for Unified Multimodal Creation},
  pdfauthor={Shaobin Zhuang, Zhipeng Huang, Canmiao Fu, Xiaoqiang Zhou, Hao Lu, Ying Zhang, Chen Li, Jing LYU, Yali Wang},
  pdfsubject={Native pixel-space unified multimodal creation},
  pdfkeywords={unified multimodal models, pixel-space generation, image editing, mixture of experts}
}

\newcommand{\ReportProjectPageURL}{https://wechatcv.github.io/WeGen2/}%
\newcommand{\ReportCodeURL}{https://github.com/WeChatCV/WeGen2}%
\newcommand{\ReportWeightsURL}{https://huggingface.co/GrayShine/WeGen2}%
\newcommand{\ReportResourceURL}[1]{%
  \expandafter\ifstrempty\expandafter{#1}{}{\expandafter\url\expandafter{#1}}}

%% file: sections/abstract.tex
We present \model{},
a native unified foundation model for multimodal creation with text, images, and their involving context.
To address complex creation scenarios in practice,
we systematically design \model{} with flexible model structure and concise training paradigm.
First,
we develop an Asymmetrical Mixture-of-Transformer (A-MoT),
which unifies understanding and generation in a native pixel-space architecture.
For the first time to our best knowledge,
it tails attention residuals transformer into MoT,
via asymmetrical attention and expert design for understanding and generation branches respectively.
Such distinct adaptation integrate power from both model structures,
allowing our \model{} to alleviate task conflict as well as lift model capacity for complex creation.
Second,
we introduce a Progressive Heterogeneous Training (PHT) paradigm,
which optimizes A-MoT with heterogeneous task types and progressive visual resolutions via compositional training stages of alignment and creation.
Such multi-granular optimization effectively boost our \model{} for diversified creation.
With 61B total / 7B activated parameters,
our \model{} achieves the top-tier performance on 11 generation/editing benchmarks,
and shows elaborate creation capacity on various challenging commercial applications.

%% file: sections/benchmark_overview.tex
\begin{minipage}{\linewidth}
\captionsetup{hypcap=false,font=footnotesize,skip=3pt}
\centering
\includegraphics[width=\linewidth,draft=false]{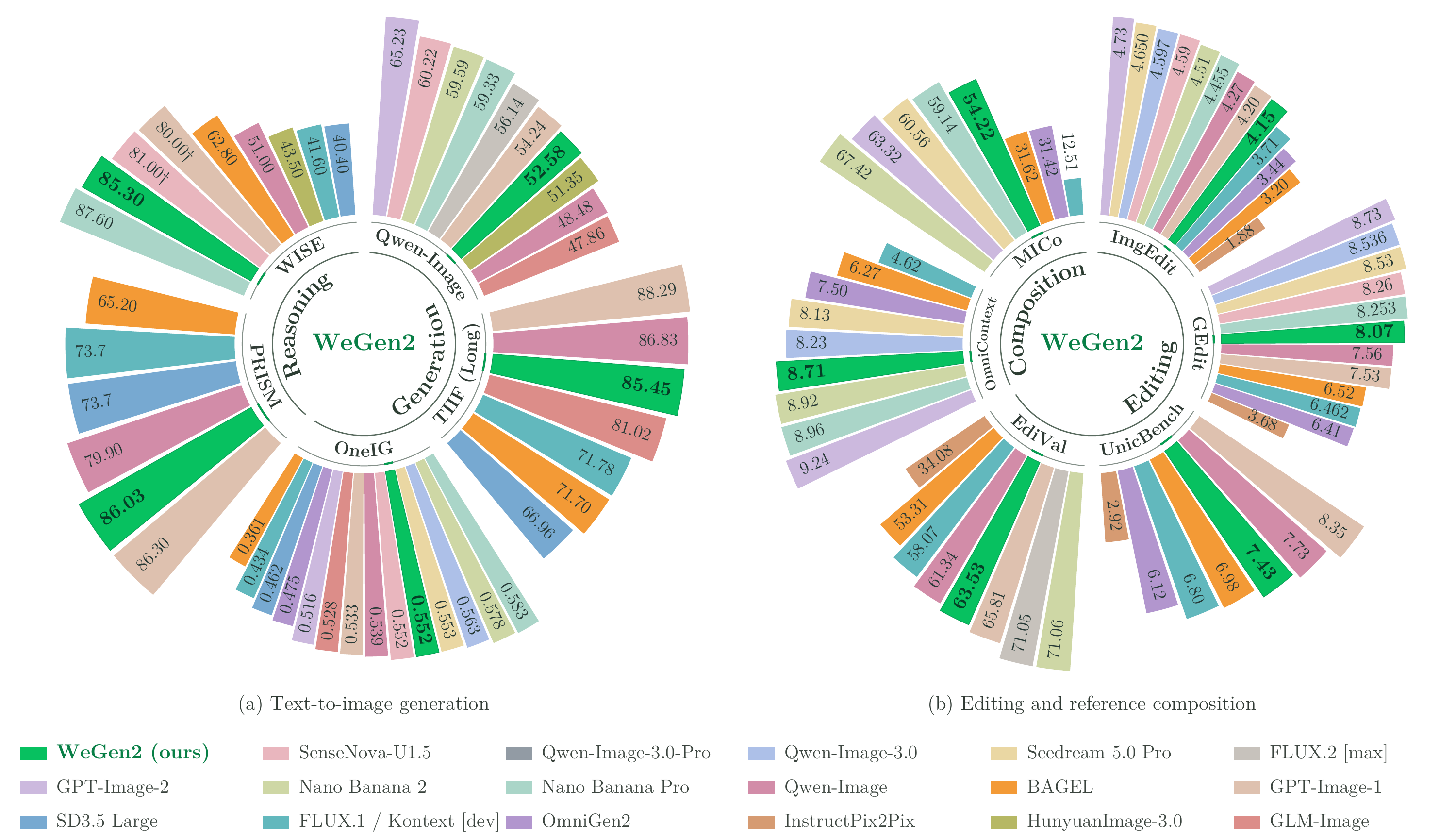}
\captionof{figure}{\textbf{Top-tier results across generation, editing, and composition.}}
\label{fig:benchmark-overview}
\end{minipage}
\par

%% file: sections/teaser.tex
\noindent\begin{minipage}[b]{\textwidth}
\centering\captionsetup{hypcap=false,skip=3pt}
\input{figures/teaser.tex}

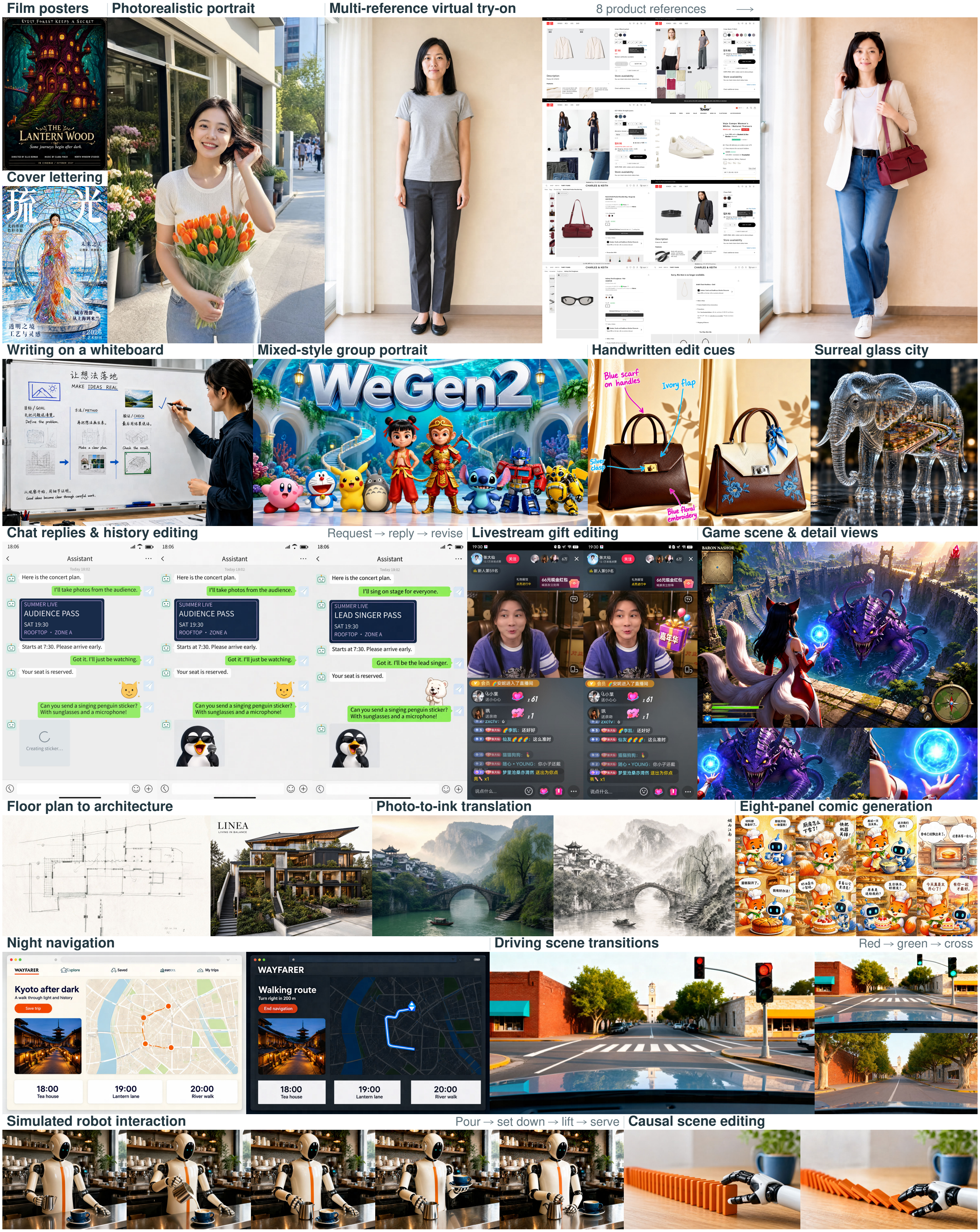
\captionof{figure}{Visual generation and editing with WeGen2: mixed-style portraits, chat editing, and architectural visualization.}
\label{fig:teaser}
\end{minipage}\par

%% file: figures/teaser.tex
\setlength{\wegenteaserwidth}{\linewidth}
\begin{minipage}{\wegenteaserwidth}
\input{figures/figure02/layout.tex}
\end{minipage}

%% file: figures/figure02/layout.tex
\begingroup%
\setlength{\unitlength}{\dimexpr\linewidth/1000\relax}%
\begin{picture}(1000.00000000,1259.24323952)%
\put(0,0){\includegraphics[scale=\platescale]{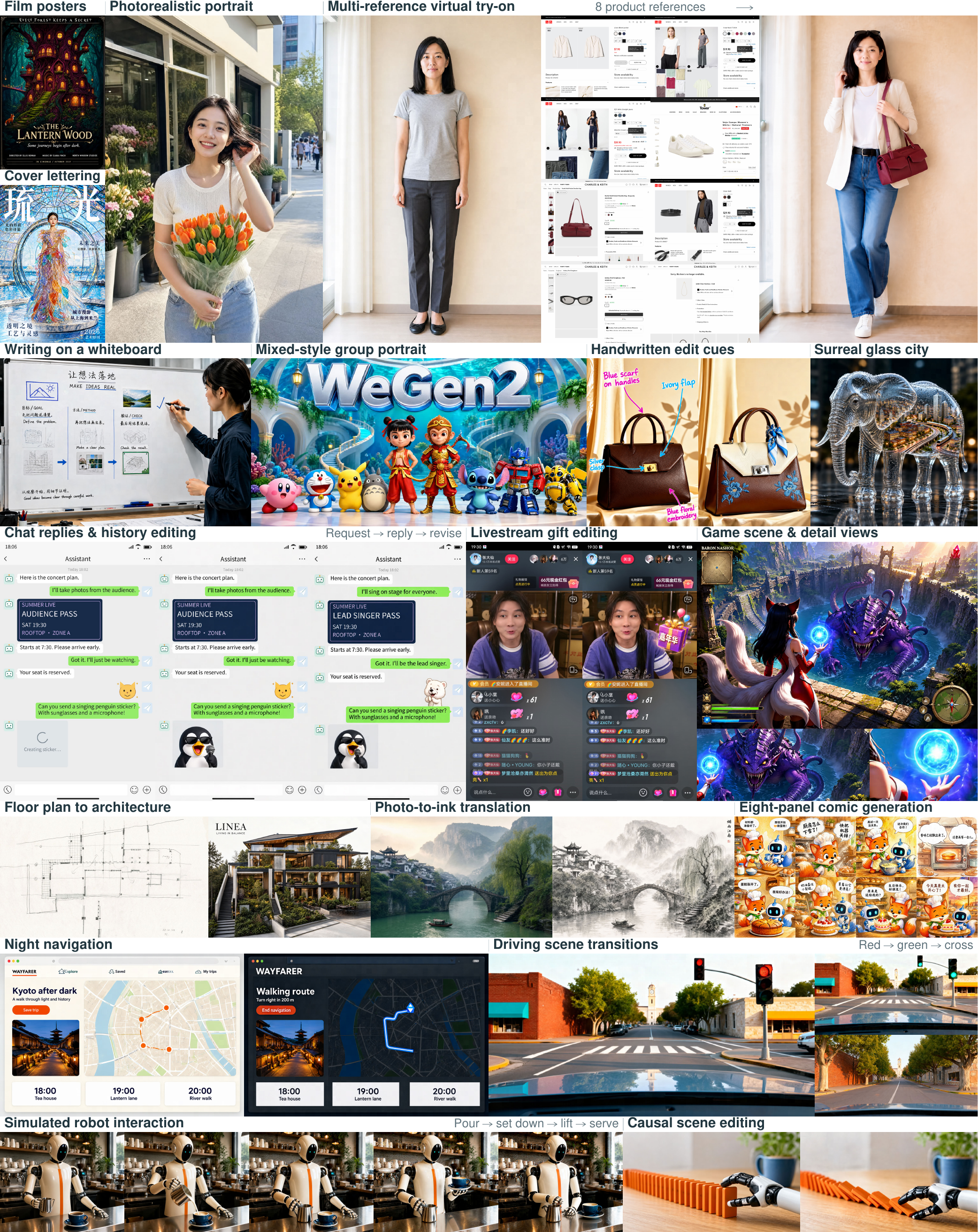}}%
\end{picture}%
\endgroup%

%% file: sections/introduction.tex
\section{Introduction}
\label{sec:intro}

\begingroup\tolerance=2000\emergencystretch=1em
Visual creation is an important problem which has great potential on various application such as social network, e-commerce, art design, game, etc.
Recent years have witnessed substantial progress in this field,
with fast development of diffusion-based generation models \cite{ldm,sdxl,sd3,flux,qwenimage,dalle2,imagen3,seedream3}.
However,
these diffusion models are good at generating high-fidelity visual content yet struggle to understand intricate and compositional instructions for complex creation.
\par\endgroup

To bridge this gap,
unified multimodal models have emerged with joint support of understanding and generation.
The early solution is to add extra generation module on top of vision-language model~\cite{dreamllm,seedx}. %
However,
such combination usually leads to optimization conflict between high-level understanding and low-level generation.
To alleviate this problem,
Mixture-of-Transformers (MoT) has been proposed~\cite{mot,bagel}, %
where
understanding and generation have their own branches,
and achieve unification via joint attention.
However,
most existing MoT models often face two main problems.
(1) \textbf{Inconsistent Encoder}.
They understand images via vision encoder,
while
they generate images via variational autoencoder.
Such inconsistency inherently breaks unification over various multimodal tasks~\cite{sensenova}.  %
(2) \textbf{Inflexible Transformer}.
Most MoT models leverage the classical transformers for both understanding and generation.
On one hand,
standard residual connections sum earlier layer outputs with fixed weights, without content-aware selection across depth~\cite{attnres}. %
On the other hand,
the same transformers in both branches ignore distinct task preference of understanding and generation.
Hence,
two problems above raise a natural question.
\textit{Can we unify understanding and generation in a native pixel space,
while retaining unique inductive biases required by each task?}

To answer this question,
we introduce \model{},
a native unified foundation model for multimodal creation.
It is an encoder-free native model,
by learning directly from pixels and words.
Hence,
it naturally inherits representation unification from native models~\cite{sensenova}. %
But different from prior works,
we develop an Asymmetrical MoT (A-MoT) architecture for boosting task flexibility.
Specifically,
we introduce transformer with attention residuals \cite{attnres} for each branch of MoT.
To our best knowledge,
this is the first work to adapt this design in the native unified multimodal MoT model.
Equipped with it,
our model flexibly enables selective reuse of multi-granular semantics in the attention for complex creation.
In particular,
there are two core adaption designs.
First,
we introduce an Asymmetrical Attention Residuals (A-AttnRes).
Different from understanding branch,
we leverage noisy-interrupted images and timesteps as extra input to attention residuals in the generation branch.
Via such asymmetrical manner,
our model adaptively captures different preferred patterns of understanding and generation,
while maintaining a unified representation space.
Second,
we introduce an Asymmetrical Mixture-of-Experts (A-MoE).
The reason is that,
the original MoE often learns redundant expert patterns in the transformer \cite{deepseekmoe}.
This problem can be even worse in our case,
due to two-branch MoT structure with complex multimodal interaction.
Hence,
inspired by \cite{deepseekmoe},
we adapt asymmetrical expert assignment in two branches of our model,
where
we set an always-active shared expert and learn the routing from the rest ones,
enhancing expert effectiveness for both understanding and generation.

To lift scaling capacity of our A-MoT structure,
we further introduce a Progressive Heterogeneous Training (PHT) paradigm.
Specifically,
there are two core training stages.
The first stage is alignment,
where
we choose text, vision, multimodal tasks to endow our model with  fundamental alignment capability.
The second stage is creation,
where
we incorporate diverse creation tasks and increase the input resolution gradually towards elaborate and complex creation.

\begingroup\tolerance=2000\emergencystretch=1em
Trained on approximately 4.65T tokens, \model{} has 61B total parameters and 7B active per generation token. It achieves top-tier performance across 11 generation and editing benchmarks (\cref{fig:benchmark-overview}).
On English PRISM-Bench, it surpasses Qwen-Image by 6.13 points for complex instructions; on MICo-Bench, it exceeds UniCustom by 12.51 points for multi-image composition.
Beyond benchmarks, it rewrites chat messages, renders architectural sketches realistically, and edits scenes across turns (\cref{fig:teaser} and Fig.~\ref{fig:gallery-sequences}).
\par\endgroup

%% file: sections/related_work.tex
\section{Related Work}
\label{sec:related}
\label{app:related}
\paragraph{Visual representations and pixel prediction.}
Latent diffusion~\cite{ldm} reduces the prediction dimensionality through a separately trained autoencoder, and DiT~\cite{dit} develops a transformer denoiser in this latent space. Representation autoencoders~\cite{rae} instead pair a pretrained representation encoder with a learned decoder to obtain semantic latents. Pixel-space approaches learn image synthesis without this intermediate representation: Simple Diffusion~\cite{simplediffusion} studies high-resolution pixel diffusion, JiT~\cite{jit} predicts clean images with large-patch transformers, and PixelDiT~\cite{pixeldit} separates patch-level semantic processing from pixel-level refinement. Our clean-pixel prediction head follows this line in a model that also learns to interpret text and visual context.

\paragraph{Native unified multimodal models.}
Chameleon~\cite{chameleon} models mixed image and text sequences autoregressively; Janus~\cite{janus} uses separate visual encoders for understanding and generation within a shared transformer. DreamLLM, SEED-X, and WeGen~\cite{dreamllm,seedx,wegen} connect multimodal language backbones to external diffusion decoders for image synthesis. Transfusion and Show-o2~\cite{transfusion,showo2} combine text autoregression with diffusion or flow matching within a transformer. Mixture-of-Transformers (MoT)~\cite{mot} separates parameters by modality under joint attention, and BAGEL~\cite{bagel} uses two transformer experts for understanding and generation. BAGEL retains distinct semantic and VAE image representations. SenseNova-U1/U1.5 and HiDream-O1-Image~\cite{sensenova,sensenova15,hidreamo1} bring visual representation learning and image synthesis into a native pixel-space backbone. \model{} uses this formulation to interpret clean context and reconstruct noisy targets.

\paragraph{Residual aggregation and expert specialization.}
Attention Residuals~\cite{attnres} learns to combine earlier representations; Block AttnRes groups layers to reduce storage. DeepSeekMoE~\cite{deepseekmoe} separates shared computation from token-routed experts to reduce duplication of common knowledge. Our A-MoT adapts these mechanisms to the different roles of understanding and generation. A-AttnRes gives the generation branch independently selectable noisy-image and timestep features alongside depth features; both branches retain depth mixing. A-MoE combines shared and routed experts per branch, with more routed computation for generation.

\paragraph{Progressive multimodal training.}
REPA~\cite{repa} supervises denoiser features with pretrained visual representations, while Video-GPT~\cite{videogpt} learns visual prediction by denoising future clips conditioned on clean history. Multimodal curricula also develop capabilities by changing data mixtures and resolution: BAGEL~\cite{bagel} stages training over interleaved data, and Qwen-Image~\cite{qwenimage} progresses from simple to complex text rendering. Our PHT brings representation alignment and history-conditioned prediction into a curriculum that jointly evolves task composition and resolution. Alignment combines text-only, visual-only, and multimodal objectives with REPA; Creation shifts the emphasis toward generation, editing, and multi-reference composition, with REPA disabled.

\paragraph{Editing, references, and visual text.}
InstructPix2Pix~\cite{instructpix2pix} formulates image editing through a source image and a textual instruction. OmniGen2~\cite{omnigen2} brings generation, editing, and in-context generation into one model, while Qwen-Image~\cite{qwenimage} develops both detailed text rendering and image editing. Multi-reference generation adds the requirement to associate each subject with the correct visual details. UniCustom~\cite{unicustom} addresses this association by fusing semantic and VAE features before language-model processing. \model{} instead processes the reference images through learned pixel modules and conditions target prediction on their joint context. Our evaluation covers instruction following, editing fidelity, and reference composition, with bilingual typography and successive edits illustrated in the qualitative results (Sec.~\ref{sec:main_comparison} and \cref{app:additional-visuals}).

%% file: sections/method.tex
\section{Method}
\label{sec:method}

\textbf{Overview.}
\model{} creates images from text, reference images, and earlier outputs in a multimodal dialogue (\cref{fig:method-overview}). It converts clean and noisy RGB inputs directly into tokens and predicts pixels without a pretrained vision encoder or VAE. Text and clean images provide context through an understanding branch; a generation branch reconstructs noisy targets. A-MoT connects the branches through joint attention and gives generation independent image and timestep residuals. A-MoE combines shared and routed experts within each branch. We next describe the architecture and training.

\begin{figure}[!htbp]
\input{sections/architecture_figure}
\end{figure}

\subsection{Asymmetrical Mixture-of-Transformers}
\label{sec:architecture}
\label{sec:conditioning}

Text uses the language model's embedding table. Separate trainable convolutions turn clean and noisy RGB images into patch tokens. Following Mixture-of-Transformers (MoT)~\cite{mot}, we send text and clean-image tokens to the understanding branch and noisy-image tokens to the generation branch. The branches have separate parameters and exchange information through joint attention. Their inputs have different roles: clean context describes what to preserve or follow, while a noisy target must be reconstructed at a given noise level. Our Asymmetrical MoT (A-MoT) gives the generation branch additional residual inputs for this reconstruction (\cref{fig:architecture}).

\begin{figure}[!t]
\captionsetup{skip=6pt}
\centering

\input{figures/method/page2.tex}
\par
\caption{\textbf{A-MoT + A-MoE.} (a) Both branches mix depth features; only generation also selects independent image and timestep residuals. Their layer-specific projections are refreshed after attention. (b) Every token uses the shared expert, while the router selects and weights the routed experts: eight for understanding and 24 for generation. Solid lines carry features; dashed lines show routing. See \cref{sec:conditioning} and Sec.~\ref{app:implementation} for source timing and initialization.}
\label{fig:architecture}
\end{figure}

\textbf{Asymmetrical Attention Residuals (A-AttnRes).}
Standard Transformer residual connections add each attention or feed-forward output to the running features with a fixed weight of one. Attention Residuals (AttnRes)~\cite{attnres} instead learns how much to reuse from earlier computations. We adapt this design to both branches of the native multimodal MoT. Each Transformer layer applies attention followed by a feed-forward network (FFN); we use $\ell$ to index these computations in order.

We use Block AttnRes, which groups consecutive layers into blocks. At each token position, attention and FFN outputs are summed within a block. Let $v_0$ be the input embedding and $v_1,\ldots,v_m$ the available block sums, including the unfinished sum in the current block. Before attention or an FFN, the understanding branch mixes them as
\begin{equation}
\begin{aligned}
 h_{\mathrm{und},\ell} &= \sum_{i=0}^{m}\alpha_{\ell,i}v_i,\\
 \alpha_{\ell,i} &= \operatorname{softmax}_{i}\!\left(w_\ell^\top\mathrm{RMSNorm}(v_i)\right).
\end{aligned}
\label{eq:attnres}
\end{equation}
The learned vector $w_\ell$ scores each available feature after RMS normalization. Softmax converts these scores into weights $\alpha_{\ell,i}$ that sum to one. The first line then forms the input $h_{\mathrm{und},\ell}$ by weighting the original, unnormalized features. Attention and FFN computations each learn their own scoring vector. After either computation, its output is added to the current block sum for subsequent computations to use.

The generation branch predicts clean pixels from a noisy image $x_t$ and its noise level $t$. At each target-image position, the noisy-image and timestep embeddings are added to form $v_0$. Applying Block AttnRes directly would give this combined embedding one weight. Yet image features describe spatial content whose reliability changes with noise, while the timestep identifies the noise level. Text and clean-image embeddings do not have this coupling: they occupy separate token positions in understanding.

We retain the combined embedding and also make the two inputs available separately: an image residual $v_{\mathrm{img}}$ from the noisy-image input module and a timestep residual $v_t$ from the timestep embedder. The generation input becomes
\begin{equation}
\begin{aligned}
 h_{\mathrm{gen},\ell}={}&\sum_{i=0}^{m}\alpha_{\ell,i}v_i
+\alpha_{\ell,\mathrm{img}}v_{\mathrm{img}}+\alpha_{\ell,t}v_t.
\end{aligned}
\label{eq:sources}
\end{equation}
The first term reuses the input embedding and accumulated block features. The other terms let the model choose separate contributions from image content and noise level. Generation has its own scoring parameters and normalizes all these weights together with one softmax, as in \cref{eq:attnres}.

The image and timestep modules produce features for each decoder layer, and layer-specific linear maps project them to the hidden dimension. Image features vary across patches; timestep features are shared within an image. After attention, the current layer's projections replace the preceding ones for the FFN (\cref{fig:architecture}). The first attention computation uses only the input embedding; Sec.~\ref{app:implementation} gives the remaining timing and initialization details. Below, $h$ denotes the mixed input to an FFN.

\begin{figure}[!t]
\captionsetup{skip=6pt}
\centering
\input{figures/method/page3.tex}
\par
\caption{\textbf{Progressive heterogeneous training.} Top: task participation (\cref{sec:training}); coloured cells mark active tasks. Resolution denotes side length for fixed aspect ratios and square-root pixel budget for variable ratios. Bottom: real training examples and their attention masks; prompts are shortened or translated. Text $T_i$, clean context $C_i$, and noisy targets $N_i$ are indexed from 0 within each task. Clean targets illustrate $N_i$ slots; $N_0$ and $C_0$ share a frame. Mask cells permit attention from query rows to key columns; special delimiters are omitted.}
\label{fig:training-schedule}
\end{figure}

\textbf{Asymmetrical Mixture-of-Experts (A-MoE).}
Sparse MoE experts can learn overlapping patterns and duplicate computation~\cite{deepseekmoe}. Following the shared-expert design in~\cite{deepseekmoe}, we equip each branch with an always-active shared expert alongside token-dependent routed experts. The shared expert handles common patterns, while the router chooses specialized computation for each token. This shared and sparse structure forms our A-MoE (\cref{fig:architecture}).

For the normalized FFN input $z=\mathrm{RMSNorm}(h)$, A-MoE computes
\begin{equation}
 f=S(z)+\sum\nolimits_{k\in\mathcal K}\pi_{k}(z)R_{k}(z),
\label{eq:moe}
\end{equation}
Here $S$ is the shared expert and $R_k$ is routed expert $k$; both are SwiGLU FFNs. A linear softmax router selects the top-$k$ experts, whose indices form $\mathcal K$. Their probabilities $\pi_k(z)$ are renormalized over this set. Every token receives the shared expert's output plus the weighted outputs of the selected experts. Understanding activates eight routed experts per token; generation activates 24.

\subsection{Progressive Heterogeneous Training}
\label{sec:training}

Progressive Heterogeneous Training (PHT) uses roughly 4.65T tokens of proprietary data in two stages (\cref{fig:training-schedule}). Alignment connects text, visual context, and pixel prediction. Creation shifts the task mixture toward generation and editing while increasing resolution.

\textbf{PHT-1: Alignment.}
The text backbone is pretrained, while the visual input modules and pixel output head learn from scratch. We first align textual, visual, and multimodal representations as resolution increases from 256 to 512 pixels. Understanding tasks include text-only prediction, image captioning, and visual question answering. Generation tasks include visual-only prediction from earlier video frames~\cite{videogpt}, text-to-image generation, and instruction-guided editing. Thus, the same branches learn to interpret clean context and predict image content under different forms of conditioning.

\paragraph{Clean-pixel prediction and flow matching.}
Let $x$ be a clean target, $\epsilon\sim\mathcal N(0,I)$ Gaussian noise, and $t\in(0,1]$ the noise level. The noisy target is $x_t=(1-t)x+t\epsilon$. Although the head predicts clean pixels $\hat x_\theta(x_t,t,c)$, training compares flow velocities:
\begin{equation}
 \hat v_\theta=\frac{x_t-\hat x_\theta(x_t,t,c)}{t},
 \qquad v^*=\epsilon-x,
 \label{eq:supp-flow}
\end{equation}
where $c$ denotes the available text and clean-image context. The flow loss measures squared error between $\hat v_\theta$ and $v^*$. A small lower bound on $t$ keeps the conversion finite near the clean endpoint. Pixel errors are reduced within target patches and over supervised target positions; clean context and padding do not become image reconstruction targets. Text cross-entropy applies only to supervised text positions. Loss normalization is fixed within each ablation group; absolute loss values from groups with different reductions are not compared.

Text targets use autoregressive cross-entropy $\mathcal L_{\mathrm{text}}$, and image targets use the pixel-space flow-matching loss $\mathcal L_{\mathrm{flow}}$~\cite{flow,rectified}. REPA~\cite{repa} guides visual feature learning through $\mathcal L_{\mathrm{REPA}}$. The weighted sequence-wise load-balancing term $\mathcal L_{\mathrm{balance}}$~\cite{deepseekv3} encourages balanced use of routed experts within each sequence. Together, these give the Alignment objective
\begin{equation}
 \mathcal L=\mathcal L_{\mathrm{text}}+\mathcal L_{\mathrm{flow}}
 +\mathcal L_{\mathrm{REPA}}+\mathcal L_{\mathrm{balance}}.
\label{eq:joint}
\end{equation}
REPA aligns intermediate generation features with spatially corresponding clean-target features from a frozen DINOv3 teacher~\cite{dinov3}, through a learned projector and a cosine-similarity loss. The projector and backbone receive gradients; the teacher remains fixed. REPA remains active throughout Alignment and is disabled when Creation begins. Neither the teacher nor the projector is used at inference. Further implementation details appear in \cref{app:implementation}.

\textbf{PHT-2: Creation.}
Creation begins at 512 pixels. We remove text-only and visual-only prediction, and add multi-reference composition so the model learns to combine appearance and identity cues from several images. The remaining understanding, generation, and editing tasks continue. We then introduce variable aspect ratios with a $512^2$-pixel budget and increase this budget to $1024^2$ to learn finer visual detail. In the final SFT stage at $1024^2$, we remove understanding tasks and focus on generation, editing, and multi-reference composition to refine instruction following and image quality. REPA is disabled when Creation begins; training retains the other applicable terms in \cref{eq:joint}.

\textbf{Prediction Pattern of Tasks.}
Attention masks determine which context each prediction can use (\cref{fig:training-schedule}). Text-only prediction uses causal attention. For captioning and visual question answering, clean-image tokens attend bidirectionally within their image, and each response token can access the image, the prompt, and earlier response tokens.

For visual-only prediction, each noisy frame attends within itself and to earlier clean frames, following Video-GPT~\cite{videogpt}. This makes frame prediction causal across time while allowing bidirectional attention within the target frame. Text-to-image generation uses the same bidirectional attention within a noisy image and conditions on preceding text. Editing additionally provides the source image; multi-reference composition provides all reference images. Both retain the instruction as context. In each case, the target is predicted from the context available before it. Inference procedures: Sec.~\ref{app:prompts}.

%% file: sections/architecture_figure.tex
\begin{minipage}{\textwidth}
\captionsetup{hypcap=false,skip=6pt}
\centering

\input{figures/method/page1.tex}
\par
\captionof{figure}{\textbf{WeGen2 overview.} Text and clean-image tokens enter understanding; noisy-image tokens and a timestep enter generation. Joint attention connects the branches, each with AttnRes and A-MoE. Generation additionally uses independent image and timestep residuals (amber). Patch grids are schematic; stacked blocks indicate repeated layers. Mug images show a model-generated edit.}
\label{fig:method-overview}
\end{minipage}

%% file: figures/method/page2.tex
\begingroup%
\setlength{\unitlength}{\dimexpr\linewidth/1000\relax}%
\begin{picture}(1000,605.26312458)%
\put(0,0){\includegraphics[page=2,width=1000\unitlength]{figures/method/vector_layers.pdf}}%
\end{picture}%
\endgroup%

%% file: figures/method/page3.tex
\includegraphics[width=\linewidth]{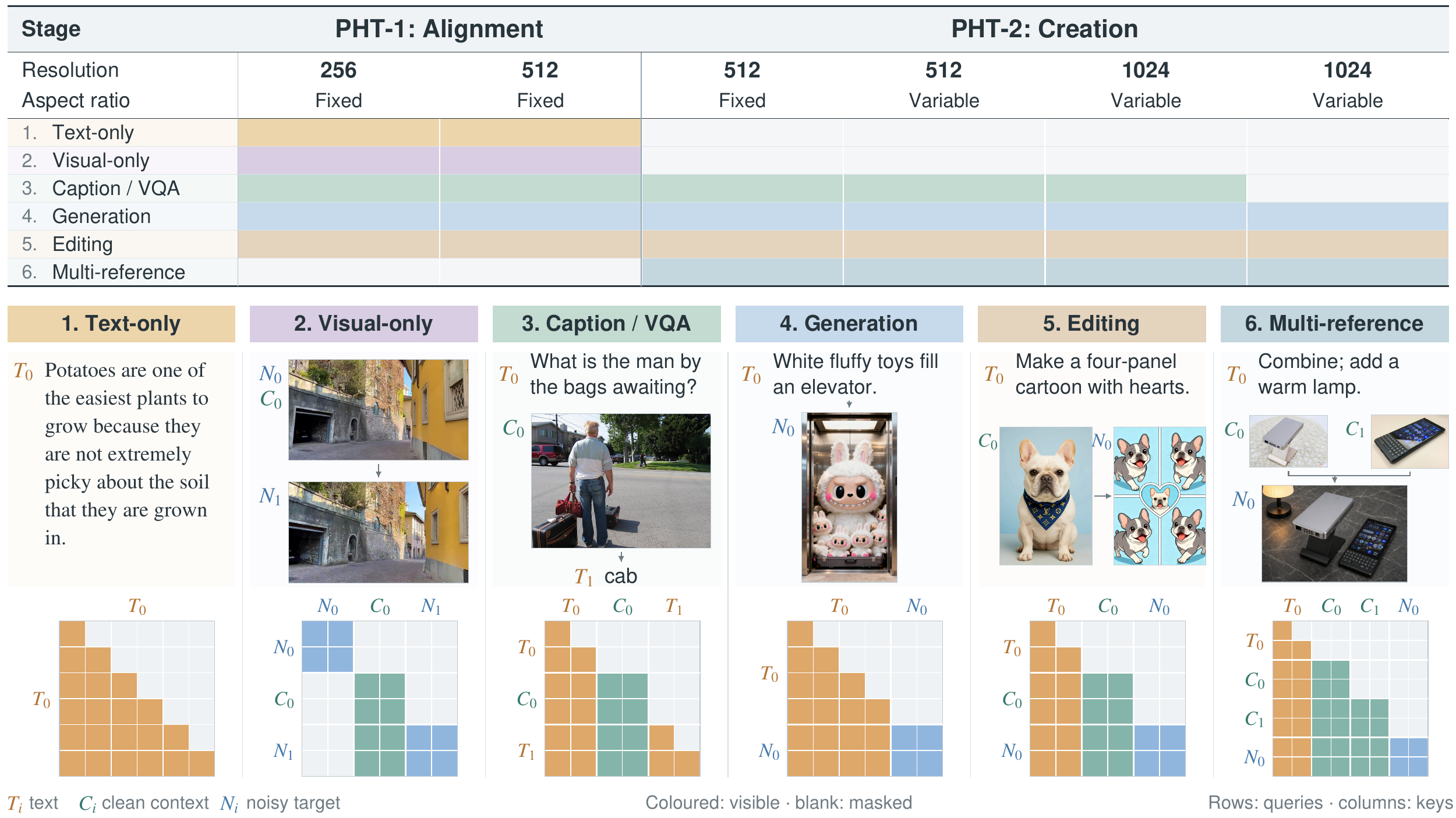}

%% file: sections/experiments.tex
\section{Experiments}
\label{sec:experiments}

\subsection{Implementation and Evaluation Setup}
\label{sec:benchmark_judges}
We initialize the understanding branch of \model{} from the pretrained Qwen3-VL text backbone~\cite{qwen3vl} and copy its weights to the generation branch. Separate patchify layers for clean/noisy RGB inputs and an MLP unpatchify head are trained from scratch. The model has 61B total parameters and 7B active parameters per generation token. PHT increases resolution from 256 to 512 and then 1024 pixels, with variable aspect ratios during Creation (\cref{sec:training}). REPA uses a frozen DINOv3 teacher throughout Alignment and is disabled at the start of Creation. MuonW updates routed-expert matrices, while AdamW updates the remaining parameters~\cite{muon,adamw}. We evaluate generation, editing, and reference composition using each benchmark's metrics. Our benchmark results use prompt enhancement (PE).
Full benchmark results appear in \cref{app:full_benchmarks}; benchmark-specific evaluation protocols are documented in \cref{app:benchmark_protocol}.

\input{sections/model_configuration}

\subsection{State-of-the-Art Comparison}
\label{sec:main_comparison}
As shown in \cref{fig:benchmark-overview}, \model{} achieves top-tier performance on 11 benchmarks against leading open- and closed-source models. For example, it scores 86.03 on English PRISM-Bench~\cite{prism}, compared with Qwen-Image's 79.90 for complex instructions. On WISE\_Verified~\cite{wiseleaderboard}, it reaches 85.30, above SenseNova-U1-A3B with CoT at 83.40. On the Chinese style dimension of OneIG-Bench~\cite{oneig}, its 0.470 exceeds Nano Banana 2.0's 0.461 and GPT-Image-2's 0.432. For editing, its Chinese GEdit-Bench~\cite{step1xedit} score of 8.15 is close to SenseNova-U1.5's 8.24. For multi-image composition, it obtains 54.22 on MICo-Bench~\cite{mico}, compared with UniCustom's 41.71. Full bilingual results and category breakdowns follow below.

\input{sections/benchmark_comparisons}
\input{sections/benchmark_pe_ablation}

\subsection{Ablation Studies}
\label{sec:key_ablations}
\label{app:ablations}
We test 17 designs in 38 runs on the full 61B/A7B backbone (\cref{tab:key_ablations}). The following analysis gives the comparison protocols and curves.

\input{sections/ablation_protocol}

\input{sections/key_ablation_table}

\smallskip\noindent\textbf{Input/Output Design (a--c).}
\textbf{(a)} Separate pixel encoders for clean and noisy images, together with routing clean images through understanding, improve all three metrics over a shared encoder with generation routing. These are two coupled changes. \textbf{(b)} The MLP output head has lower MSE and higher T2I similarity than a convolutional head. \textbf{(c)} An auxiliary intermediate head with internal guidance lowers both validation scores. We therefore use separate clean/noisy encoders, route clean images through understanding, and predict pixels with a single final MLP head.

\smallskip\noindent\textbf{A-MoT and A-MoE Design (d--i).}
\textbf{(d)} The standard residual baseline uses neither image residuals nor AttnRes. Adding image residuals to generation improves all three metrics; extending them to understanding gives no further gain. \textbf{(e)} Among the three residual mechanisms, attention over image and depth features gives the lowest MSE and highest editing similarity. \textbf{(f)} Adding timestep residuals and A-MoE shared experts gives the best MSE and T2I similarity, while shared experts without timestep residuals give the best editing similarity. \textbf{(g)} Increasing the number of AttnRes groups brings no gain. \textbf{(h)} More source-mixing heads improve editing but worsen MSE. \textbf{(i)} Gated attention gives no gain. We therefore adopt attention over image, timestep, and depth features in generation, with shared experts.

\smallskip\noindent\textbf{Optimization Setting (j--q).}
\textbf{(j)} DINOv3 REPA improves all three metrics over no alignment and SigLIP~2. \textbf{(k)} REPA supervision at earlier layers outperforms supervision at later layers. \textbf{(l)} Selective MuonW updates to routed experts improve MSE and editing over AdamW; applying Muon to all eligible hidden matrices retains a high MSE in the separate early control (Fig.~\ref{fig:ablation-optimizer-startup}). \textbf{(m)} A higher learning rate improves image scores but worsens text CE after an initial decrease (Fig.~\ref{fig:ablation-language}), so we retain the base rate. \textbf{(n)} Decay on the remaining AdamW parameters offers no gain. \textbf{(o)} Sphere-normalized noise offers no gain. \textbf{(p)} Expert-output penalties offer no gain. \textbf{(q)} Router penalties also offer no gain overall. We therefore adopt DINOv3 REPA at earlier layers and MuonW updates for routed experts.

\input{sections/expanded_ablations}

\subsection{Qualitative Results}
\label{app:qualitative}
\Cref{fig:teaser} shows generation, editing, and reference composition for social communication, e-commerce, games, film, and visual arts. The architectural example uses a floor-plan sketch by London Metropolitan University~\cite{londonmetunit08}. Further examples and bilingual typography: Sec.~\ref{app:additional-visuals}, Fig.~\ref{fig:typography}.

The comparison in \cref{fig:semantic-comparison} uses the same prompts and references across all displayed models. Each case shows complete frames and retains successful comparator results. These selected examples illustrate generation, editing, and reference composition; they do not estimate aggregate relative performance.

%% file: sections/model_configuration.tex
\begin{table}[!ht]
\centering\small
\caption{\textbf{Model configuration.} Active parameters count one generation-token path; a complete multimodal request can use parameters from both branches.}
\label{tab:config}
\begin{tabularx}{\linewidth}{@{}Xl@{}}\toprule
Property & Description\\\midrule
Total parameters & 61B\\
Active per generation token & 7B\\
Visual representation & Native RGB pixels\\
Backbone & A-MoT\\
Expert computation & Routed + shared\\
Routed experts per token & 8 understanding / 24 generation\\\bottomrule
\end{tabularx}
\end{table}

%% file: sections/benchmark_comparisons.tex
\subsubsection{Benchmark Coverage and Results}
\label{app:full_benchmarks}
\label{sec:benchmarks}
\Cref{tab:wegen2_results} summarizes the eleven primary benchmarks. The following tables retain the full bilingual tracks, available submetrics, and published reference scores. The additional WeGenBench evaluation appears in \cref{app:wegenbench}.

\paragraph{Evaluation conventions.}
We follow each benchmark's task definitions, scoring criteria, and aggregation. Our reported results use prompt enhancement (PE). Results without PE are reported alongside them in \cref{app:pe_ablation}.  Published reference scores retain their source-specific generation and evaluation settings. Missing results remain unreported; scores are not transferred across model versions or language tracks.

\input{sections/benchmark_local_pairs}
\paragraph{Complex instructions.}
TIIF-Bench~\cite{tiif} separates short and long descriptions, while PRISM-Bench~\cite{prism} tests alignment and aesthetics across seven categories. WeGen2 scores 84.45 and 85.45 on the complete TIIF testmini tracks (\cref{tab:tiif}). Its PRISM Overall is 86.03 in English and 86.77 in Chinese (\cref{tab:prism}). \Cref{app:tiif_prism,app:prism_protocol} specify the corresponding evaluation metrics.

\input{sections/benchmark_instruction_tables}
\input{sections/benchmark_wise_results}
\input{sections/benchmark_wise_table}
\input{sections/benchmark_wise_reported_table}

\paragraph{Visual creation and typography.}
Qwen-Image-Bench~\cite{qwenimagebench} evaluates 1000 tasks per language; WeGen2 reaches 52.58 in English and 52.98 in Chinese (\cref{tab:qwenbench}).

\input{sections/benchmark_creative_tables}
\paragraph{Single-image editing.}
On ImgEdit-Bench~\cite{imgedit}, WeGen2 reaches 4.15 under category-macro aggregation. On GEdit-Bench~\cite{step1xedit}, it reaches 8.07 in English and 8.15 in Chinese. \Cref{tab:review_imgedit_en,tab:review_gedit_en,tab:review_gedit_zh} report the complete category breakdowns. UnicBench~\cite{unicedit} extends this evaluation to 22 subtasks and reasoning-dependent edits; Overall is 7.43 in English and 7.41 in Chinese (\cref{tab:unicbench}).

\input{sections/benchmark_editing_tables}

\paragraph{Successive editing.}
EdiVal-Bench~\cite{chen2025edival} evaluates 572 three-turn sessions. WeGen2 obtains a pooled $O$ of 63.53, with per-turn scores of 78.46, 61.79, and 48.31 (\cref{tab:edival}). The decline across turns reflects the cumulative requirement: a session must satisfy every edit up to the current turn. \Cref{app:edival} defines this aggregate and the treatment of intermediate images.

\input{sections/benchmark_edival_table}
\paragraph{Reference composition.}
OmniContext~\cite{omnigen2} tests prompt following and identity preservation with up to three references. WeGen2 reaches 8.71 Overall across its 400 prompts (\cref{tab:omnicontext_bench}). MICo-Bench~\cite{mico} extends composition to two through ten source images and weights preservation of source elements; WeGen2 reaches 54.22 across all 897 cases (\cref{tab:mico}). The complete category breakdowns retain the harder human-centric cases rather than selecting only successful compositions. Qualitative examples are separate from these benchmark evaluations.

\input{sections/benchmark_reference_tables}
\paragraph{Reading the overview.}
\Cref{fig:benchmark-overview} shows the best reported score per model and English track, omitting missing results. It uses TIIF long-prompt scores (GLM-Image: testmini), OneIG Overall, and EdiVal's pooled three-turn $O$. For WISE, verified results take priority; $\dagger$ marks a WISE-R fallback. Complete scores and sources appear in Tables~\ref{tab:tiif}--\ref{tab:mico}.

%% file: sections/benchmark_local_pairs.tex
\begingroup
\small

\setlength{\LTleft}{0pt plus 1fill}\setlength{\LTright}{0pt plus 1fill}
\begin{longtable}{@{\extracolsep{\fill}}llrr@{}}
\caption{\textbf{Benchmark coverage and results for \model{}.} $N$ counts evaluated outputs. EdiVal-Bench uses 572 three-turn sessions and reports $O=\sqrt{\overline{\mathrm{IF}}\,\overline{\mathrm{CC}}}$ with equal-weight means over turns (\cref{app:edival}). All metrics are higher-is-better and retain their native scales. OneIG Overall averages all five dimensions. ImgEdit reports both its category-macro Overall and pooled-image mean. Evaluation settings appear in \cref{app:benchmark_protocol}.}\label{tab:wegen2_results}\\
\toprule
Benchmark & Metric & $N$ & Score ($\uparrow$)\\\midrule
\endfirsthead
\caption[]{\textbf{Benchmark coverage and results for \model{}} (continued).}\\
\toprule
Benchmark & Metric & $N$ & Score ($\uparrow$)\\\midrule
\endhead
\midrule
\multicolumn{4}{r}{\footnotesize\itshape Continued on next page}\\
\endfoot
\bottomrule
\endlastfoot
\csname @@input\endcsname sections/table_benchmark_local_pairs.tex
\end{longtable}
\endgroup

%% file: sections/benchmark_instruction_tables.tex
\begingroup
\fontsize{8.3}{9.2}\selectfont

\setlength{\LTleft}{0pt plus 1fill}\setlength{\LTright}{0pt plus 1fill}
\begin{longtable}{@{\extracolsep{\fill}}lrrrrrrrr@{}}
\caption{\textbf{Instruction following on TIIF-Bench} ($\uparrow$). Short (S) and long (L) are the two released prompt tracks. Basic, Advanced, and Designer follow the official grouping; Overall equally averages nine semantic groups. The testmini GLM-Image row reports only Overall~\cite{glmimagereport}. Reference scores use the official leaderboard~\cite{tiifleaderboard}; GPT-Image-1 [High] and Seedream~3.0 follow Qwen-Image~\cite{qwenimage}, Table~7; the official leaderboard labels the same GPT-Image-1 score row GPT-4o. Our entries follow the evaluation procedure in \cref{app:tiif_prism}; only completely evaluated tracks are reported. Additional rows follow WeLM-Image~\cite{welmimage2026}, Table~9, retaining that report's evaluation settings. All scores use $[0,100]$, with those source values multiplied by 100.}\label{tab:tiif}\\
\toprule
& \multicolumn{2}{c}{Basic} & \multicolumn{2}{c}{Advanced} & \multicolumn{2}{c}{Designer} & \multicolumn{2}{c}{Overall}\\
\cmidrule(lr){2-3}\cmidrule(lr){4-5}\cmidrule(lr){6-7}\cmidrule(l){8-9}
Model & S & L & S & L & S & L & S & L\\\midrule
\endfirsthead
\caption[]{\textbf{Instruction following on TIIF-Bench} (continued).}\\
\toprule
& \multicolumn{2}{c}{Basic} & \multicolumn{2}{c}{Advanced} & \multicolumn{2}{c}{Designer} & \multicolumn{2}{c}{Overall}\\
\cmidrule(lr){2-3}\cmidrule(lr){4-5}\cmidrule(lr){6-7}\cmidrule(l){8-9}
Model & S & L & S & L & S & L & S & L\\\midrule
\endhead
\midrule
\multicolumn{9}{r}{\footnotesize\itshape Continued on next page}\\
\endfoot
\bottomrule
\endlastfoot
\csname @@input\endcsname sections/table_benchmark_tiif.tex
\end{longtable}
\endgroup

\begingroup
\fontsize{8.3}{9.2}\selectfont

\setlength{\LTleft}{0pt plus 1fill}\setlength{\LTright}{0pt plus 1fill}
\begin{longtable}{@{\extracolsep{\fill}}lrrrrrr@{}}
\caption{\textbf{Visual reasoning and creation on PRISM-Bench} ($\uparrow$). Each language covers all seven categories, with 100 prompts per category. Align. and Aes. measure alignment and aesthetics; Avg. averages both. Scores use $[0,100]$. References are transcribed from the official leaderboard~\cite{prismleaderboard}; unreported Chinese results remain blank. Our results cover all 700 prompts per language.}\label{tab:prism}\\
\toprule
& \multicolumn{3}{c}{English} & \multicolumn{3}{c}{Chinese}\\
\cmidrule(lr){2-4}\cmidrule(l){5-7}
Model & Align. & Aes. & Avg. & Align. & Aes. & Avg.\\\midrule
\endfirsthead
\caption[]{\textbf{Visual reasoning and creation on PRISM-Bench} (continued).}\\
\toprule
& \multicolumn{3}{c}{English} & \multicolumn{3}{c}{Chinese}\\
\cmidrule(lr){2-4}\cmidrule(l){5-7}
Model & Align. & Aes. & Avg. & Align. & Aes. & Avg.\\\midrule
\endhead
\midrule
\multicolumn{7}{r}{\footnotesize\itshape Continued on next page}\\
\endfoot
\bottomrule
\endlastfoot
\csname @@input\endcsname sections/table_benchmark_prism.tex
\end{longtable}
\endgroup

%% file: sections/benchmark_wise_results.tex
\paragraph{World-knowledge evaluation.}
WISE~\cite{wise} tests cultural, spatio-temporal, and scientific knowledge. On all 1000 prompts of WISE\_Verified, WeGen2 obtains an Overall score of 85.30 (\cref{tab:wise}). \Cref{app:wise_protocol} specifies the benchmark version and scoring rules.

%% file: sections/benchmark_wise_table.tex
\begingroup
\fontsize{8.3}{9.5}\selectfont

\setlength{\LTleft}{0pt plus 1fill}\setlength{\LTright}{0pt plus 1fill}
\begin{longtable}{@{\extracolsep{\fill}}lrrrrrrr@{}}
\caption{\textbf{World knowledge on WISE\_Verified} ($\uparrow$, percent). All 1000 prompts are included. Overall weights Culture by 0.40 and each other category by 0.12. Reference rows retain the official leaderboard values and source-specific settings~\cite{wiseleaderboard}. Our evaluation protocol appears in \cref{app:wise_protocol}. Cross-model settings differ. $\dagger$ Reported Overall is 57.00; displayed category values yield 56.72.}\label{tab:wise}\\
\toprule
Model & Culture & Time & Space & Biology & Physics & Chemistry & Overall\\\midrule
\endfirsthead
\caption[]{\textbf{World knowledge on WISE\_Verified} (continued).}\\
\toprule
Model & Culture & Time & Space & Biology & Physics & Chemistry & Overall\\\midrule
\endhead
\midrule
\multicolumn{8}{r}{\footnotesize\itshape Continued on next page}\\
\endfoot
\bottomrule
\endlastfoot
\multicolumn{8}{c}{\emph{Closed-source models}} \\*
Qwen-Image-Agent & 92.00 & 91.67 & 93.33 & 83.33 & 86.67 & 90.00 & 90.20 \\*
NanoBanana-Pro & 89.75 & 81.67 & 93.33 & 81.67 & 86.67 & 87.50 & 87.60 \\
GPT-Image-1.5 & 89.00 & 69.17 & 88.33 & 80.00 & 75.83 & 77.50 & 82.50 \\
Qwen-Image-2.0 & 82.19 & 65.00 & 89.92 & 79.17 & 80.00 & 74.79 & 79.54 \\
\midrule
\multicolumn{8}{c}{\emph{Open-source models}} \\*
SenseNova-U1-A3B-MoT (w/ CoT) & 83.25 & 77.50 & 91.67 & 84.17 & 80.00 & 84.17 & 83.40 \\
SenseNova-U1-8B-MoT (w/ CoT) & 79.75 & 74.17 & 85.83 & 75.83 & 77.50 & 80.00 & 79.10 \\
SenseNova-U1-A3B-MoT & 75.00 & 62.50 & 74.17 & 67.50 & 76.67 & 67.50 & 71.80 \\
SenseNova-U1-8B-MoT & 69.00 & 60.00 & 74.17 & 63.33 & 71.67 & 69.17 & 68.20 \\
BAGEL (w/ CoT) & 78.00 & 63.33 & 56.67 & 37.50 & 55.00 & 50.83 & 62.80 \\
DeepGen 1.0$\dagger$ & 65.00 & 41.00 & 72.00 & 39.00 & 59.00 & 45.00 & 57.00 \\
FLUX.2-dev & 66.50 & 56.67 & 65.83 & 36.67 & 52.50 & 37.50 & 56.50 \\
Qwen-Image & 62.75 & 52.50 & 55.83 & 34.17 & 48.33 & 25.00 & 51.00 \\
Qwen-Image-2512 & 59.50 & 47.50 & 60.00 & 35.00 & 49.17 & 25.83 & 49.90 \\
Z-Image & 54.75 & 46.67 & 50.83 & 32.50 & 47.50 & 17.50 & 45.30 \\
FLUX.2-klein-9B & 49.00 & 39.17 & 55.00 & 38.33 & 48.33 & 22.50 & 44.00 \\
HunyuanImage-3.0 & 52.50 & 39.17 & 48.33 & 30.83 & 45.00 & 24.17 & 43.50 \\
Uniworld\_V1 & 51.50 & 49.17 & 55.00 & 22.50 & 40.00 & 16.67 & 42.60 \\
FLUX.1-dev & 52.25 & 40.00 & 53.33 & 17.50 & 37.50 & 24.17 & 41.60 \\
SD-3.5-large & 49.00 & 40.83 & 44.17 & 30.00 & 37.50 & 20.83 & 40.40 \\
FLUX.2-klein-4B & 44.00 & 36.67 & 46.67 & 31.67 & 39.17 & 33.33 & 40.10 \\
SD-3-medium & 47.00 & 40.83 & 40.00 & 20.00 & 37.50 & 25.83 & 38.50 \\
SD-3.5-medium & 48.25 & 37.50 & 37.50 & 18.33 & 39.17 & 20.00 & 37.60 \\
FLUX.1-schnell & 46.50 & 32.50 & 46.67 & 20.83 & 38.33 & 10.00 & 36.40 \\
SD-XL-0.9 & 49.25 & 36.67 & 24.17 & 26.67 & 33.33 & 18.33 & 36.40 \\
Bagel & 41.25 & 35.00 & 30.83 & 20.00 & 44.17 & 25.83 & 35.20 \\
Janus-Pro-7B & 37.00 & 35.00 & 28.33 & 28.33 & 40.00 & 23.33 & 33.40 \\
SD-1.5 & 44.50 & 30.83 & 20.83 & 20.83 & 21.67 & 15.00 & 30.90 \\*
Janus-1.3B & 31.75 & 28.33 & 18.33 & 22.50 & 34.17 & 18.33 & 27.30 \\*
Janus-Pro-1B & 30.50 & 23.33 & 23.33 & 21.67 & 30.83 & 20.00 & 26.50 \\*
\midrule
\model{} & 93.50 & 91.67 & 74.17 & 75.00 & 79.17 & 79.17 & 85.30 \\
\end{longtable}
\endgroup

%% file: sections/benchmark_wise_reported_table.tex
\begingroup
\fontsize{8.3}{9.5}\selectfont

\setlength{\LTleft}{0pt plus 1fill}\setlength{\LTright}{0pt plus 1fill}
\begin{longtable}{@{\extracolsep{\fill}}lrrrrrrr@{}}
\caption{\textbf{Additional published WISE results} ($\uparrow$, percent). These results use earlier or unspecified WISE releases, termed WISE-R; these sources do not identify them as WISE\_Verified scores. Nano Banana Pro, GPT-Image-1, SenseNova-U1.5, BAGEL, and Qwen-Image follow SenseNova-U1.5~\cite{sensenova15}, Table~15; FLUX.1 and SD3.5 follow the original WISE paper~\cite{wise}, Table~1; Hunyuan follows the published conditioning-scaling comparison~\cite{contextscaling2026}. CoT and non-CoT observations are both retained. WISE-R and WISE\_Verified remain separate evaluations. Fig.~\ref{fig:benchmark-overview} prefers WISE\_Verified when available and marks a WISE-R fallback with $\dagger$.}\label{tab:wise_reported}\\
\toprule
Model & Culture & Time & Space & Biology & Physics & Chemistry & Overall\\\midrule
\endfirsthead
\caption[]{\textbf{Additional published WISE results} (continued).}\\
\toprule
Model & Culture & Time & Space & Biology & Physics & Chemistry & Overall\\\midrule
\endhead
\midrule
\multicolumn{8}{r}{\footnotesize\itshape Continued on next page}\\
\endfoot
\bottomrule
\endlastfoot
\multicolumn{8}{c}{\emph{Closed-source models}} \\*
Nano Banana Pro & 89.00 & 80.00 & 89.00 & 88.00 & 86.00 & 85.00 & 87.00 \\*
GPT-Image-1 & 81.00 & 71.00 & 89.00 & 83.00 & 79.00 & 74.00 & 80.00 \\
\midrule
\multicolumn{8}{c}{\emph{Open-source models}} \\*
SenseNova-U1.5 (CoT) & 82.00 & 73.00 & 86.00 & 80.00 & 86.00 & 76.00 & 81.00 \\
SenseNova-U1.5 (no CoT) & 66.00 & 68.00 & 82.00 & 69.00 & 80.00 & 66.00 & 70.00 \\
BAGEL (CoT) & 76.00 & 69.00 & 75.00 & 65.00 & 75.00 & 58.00 & 70.00 \\
Qwen-Image & 63.00 & 62.00 & 76.00 & 60.00 & 72.00 & 39.00 & 63.00 \\
BAGEL (no CoT) & 44.00 & 52.00 & 65.00 & 42.00 & 62.00 & 41.00 & 49.00 \\*
FLUX.1 dev & 48.00 & 58.00 & 62.00 & 42.00 & 51.00 & 35.00 & 50.00 \\*
SD3.5 Large & 44.00 & 50.00 & 58.00 & 44.00 & 52.00 & 31.00 & 46.00 \\*
HunyuanImage-3.0 (PE) & -- & -- & -- & -- & -- & -- & 57.00 \\
\end{longtable}
\endgroup

%% file: sections/benchmark_creative_tables.tex
\begingroup
\footnotesize
\fontsize{8.3}{9.5}\selectfont
\setlength{\LTleft}{0pt plus 1fill}\setlength{\LTright}{0pt plus 1fill}
\begin{longtable}{@{\extracolsep{\fill}}lrrrrrr@{}}
\caption{\textbf{Bilingual visual creation on Qwen-Image-Bench} ($\uparrow$). Five dimensions are scored on $[0,100]$; Overall hierarchically aggregates valid components within each task before averaging tasks. ``Fidelity'' and ``Creative'' abbreviate real-world fidelity and creative generation. English and Chinese tracks are reported separately. Our results cover 1000 tasks per language. Reference values follow SenseNova-U1.5~\cite{sensenova15}, Tables~4--5, supplemented with the corresponding language tracks of Boogu~\cite{boogu}, Tables~1--2; source-specific settings are retained. Evaluation protocol: \cref{app:qwen_protocol}. Qwen\textquotesingle s release-chart scores~\cite{qwen21chart2026} are placed in the Chinese track by matching nine shared model scores to the explicitly Chinese results in~\cite{sensenova15}, Table~5. Blank cells are unreported.}\label{tab:qwenbench}\\
\toprule
Model & Quality & Aesthetics & Alignment & Fidelity & Creative & Overall\\\midrule
\endfirsthead
\caption[]{\textbf{Bilingual visual creation on Qwen-Image-Bench} (continued).}\\
\toprule
Model & Quality & Aesthetics & Alignment & Fidelity & Creative & Overall\\\midrule
\endhead
\midrule
\multicolumn{7}{r}{\footnotesize\itshape Continued on next page}\\
\endfoot
\bottomrule
\endlastfoot
\csname @@input\endcsname sections/table_benchmark_qwenbench.tex
\end{longtable}
\endgroup

OneIG-Bench~\cite{oneig} additionally measures diversity across four outputs per prompt. Overall is 0.552 in English and 0.545 in Chinese, with text scores of 0.949 and 0.971 (\cref{tab:oneig}). All five dimensions enter Overall.

\begingroup
\footnotesize
\setlength{\tabcolsep}{2pt}

\setlength{\LTleft}{0pt plus 1fill}\setlength{\LTright}{0pt plus 1fill}
\begin{longtable}{@{\extracolsep{\fill}}lrrrrrrrrrrrr@{}}
\caption{\textbf{Five dimensions of bilingual generation on OneIG-Bench} ($\uparrow$). Each language track reports alignment (Align.), rendered text, reasoning (Reason.), style, diversity (Divers.), and their unweighted mean (Overall). Our tracks contain 1120 English and 1320 Chinese prompts, with four images per prompt; aggregates use unrounded scores. Reference results follow ERNIE's model card~\cite{ernieimagecard}, the dense and A3B SenseNova reports~\cite{sensenova15,sensenova}, Qwen-Image~\cite{qwenimage}, Tables~5--6; and Mage-Flow~\cite{mageflow2026}, Table~12 (FLUX.1 dev, Chinese). Dashes denote unreported language tracks; reported settings are retained. ERNIE-Turbo denotes ERNIE-Image-Turbo.}\label{tab:oneig}\\
\toprule
& \multicolumn{6}{c}{English} & \multicolumn{6}{c}{Chinese}\\
\cmidrule(lr){2-7}\cmidrule(l){8-13}
Model & Align. & Text & Reason. & Style & Divers. & Overall & Align. & Text & Reason. & Style & Divers. & Overall\\\midrule
\endfirsthead
\caption[]{\textbf{Five dimensions of bilingual generation on OneIG-Bench} (continued).}\\
\toprule
& \multicolumn{6}{c}{English} & \multicolumn{6}{c}{Chinese}\\
\cmidrule(lr){2-7}\cmidrule(l){8-13}
Model & Align. & Text & Reason. & Style & Divers. & Overall & Align. & Text & Reason. & Style & Divers. & Overall\\\midrule
\endhead
\midrule
\multicolumn{13}{r}{\footnotesize\itshape Continued on next page}\\
\endfoot
\bottomrule
\endlastfoot
\csname @@input\endcsname sections/table_benchmark_oneig_expanded.tex
\end{longtable}
\endgroup

%% file: sections/benchmark_editing_tables.tex
\begingroup
\footnotesize

\setlength{\LTleft}{0pt plus 1fill}\setlength{\LTright}{0pt plus 1fill}
\begin{longtable}{@{\extracolsep{\fill}}lrrrrrrrrrr@{}}
\caption{\textbf{Instruction execution on ImgEdit-Bench} ($\uparrow$). Basic-suite scores use a 1--5 scale; BG denotes background change and Hybrid composite edits. Our results cover all 737 released cases, with three reviews per output; the evaluation protocol is specified in \cref{app:imgedit_protocol}. Overall equally averages the nine rounded category means. Thinking denotes an additional inference procedure. References: Boogu~\cite{boogu}, Table~6; SenseNova~\cite{sensenova,sensenova15}, Table~16; Qwen-Image~\cite{qwenimage}, Table~12; FireRed~\cite{firered}; and BluePixel~\cite{bluepixel2026}, Table~6 (GPT Image~2, Nano Banana~2.0, Emu3.5, and BluePixel). WeLM-Image~\cite{welmimage2026}, Table~17, supplies Qwen-Image-3.0, Seedream-5.0-Pro, and an additional Nano-Banana-Pro measurement. Published settings differ across sources.}\label{tab:imgedit}\\
\toprule
Model & Add & Adjust & Extract & Replace & Remove & BG & Style & Hybrid & Action & Overall\\\midrule
\endfirsthead
\caption[]{\textbf{Instruction execution on ImgEdit-Bench} (continued).}\\
\toprule
Model & Add & Adjust & Extract & Replace & Remove & BG & Style & Hybrid & Action & Overall\\\midrule
\endhead
\midrule
\multicolumn{11}{r}{\footnotesize\itshape Continued on next page}\\
\endfoot
\bottomrule
\endlastfoot
\csname @@input\endcsname sections/table_benchmark_imgedit.tex
\end{longtable}
\endgroup

\begingroup
\small

\setlength{\LTleft}{0pt plus 1fill}\setlength{\LTright}{0pt plus 1fill}
\begin{longtable}{@{\extracolsep{\fill}}lrrrrrr@{}}
\caption{\textbf{Editing consistency and quality on GEdit-Bench} ($\uparrow$). English and Chinese report semantic consistency (SC), perceptual quality (PQ), and Overall (O), on a 0--10 scale. We evaluate 605 of 606 instruction--reference pairs per language and weight the 11 categories equally. \Cref{app:gedit_protocol} gives the evaluation protocol. O averages per-image geometric means and cannot be reconstructed from the displayed SC/PQ means. References: FireRed~\cite{firered}, Table~4; SenseNova~\cite{sensenova,sensenova15}, Table~17; Qwen-Image~\cite{qwenimage}, Table~11; and Mage-Flow~\cite{mageflow2026}, Table~15 (Kontext dev). Qwen-Image-Edit denotes the editing checkpoint reported as Qwen-Image in Table~11 of that report. Additional Nano-Banana-Pro and Qwen-Image-3.0 measurements follow WeLM-Image~\cite{welmimage2026}, Table~16; row citations distinguish reports. Category results appear in \cref{tab:review_gedit_en,tab:review_gedit_zh}.}\label{tab:gedit}\\
\toprule
& \multicolumn{3}{c}{English} & \multicolumn{3}{c}{Chinese}\\
\cmidrule(lr){2-4}\cmidrule(l){5-7}
Model & SC & PQ & O & SC & PQ & O\\\midrule
\endfirsthead
\caption[]{\textbf{Editing consistency and quality on GEdit-Bench} (continued).}\\
\toprule
& \multicolumn{3}{c}{English} & \multicolumn{3}{c}{Chinese}\\
\cmidrule(lr){2-4}\cmidrule(l){5-7}
Model & SC & PQ & O & SC & PQ & O\\\midrule
\endhead
\midrule
\multicolumn{7}{r}{\footnotesize\itshape Continued on next page}\\
\endfoot
\bottomrule
\endlastfoot
\csname @@input\endcsname sections/table_benchmark_gedit.tex
\end{longtable}
\endgroup

\begingroup
\small

\setlength{\LTleft}{0pt plus 1fill}\setlength{\LTright}{0pt plus 1fill}
\begin{longtable}{@{\extracolsep{\fill}}lrrrrrrrrrr@{}}
\caption{\textbf{Editing fidelity and reasoning on UnicBench} ($\uparrow$). English and Chinese each contain 1100 instructions across 22 subtasks. Instruction following (IF), non-edit consistency (NC), visual quality (VQ), reasoning accuracy (RA), and Overall (O) use a 0--10 scale; RA averages the 250 reasoning cases only. O averages per-case geometric means of the applicable metrics. Our complete-track results use the protocol in \cref{app:mico_unicbench}. References follow the official repository~\cite{unicedit} with their published settings.}\label{tab:unicbench}\\
\toprule
& \multicolumn{5}{c}{English} & \multicolumn{5}{c}{Chinese}\\
\cmidrule(lr){2-6}\cmidrule(l){7-11}
Model & IF & NC & VQ & RA & O & IF & NC & VQ & RA & O\\\midrule
\endfirsthead
\caption[]{\textbf{Editing fidelity and reasoning on UnicBench} (continued).}\\
\toprule
& \multicolumn{5}{c}{English} & \multicolumn{5}{c}{Chinese}\\
\cmidrule(lr){2-6}\cmidrule(l){7-11}
Model & IF & NC & VQ & RA & O & IF & NC & VQ & RA & O\\\midrule
\endhead
\midrule
\multicolumn{11}{r}{\footnotesize\itshape Continued on next page}\\
\endfoot
\bottomrule
\endlastfoot
\csname @@input\endcsname sections/table_benchmark_unicbench.tex
\end{longtable}
\endgroup

%% file: sections/benchmark_edival_table.tex
\begingroup
\scriptsize
\setlength{\tabcolsep}{3pt}

\setlength{\LTleft}{0pt plus 1fill}\setlength{\LTright}{0pt plus 1fill}
\begin{longtable}{@{\extracolsep{\fill}}lrrrrrrrrrr@{}}
\caption{\textbf{Three-turn editing on EdiVal-Bench} ($\uparrow$, percentage scale). The benchmark contains 572 three-turn sessions. IF measures success on every edit through the current turn; CC averages the applicable object- and background-consistency means. Each turn reports $O=\sqrt{\mathrm{IF}\,\mathrm{CC}}$. Pooled O, also used in Fig.~\ref{fig:benchmark-overview}, takes the geometric mean of the three-turn mean IF and mean CC; reference aggregates are derived from the displayed rounded components, while ours use unrounded evaluation records. Reference results follow EdiVal-Agent~\cite{chen2025edival}, Table~3; BAGEL follows Edit-R2~\cite{editr22026}, Table~5, with O recomputed from its IF/CC components; additional Qwen-Edit-2511 and FLUX.2-klein results follow EditAgent~\cite{editagent}, Table~3. Parentheses specify generation resolution; EditAgent evaluates all outputs at $512^2$. Our complete-session evaluation is described in \cref{app:edival}; reference rows retain their published settings.}\label{tab:edival}\\
\toprule
& \multicolumn{3}{c}{Turn 1} & \multicolumn{3}{c}{Turn 2} & \multicolumn{3}{c}{Turn 3} & \\
\cmidrule(lr){2-4}\cmidrule(lr){5-7}\cmidrule(lr){8-10}
Model & IF & CC & O & IF & CC & O & IF & CC & O & Pooled O\\\midrule
\endfirsthead
\caption[]{\textbf{Three-turn editing on EdiVal-Bench} (continued).}\\
\toprule
& \multicolumn{3}{c}{Turn 1} & \multicolumn{3}{c}{Turn 2} & \multicolumn{3}{c}{Turn 3} & \\
\cmidrule(lr){2-4}\cmidrule(lr){5-7}\cmidrule(lr){8-10}
Model & IF & CC & O & IF & CC & O & IF & CC & O & Pooled O\\\midrule
\endhead
\midrule
\multicolumn{11}{r}{\footnotesize\itshape Continued on next page}\\
\endfoot
\bottomrule
\endlastfoot
\multicolumn{11}{c}{\emph{Closed-source models}} \\*
Seedream 4.0 & 75.93 & 92.51 & 83.81 & 55.58 & 88.03 & 69.95 & 41.59 & 85.86 & 59.76 & 71.58 \\*
GPT-Image-1.5 & 75.19 & 94.49 & 84.29 & 55.92 & 91.20 & 71.41 & 40.08 & 88.49 & 59.55 & 72.22 \\
Nano Banana 2 & 73.89 & 93.54 & 83.14 & 54.17 & 90.52 & 70.02 & 38.61 & 88.61 & 58.49 & 71.06 \\
Nano Banana & 70.70 & 93.91 & 81.48 & 50.66 & 90.48 & 67.70 & 35.35 & 89.48 & 56.24 & 69.06 \\
GPT-Image-1 & 73.12 & 81.00 & 76.96 & 54.89 & 77.78 & 65.34 & 38.35 & 75.50 & 53.81 & 65.81 \\
Gemini 2.0 Flash & 68.07 & 90.58 & 78.52 & 45.96 & 85.10 & 62.54 & 28.42 & 80.88 & 47.94 & 63.72 \\
FLUX.2-max & 75.55 & 92.91 & 83.78 & 55.27 & 88.30 & 69.86 & 39.36 & 85.78 & 58.10 & 71.05 \\
FLUX.1-Kontext-max & 69.49 & 93.93 & 80.79 & 46.89 & 90.90 & 65.29 & 31.83 & 88.40 & 53.04 & 67.08 \\
\midrule
\multicolumn{11}{c}{\emph{Open-source models}} \\*
BAGEL & 56.47 & 88.38 & 70.65 & 33.39 & 79.29 & 51.45 & 16.43 & 72.95 & 34.62 & 53.31 \\
Qwen-Image-Edit & 72.90 & 84.22 & 78.36 & 44.06 & 80.52 & 59.56 & 22.55 & 77.98 & 41.93 & 61.34 \\
Step1X-Edit & 61.89 & 92.76 & 75.77 & 34.97 & 88.52 & 55.64 & 17.83 & 85.21 & 38.98 & 58.27 \\
FLUX.1-Kontext-dev & 59.97 & 95.32 & 75.61 & 32.69 & 92.24 & 54.91 & 16.61 & 90.22 & 38.71 & 58.07 \\
OmniGen & 54.72 & 93.00 & 71.34 & 24.48 & 88.42 & 46.52 & 10.66 & 83.92 & 29.91 & 51.47 \\
AnyEdit & 41.07 & 86.42 & 59.58 & 16.32 & 78.91 & 35.89 & 7.22 & 70.10 & 22.50 & 41.11 \\
UltraEdit & 51.37 & 86.80 & 66.78 & 17.70 & 84.50 & 38.67 & 6.36 & 82.40 & 22.89 & 46.11 \\
MagicBrush & 42.31 & 86.96 & 60.66 & 15.73 & 81.26 & 35.75 & 4.90 & 76.86 & 19.41 & 41.40 \\
IP2P & 37.41 & 76.85 & 53.62 & 10.66 & 68.36 & 26.99 & 2.80 & 60.30 & 12.99 & 34.08 \\
Qwen-Image-Edit-2511 (512) & 75.35 & 76.59 & 75.97 & 52.97 & 64.79 & 58.58 & 39.16 & 57.95 & 47.64 & 60.90 \\
Qwen-Edit-2511 + EditAgent (512) & 75.35 & 86.29 & 80.64 & 57.69 & 77.87 & 67.02 & 41.61 & 73.92 & 55.46 & 67.97 \\
FLUX.2-klein-9B (512) & 69.76 & 94.91 & 81.37 & 48.08 & 91.42 & 66.30 & 31.82 & 88.94 & 53.20 & 67.66 \\
FLUX.2-klein-9B + EditAgent (512) & 75.35 & 94.67 & 84.46 & 55.77 & 90.65 & 71.10 & 40.21 & 87.90 & 59.45 & 72.12 \\*
Qwen-Image-Edit-2511 (1024) & 76.22 & 93.95 & 84.62 & 57.34 & 89.55 & 71.66 & 41.08 & 87.05 & 59.80 & 72.46 \\*
Qwen-Edit-2511 + EditAgent (1024) & 76.05 & 93.80 & 84.46 & 57.87 & 89.77 & 72.08 & 44.93 & 87.15 & 62.58 & 73.35 \\*
\midrule
\textbf{\model{}} & 68.71 & 89.59 & 78.46 & 45.63 & 83.68 & 61.79 & 29.37 & 79.47 & 48.31 & 63.53 \\
\end{longtable}
\endgroup

%% file: sections/benchmark_reference_tables.tex
\begingroup
\footnotesize

\setlength{\LTleft}{0pt plus 1fill}\setlength{\LTright}{0pt plus 1fill}
\begin{longtable}{@{\extracolsep{\fill}}lrrrrrrrrr@{}}
\caption{\textbf{Using visual references on OmniContext} ($\uparrow$). Scores are on a 0--10 scale; C denotes character and O object. We evaluate 400 prompts at $1024^2$. Each category averages per-image $\sqrt{\mathrm{PF}\,\mathrm{SC}}$; Average equally weights the eight categories. GPT-Image-2 and Nano Banana 2 follow UniCustom~\cite{unicustom}, Table~1, at $1024^2$; its supplementary open-model rows (FLUX-Kontext, UNO, USO, Qwen-Edit-2509, LongCat, and UniCustom) use $512^2$. Qwen-Image-3.0 and Seedream-5.0-Pro report Overall only in WeLM-Image~\cite{welmimage2026}, Table~15. Other references follow MACRO~\cite{macro}, Table~2: $768^2$ outputs for open models, default settings for closed models, and the higher of reproduced and literature baseline scores. MacroData uses customization-only (custom.) or all-task (all) training. See \cref{tab:review_omnicontext_en} for full PF/SC results.}\label{tab:omnicontext_bench}\\
\toprule
& \multicolumn{2}{c}{Single} & \multicolumn{3}{c}{Multiple} & \multicolumn{3}{c}{Scene} &\\
\cmidrule(lr){2-3}\cmidrule(lr){4-6}\cmidrule(lr){7-9}
Model & C & O & C & O & C+O & C & O & C+O & Average\\\midrule
\endfirsthead
\caption[]{\textbf{Using visual references on OmniContext} (continued).}\\
\toprule
& \multicolumn{2}{c}{Single} & \multicolumn{3}{c}{Multiple} & \multicolumn{3}{c}{Scene} &\\
\cmidrule(lr){2-3}\cmidrule(lr){4-6}\cmidrule(lr){7-9}
Model & C & O & C & O & C+O & C & O & C+O & Average\\\midrule
\endhead
\midrule
\multicolumn{10}{r}{\footnotesize\itshape Continued on next page}\\
\endfoot
\bottomrule
\endlastfoot
\csname @@input\endcsname sections/table_benchmark_omnicontext.tex
\end{longtable}
\endgroup

\begingroup
\footnotesize

\setlength{\LTleft}{0pt plus 1fill}\setlength{\LTright}{0pt plus 1fill}
\begin{longtable}{@{\extracolsep{\fill}}lrrrrr@{}}
\caption{\textbf{Multi-image composition on MICo-Bench} ($\uparrow$). Weighted-Ref-VIEScore uses a 0--100 scale. We evaluate all 897 cases: 138 Object-Centric, 168 Human-Centric, 291 Human--Object Interaction (HOI), and 300 Decompose-and-Recompose (De\&Re); Overall pools all cases. Reference scores follow the official MICo repository~\cite{mico}, UniCustom~\cite{unicustom}, Table~2 (closed models at $1024^2$, UniCustom at $512^2$), and WeLM-Image~\cite{welmimage2026}, Table~15 (Overall only). Evaluation details appear in \cref{app:benchmark_protocol,app:mico_unicbench}.}\label{tab:mico}\\
\toprule
Model & Object & Human & HOI & De\&Re & Overall\\\midrule
\endfirsthead
\caption[]{\textbf{Multi-image composition on MICo-Bench} (continued).}\\
\toprule
Model & Object & Human & HOI & De\&Re & Overall\\\midrule
\endhead
\midrule
\multicolumn{6}{r}{\footnotesize\itshape Continued on next page}\\
\endfoot
\bottomrule
\endlastfoot
\csname @@input\endcsname sections/table_benchmark_mico.tex
\end{longtable}
\endgroup

%% file: sections/benchmark_pe_ablation.tex
\subsection{Prompt Enhancement Results}
\label{app:pe_ablation}
\Cref{tab:pe_ablation} compares results with and without prompt enhancement (PE) using the same model checkpoint and sampling settings. Each pair covers the same evaluation cases. Category-level comparisons appear in \cref{tab:review_gedit_en,tab:review_gedit_zh,tab:review_imgedit_en,tab:review_omnicontext_en}; the additional WeGenBench results retain both settings in \cref{tab:wegenbench_original,tab:wegenbench_additional}. \Cref{tab:pe_prompt_examples} shows four recorded prompt pairs.

\begingroup
\small

\setlength{\LTleft}{0pt plus 1fill}\setlength{\LTright}{0pt plus 1fill}
\begin{longtable}{@{\extracolsep{\fill}}llrrrr@{}}
\caption{\textbf{Prompt enhancement across benchmarks.} $N$ counts outputs per condition. All metrics are higher-is-better and retain their native scales; $\Delta$ subtracts the displayed w/o PE score from the w/ PE score, in score units rather than relative percent. WeGenBench reports its available metrics separately because it has no aggregate Overall; NR denotes not reported. Evaluation metrics and coverage appear in \cref{app:benchmark_protocol,app:wegenbench}.}\label{tab:pe_ablation}\\
\toprule
Benchmark & Metric & $N$ & w/o PE & w/ PE & $\Delta$\\\midrule
\endfirsthead
\caption[]{\textbf{Prompt enhancement across benchmarks} (continued).}\\
\toprule
Benchmark & Metric & $N$ & w/o PE & w/ PE & $\Delta$\\\midrule
\endhead
\midrule
\multicolumn{6}{r}{\footnotesize\itshape Continued on next page}\\
\endfoot
\bottomrule
\endlastfoot
\multicolumn{6}{l}{\emph{Generation, editing, and reference benchmarks}} \\*
Qwen-Image-Bench (EN) & Overall & 1,000 & 48.34 & 52.58 & +4.24 \\*
Qwen-Image-Bench (ZH) & Overall & 1,000 & 51.09 & 52.98 & +1.89 \\
WISE\_Verified & Overall (\%) & 1,000 & 35.30 & 85.30 & +50.00 \\
OneIG (EN) & Overall & 4,480 & 0.493 & 0.552 & +0.059 \\
OneIG (ZH) & Overall & 5,280 & 0.524 & 0.545 & +0.021 \\
TIIF-Bench (short) & Overall & 277 & 78.10 & 84.45 & +6.35 \\
TIIF-Bench (long) & Overall & 277 & 78.42 & 85.45 & +7.03 \\
PRISM-Bench (EN) & Overall & 700 & 77.59 & 86.03 & +8.44 \\
PRISM-Bench (ZH) & Overall & 700 & 77.51 & 86.77 & +9.26 \\
ImgEdit Basic (EN) & Category macro mean & 737 & 3.60 & 4.15 & +0.55 \\
ImgEdit Basic (EN) & Pooled image mean & 737 & 3.65 & 4.16 & +0.51 \\
GEdit (EN) & Overall & 605 & 7.92 & 8.07 & +0.15 \\
GEdit (ZH) & Overall & 605 & 7.22 & 8.15 & +0.93 \\
EdiVal-Bench & Three-turn aggregate $O$ & 1,716 & 58.03 & 63.53 & +5.50 \\
OmniContext (EN) & Overall & 400 & 8.07 & 8.71 & +0.64 \\
MICo-Bench & Overall & 897 & 51.51 & 54.22 & +2.71 \\
UnicBench (EN) & Overall & 1,100 & 7.15 & 7.43 & +0.28 \\
UnicBench (ZH) & Overall & 1,100 & 7.18 & 7.41 & +0.23 \\
\midrule
\multicolumn{6}{l}{\emph{Additional benchmark}} \\*
WeGenBench (General) & QA & 2,000 & 0.859 & 0.891 & +0.032 \\
WeGenBench (General) & CoT & 2,000 & 7.316 & 7.912 & +0.596 \\
WeGenBench (General) & AM & 2,000 & NR & NR & -- \\
WeGenBench (Text) & $\mathrm{Sim}_{\mathrm{edit}}$ & 1,972 & 0.747 & 0.776 & +0.029 \\
WeGenBench (Text) & $\mathrm{Acc}_{\mathrm{sen}}$ & 1,972 & 0.556 & 0.583 & +0.027 \\*
WeGenBench (Text) & $\mathrm{Score}_{\mathrm{qua}}$ & 1,972 & 0.867 & 0.887 & +0.020 \\*
WeGenBench (Text) & GNED & 1,972 & 0.722 & 0.750 & +0.028 \\*
WeGenBench (Text) & Char-$F_1$ & 1,972 & 0.751 & 0.776 & +0.025 \\
\end{longtable}
\endgroup

%% file: sections/ablation_protocol.tex
\paragraph{Comparison protocol.}
Each group compares one run per variant over a common training interval. All studies use the scale of the full model; changes to shared experts also change capacity. Comparisons match training progress, not elapsed time or FLOPs, and different groups are not cumulative stages of one experiment. We average denoising MSE over equal-width, nonoverlapping windows and report the last common window. Progress is normalized within each comparison; no extra smoothing or extrapolation is applied. We report the interval's last recorded validation score.

\paragraph{Validation metrics.}
We sample with EMA weights and compute CLIP ViT-L/14 cosine similarity between generated images and their paired target images~\cite{clip}. Editing uses the desired edited output as its target. These metrics measure image resemblance, not image--text agreement, character accuracy, or preservation of every source detail. Training loss reductions are fixed within a comparison but can differ across groups, so absolute losses are not compared between groups. Single runs describe observed trends without estimating variation across independent runs. For the learning-rate study, we also retain text cross-entropy.

%% file: sections/key_ablation_table.tex
\begin{table}[!t]
\captionsetup{skip=5.5pt}
\centering
\caption{\textbf{Full-scale ablations on the 61B/A7B backbone.} The 53 rows cover 17 comparisons and 37 runs; one further run tests early Full Muon. Training progress is matched within each block. MSE is scaled by $10^3$, and T2I/Edit target-image CLIP similarity by $100$. Bold marks the best displayed value; NR denotes unrecorded validation. Full curves: Sec.~\ref{app:ablations}.}
\label{tab:key_ablations}
\begingroup\footnotesize
\setlength{\tabcolsep}{0pt}\renewcommand{\arraystretch}{1.17}
\setlength{\aboverulesep}{1.5pt}\setlength{\belowrulesep}{1.5pt}
\newsavebox{\wegenlefttable}\newsavebox{\wegenrighttable}
\sbox{\wegenlefttable}{\begin{minipage}[t]{0.485\textwidth}\vspace{0pt}
\begin{tabular}{@{}p{\dimexpr\linewidth-87pt\relax}@{\hspace{6pt}}>{\raggedleft\arraybackslash}p{23pt}@{\hspace{6pt}}>{\raggedleft\arraybackslash}p{23pt}@{\hspace{6pt}}>{\raggedleft\arraybackslash}p{23pt}@{}}
\toprule
\multicolumn{4}{@{}l}{\fontsize{8.6}{10}\selectfont\textbf{Input/Output Design (a--c)}}\\[2pt]
Setting & MSE $\downarrow$ & T2I $\uparrow$ & Edit $\uparrow$\\
\midrule\multicolumn{4}{@{}l}{\textbf{(a) Pixel encoders and clean-image branch}}\\
Shared encoders; generation & 56.20 & 64.67 & 76.12\\
Separate encoders; understanding & \textbf{55.23} & \textbf{69.67} & \textbf{81.65}\\
\midrule\multicolumn{4}{@{}l}{\textbf{(b) Output pixel head}}\\
MLP & \textbf{56.09} & \textbf{69.42} & 81.61\\
Convolutional & 56.96 & 69.32 & \textbf{81.72}\\
\midrule\multicolumn{4}{@{}l}{\textbf{(c) Auxiliary pixel prediction}}\\
Final head only & \textbf{53.23} & \textbf{72.30} & \textbf{83.59}\\
Layer-8 head + guidance & 53.33 & 71.87 & 80.05\\
\midrule\multicolumn{4}{@{}l}{\fontsize{8.6}{10}\selectfont\textbf{A-MoT and A-MoE Design (d--i)}}\\[2pt]
\midrule\multicolumn{4}{@{}l}{\textbf{(d) Where to add image residuals}}\\
Standard residual baseline & 55.23 & 69.67 & 81.65\\
+ image residual in generation & \textbf{53.48} & \textbf{72.50} & \textbf{83.96}\\
+ image residual in both branches & 53.94 & 71.86 & 83.50\\
\midrule\multicolumn{4}{@{}l}{\textbf{(e) How to combine image and layer features}}\\
Add image residuals & 54.97 & \textbf{71.06} & 82.73\\
Attend to layer features & 54.58 & 70.65 & 82.03\\
Attend to image + layer features & \textbf{54.43} & 70.97 & \textbf{83.03}\\
\midrule\multicolumn{4}{@{}l}{\textbf{(f) Timestep residuals and shared experts}}\\
Add image residuals & 53.69 & 72.67 & 83.44\\
Image + layer attention & 53.23 & 72.30 & 83.59\\
Add timestep residuals & 53.44 & 72.58 & 83.17\\
Add shared expert & 53.29 & 72.81 & \textbf{84.63}\\
Add timestep + shared expert & \textbf{52.93} & \textbf{73.59} & 83.36\\
\midrule\multicolumn{4}{@{}l}{\textbf{(g) AttnRes grouping}}\\
8 AttnRes groups & \textbf{73.41} & \textbf{51.23} & \textbf{54.39}\\
16 AttnRes groups & 73.55 & 51.01 & 54.37\\
\midrule\multicolumn{4}{@{}l}{\textbf{(h) Heads for residual attention}}\\
1 head & \textbf{62.49} & 62.67 & 74.07\\
4 heads & 63.24 & 62.10 & 75.13\\
8 heads & 63.01 & 61.03 & \textbf{76.52}\\
4 heads + per-head norm. & 62.81 & \textbf{62.99} & 75.33\\
8 heads + per-head norm. & 63.03 & 61.46 & 75.67\\
\midrule\multicolumn{4}{@{}l}{\textbf{(i) Gating the attention output}}\\
No output gate & \textbf{62.16} & \textbf{61.91} & 76.16\\
Sigmoid, random init. & 62.42 & 60.90 & 75.31\\
$2\sigma$, zero init. & \textbf{62.16} & 61.70 & \textbf{76.47}\\
\end{tabular}
\end{minipage}}
\sbox{\wegenrighttable}{\begin{minipage}[t]{0.485\textwidth}\vspace{0pt}
\begin{tabular}{@{}p{\dimexpr\linewidth-87pt\relax}@{\hspace{6pt}}>{\raggedleft\arraybackslash}p{23pt}@{\hspace{6pt}}>{\raggedleft\arraybackslash}p{23pt}@{\hspace{6pt}}>{\raggedleft\arraybackslash}p{23pt}@{}}
\toprule
\multicolumn{4}{@{}l}{\fontsize{8.6}{10}\selectfont\textbf{Optimization Setting (j--q)}}\\[2pt]
Setting & MSE $\downarrow$ & T2I $\uparrow$ & Edit $\uparrow$\\
\midrule\multicolumn{4}{@{}l}{\textbf{(j) Teacher for representation alignment}}\\
No alignment & 54.70 & 69.37 & 80.56\\
SigLIP 2 & 53.89 & 70.02 & 81.77\\
DINOv3 & \textbf{53.69} & \textbf{72.67} & \textbf{83.44}\\
DINOv3 + spatial projector & 53.88 & NR & NR\\
\midrule\multicolumn{4}{@{}l}{\textbf{(k) Layers supervised by REPA}}\\
Layer 8 & \textbf{73.27} & \textbf{50.47} & \textbf{54.78}\\
Layer 12 & 73.29 & 50.23 & 53.86\\
Layer 16 & 73.49 & 50.06 & 54.15\\
\midrule\multicolumn{4}{@{}l}{\textbf{(l) Which weights receive Muon updates}}\\
AdamW for all weights & 57.62 & 64.64 & 75.44\\
Muon experts, WD $=0$ & 56.67 & 64.65 & 75.32\\
MuonW experts, WD $=0.1$ & \textbf{56.20} & \textbf{64.67} & \textbf{76.12}\\
\midrule\multicolumn{4}{@{}l}{\textbf{(m) Learning rate}}\\
$10^{-4}$ & 84.98 & 50.47 & 54.78\\
$3\times10^{-4}$ & \textbf{74.74} & \textbf{51.06} & \textbf{58.73}\\
\midrule\multicolumn{4}{@{}l}{\textbf{(n) Decay on the remaining AdamW weights}}\\
Weight decay $=0$ & \textbf{62.16} & 61.91 & \textbf{76.16}\\
Weight decay $=0.1$ & 62.86 & \textbf{62.41} & 72.89\\
\midrule\multicolumn{4}{@{}l}{\textbf{(o) Noise distribution}}\\
Gaussian & \textbf{58.24} & \textbf{65.24} & \textbf{79.17}\\
Sphere-normalized & 58.30 & 64.53 & 77.64\\
\midrule\multicolumn{4}{@{}l}{\textbf{(p) Expert-output decorrelation penalty}}\\
Weight $=0$ (disabled) & 87.45 & \textbf{49.51} & 52.65\\
Weight $=0$ (diagnostic) & \textbf{87.14} & 49.41 & 52.73\\
Weight $=10^{-2}$ & 87.35 & 49.25 & \textbf{53.13}\\
Weight $=10^{-1}$ & 87.31 & 49.38 & 52.29\\
\midrule\multicolumn{4}{@{}l}{\textbf{(q) Router-probability variance penalty}}\\
Weight $=0$ (disabled) & 87.45 & 49.51 & 52.65\\
Weight $=10^{-3}$ & 87.20 & 49.75 & 53.08\\
Weight $=10^{-2}$ & 87.55 & \textbf{49.90} & 52.22\\
Weight $=10^{-1}$ & \textbf{87.18} & 49.72 & 52.38\\
Weight $=1$ & 87.66 & 49.29 & 52.46\\
Weight $=10$ & 98.27 & 49.15 & \textbf{53.09}\\
\end{tabular}
\par\vspace{5pt}\raggedright\fontsize{7.5}{8.5}\selectfont\textit{Controls.} (a) Clean/noisy encoders and clean-image routing change together; text uses understanding. (c) Training and sampling both change. (d) Baseline disables image residuals and AttnRes. (e) Uses different data/alignment. (f) Additions use image-plus-layer attention.\par
\end{minipage}}
\newlength{\wegentableheight}
\setlength{\wegentableheight}{\dimexpr\ht\wegenlefttable+\dp\wegenlefttable\relax}
\ifdim\dimexpr\ht\wegenrighttable+\dp\wegenrighttable\relax>\wegentableheight
\setlength{\wegentableheight}{\dimexpr\ht\wegenrighttable+\dp\wegenrighttable\relax}\fi
\addtolength{\wegentableheight}{2pt}
\noindent\begin{minipage}[t][\wegentableheight][s]{0.485\textwidth}\vspace{0pt}\usebox{\wegenlefttable}\vfill\hrule height .8pt\end{minipage}\hfill
\begin{minipage}[t][\wegentableheight][s]{0.485\textwidth}\vspace{0pt}\usebox{\wegenrighttable}\vfill\hrule height .8pt\end{minipage}
\endgroup\end{table}

%% file: sections/expanded_ablations.tex
\subsubsection{Visual Input Modules and Semantic Supervision}
\label{sec:representation_ablation}
We begin with the visual learning problem introduced in Sec.~\ref{sec:training}. The backbone must learn to interpret clean context and reconstruct a noisy target. We test whether separate input processing, repeated access to the target input, and semantic guidance help it acquire these abilities.

\begin{figure}[!htb]
\centering
\includegraphics[width=0.94\textwidth]{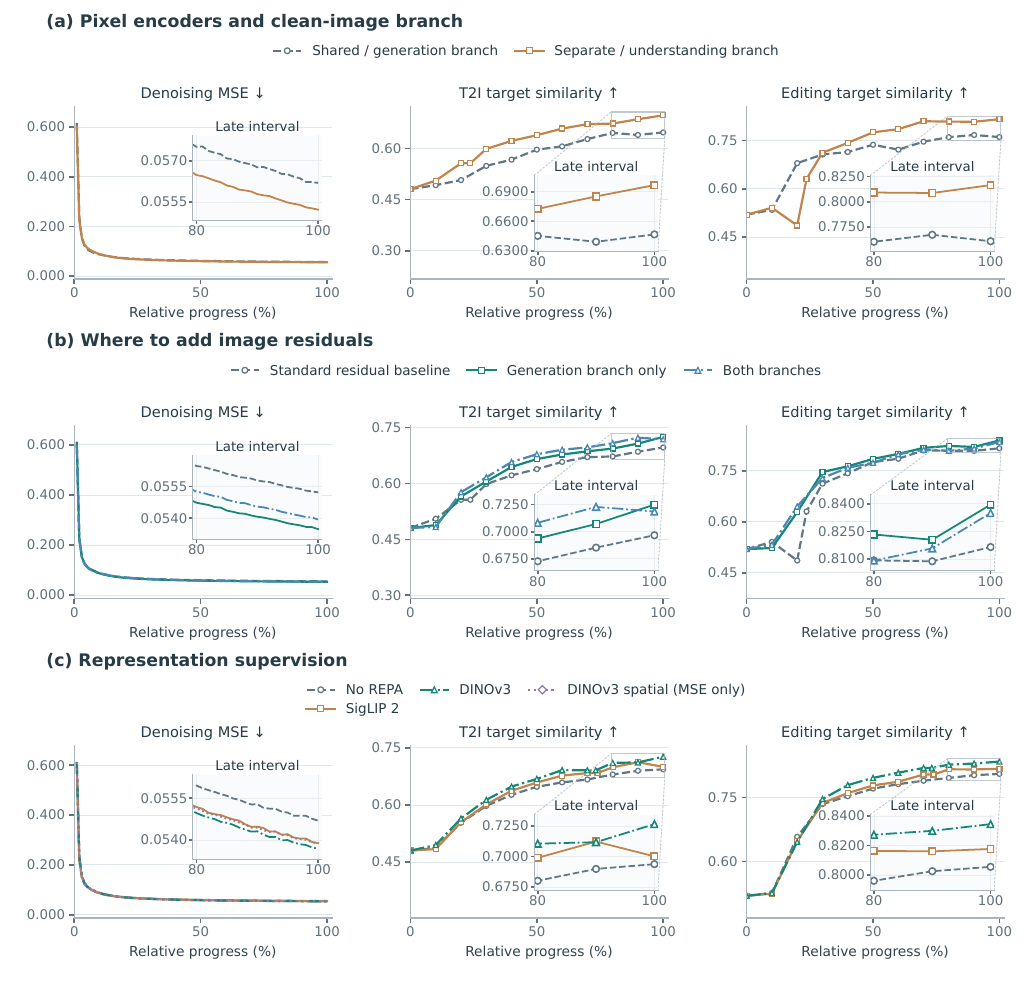}
\caption{\textbf{Helping the backbone learn pixel prediction.} Separate clean/noisy processing, generation input residuals, and DINOv3 alignment improve all three metrics in their respective comparisons. Rows test (a) a shared input module with generation routing against separate input modules with understanding routing for clean images, (b) persistent image inputs, and (c) semantic teachers. Columns show window-averaged denoising MSE and target-image CLIP cosine for T2I and editing. The spatial DINOv3 variant has no recorded validation. Progress is row-normalized; insets magnify late curves in absolute units. Markers denote evaluations.}
\label{fig:ablation-interfaces}
\end{figure}

\paragraph{Separate input modules and clean-image routing.}
The clean context and noisy target benefit from distinct processing. Separating their input modules and routing clean images to the understanding branch lowers denoising MSE and improves both validation metrics (\cref{fig:ablation-interfaces}(a)). This supports the combined design; input modules and branch routing change together, so individual effects remain unresolved.

\paragraph{Persistent image information.}
Access to the noisy target remains useful beyond the first layer. An input-residual baseline adds a layer-specific noisy-image feature vector through a gated update at the end of each generation layer, lowering MSE and improving both validation metrics (\cref{fig:ablation-interfaces}(b)). Extending this mechanism to clean images on the understanding branch gives no clear additional benefit. This motivates retaining the generation input path and then testing how it should interact with features across depth.

\paragraph{Semantic teacher and alignment.}
DINOv3 alignment improves both denoising MSE and validation similarity over no alignment and SigLIP~2 supervision (\cref{fig:ablation-interfaces}(c)). Semantic guidance therefore helps train the pixel predictor in this comparison. A spatial-projector variant offers no clear additional loss benefit and has no recorded validation. We use DINOv3-based REPA throughout Alignment and disable it at the start of Creation. This study compares teachers and does not determine the optimal time to remove supervision.

\subsubsection{Asymmetrical Residuals and Shared Experts}
\label{sec:conditioning_ablation}
The input-residual result motivates the next question: how should a layer combine its denoising inputs with features already learned across depth? We first test A-MoT's source selection, then examine the addition of independent timestep sources and shared experts.

\begin{figure}[!htb]
\centering
\includegraphics[width=0.94\textwidth]{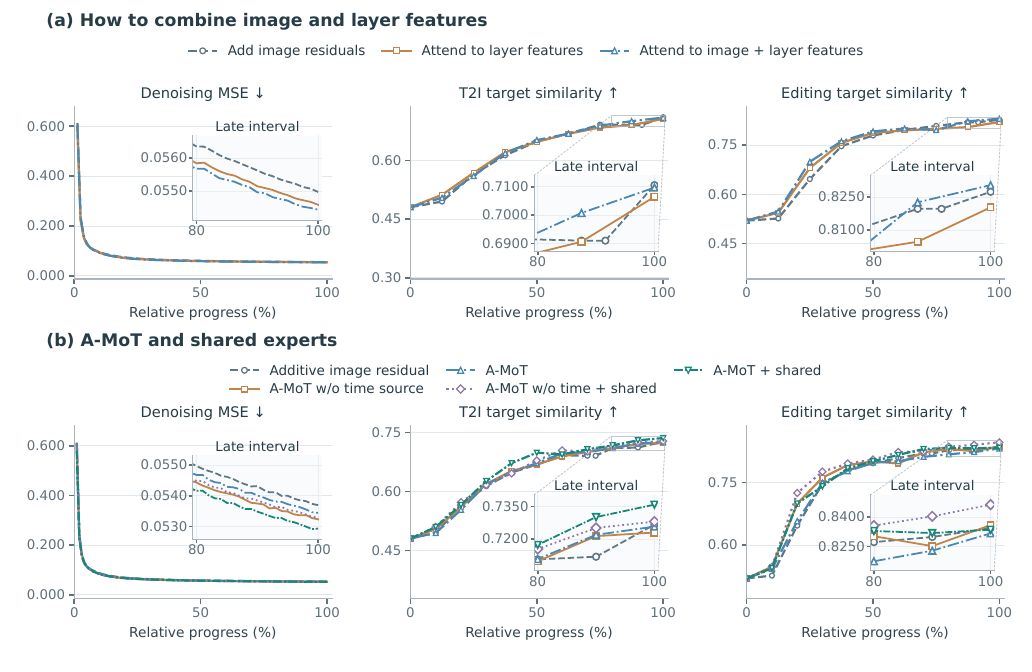}
\caption{\textbf{Building A-MoT and adding shared computation.} (a) A-MoT without the independent time source combines image conditioning with depth mixing, improving denoising loss and editing similarity over either mechanism alone. (b) Completing A-MoT and adding shared experts favors late denoising loss and T2I similarity; shared experts without the independent time source give the highest editing similarity. ``W/o time source'' removes only the added time candidate; the base timestep embedding remains. Columns show training MSE and validation target-image similarity for T2I and editing. Each row has its own comparison interval.}
\label{fig:ablation-conditioning}
\end{figure}

\paragraph{Residual integration.}
Selecting the image input alongside depth features improves denoising and editing in this comparison. \Cref{fig:ablation-conditioning}(a) compares additive image input residuals, original Block AttnRes, and A-MoT without the independent time source. The A-MoT variant lowers MSE and improves editing target similarity over either mechanism alone, while T2I similarity lies between the alternatives. The image feature vector now participates in the learned source mixture, replacing the gated addition after each layer. The standard residual baseline, with neither added image residuals nor AttnRes, is evaluated in the residual-placement study (\cref{fig:ablation-interfaces}(b)). The three mechanisms here use a different data and alignment setup. A matched standard-residual run is unavailable at this endpoint, so the baseline score from the earlier study is not reused as a fourth controlled result.

\paragraph{Conditioning and capacity must be evaluated jointly.}
In \cref{fig:ablation-conditioning}(b), we extend A-MoT without the independent time source by adding time sources, shared experts, or both. Full A-MoT with shared experts gives lower late denoising MSE and higher T2I target similarity than the input-residual and reduced A-MoT baselines. Shared experts without the added time source, however, give the highest editing similarity. The final choice favors denoising and T2I behavior while accepting this editing tradeoff. Adding a shared expert also adds capacity, so the study does not isolate the effect of shared computation at fixed parameter count.

\begin{figure}[!htb]
\centering
\includegraphics[width=0.94\textwidth]{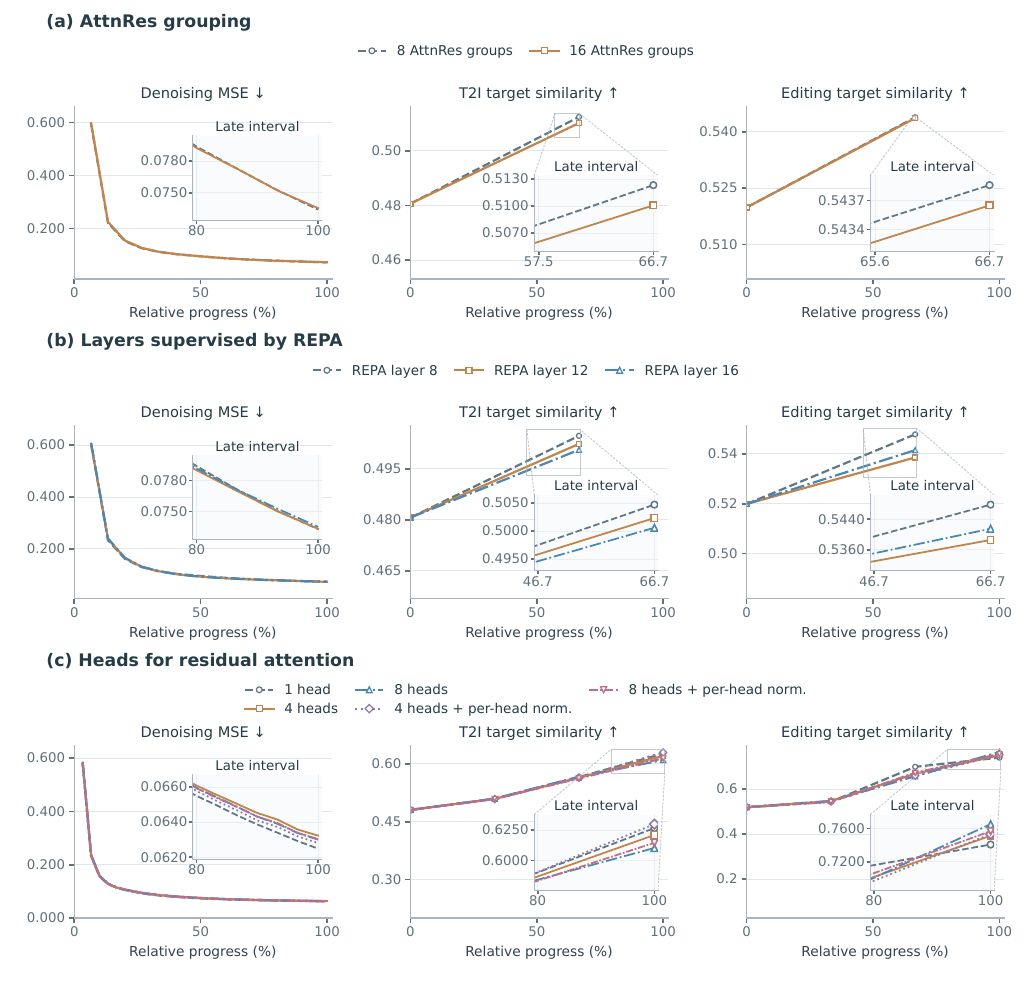}
\caption{\textbf{More mixing capacity does not improve every task.} Rows vary (a) AttnRes block count, (b) alignment depth, and (c) source-mixing heads. Increasing block count or alignment depth gives no gain in these comparisons; multiple mixing heads improve editing similarity but worsen denoising MSE. Both block-count variants disable image input residuals. Columns show MSE, T2I target similarity, and editing target similarity; main plots and insets retain absolute units.}
\label{fig:ablation-depth}
\end{figure}

\paragraph{AttnRes grouping and alignment depth.}
Finer AttnRes grouping and later REPA supervision do not improve the measured image metrics (\cref{fig:ablation-depth}(a,b)). We retain coarser AttnRes grouping and earlier alignment.

\paragraph{Multiple A-MoT source-mixing heads.}
Additional A-MoT heads again expose a task tradeoff: editing similarity improves, denoising MSE worsens, and T2I behavior depends on head count and normalization (\cref{fig:ablation-depth}(c)). We retain one source-mixing head for its denoising behavior. This affects depth selection rather than token attention.

\subsubsection{Optimizing Sparse Pixel Generation}
\label{sec:optimization_ablation}
The preceding studies improve the backbone's inputs and supervision. We now examine how to update its pretrained parameters. The main comparison tests the hybrid optimizer against AdamW and a broader Muon assignment; further studies test the prediction head, noise, and regularization. We track image validation alongside denoising loss, and language CE when changing the learning rate.

\begin{figure}[!htb]
\centering
\includegraphics[width=0.94\textwidth]{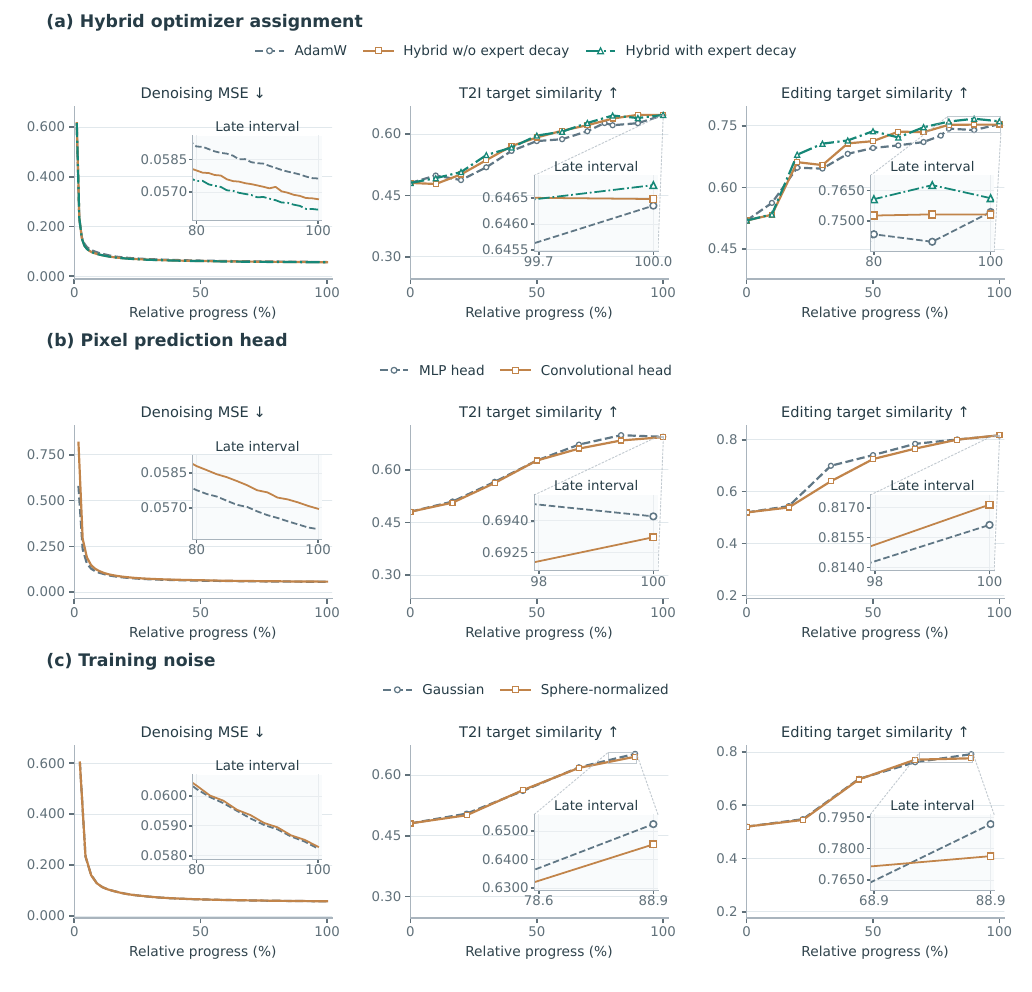}
\caption{\textbf{Where should Muon be applied?} (a) Over the longer shared interval, selective expert updates with decay improve denoising loss and editing similarity. The separate early Full-Muon control appears in \cref{fig:ablation-optimizer-startup}. Rows (b,c) compare prediction heads and noise distributions using training MSE and EMA-sampled target-image similarity.}
\label{fig:ablation-optimization}
\end{figure}

\paragraph{Expert-aware optimization.}
We test whether Muon's benefit extends beyond the routed experts with a \emph{Full Muon} control that updates all eligible hidden matrices. Its configuration matches the hybrid no-decay run except for this assignment. Over their shared initial interval, Full Muon retains a high MSE while AdamW and the hybrid variants reduce it rapidly (\cref{fig:ablation-optimizer-startup}). One possible explanation is that the pretrained VLM weights need time to adapt to a different update rule; this experiment does not establish the cause.

The longer comparison separates assignment from decay. Restricting Muon to routed experts without decay lowers MSE relative to AdamW but does not improve editing similarity. Adding decay yields the hybrid optimizer with MuonW and improves both, while T2I similarity remains close across the three variants. This supports selective expert updates with decay at the tested settings. Runtime was not measured. \Cref{fig:ablation-optimizer-startup} shows the full shared early interval.

\paragraph{Pixel prediction head.}
A more elaborate output head does not improve the tested training setup overall. The convolutional decoder raises MSE and slightly lowers T2I similarity, with a small increase in editing similarity (\cref{fig:ablation-optimization}(b)). We retain the compact MLP head for its denoising and T2I behavior; this comparison is specific to these decoders.

\paragraph{Noise distribution.}
Sphere-normalized noise lowers both validation similarities without improving MSE (\cref{fig:ablation-optimization}(c)). We retain Gaussian noise for training and sampling.

\begin{figure}[!htb]
\centering
\includegraphics[width=0.94\textwidth]{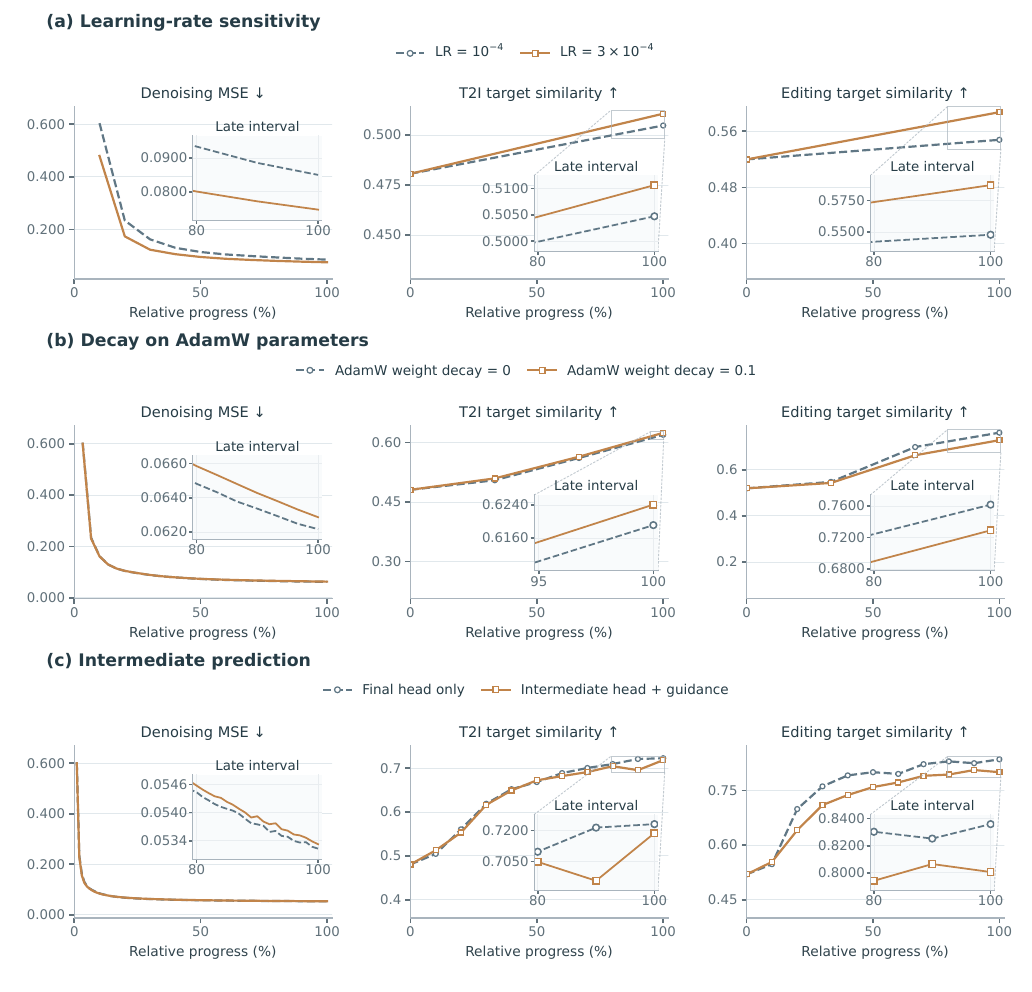}
\caption{\textbf{Image optimization must also preserve language modeling.} (a) A higher learning rate improves short-term image metrics; its text CE behavior is shown in \cref{fig:ablation-language}. (b) Decay on the AdamW parameter group. (c) An intermediate prediction head with auxiliary supervision and internal guidance at validation. The latter changes both training and sampling. MSE and the two target-image similarities are shown throughout; insets retain absolute units.}
\label{fig:ablation-regularization}
\end{figure}

\paragraph{Learning rate and selective decay.}
Adapting the backbone for pixels must also preserve its language objective. A higher learning rate improves short-term image metrics, but text CE rises after an initial decrease (\cref{fig:ablation-language} and \cref{fig:ablation-regularization}(a)). Image metrics alone would favor this setting despite its worse language modeling, so the higher rate does not enter the final training setup. Applying decay to the AdamW group also offers no gain: T2I similarity rises, while MSE and editing similarity worsen (\cref{fig:ablation-regularization}(b)). Decay is therefore confined to routed-expert MuonW updates.

\paragraph{Intermediate prediction.}
An auxiliary intermediate pixel head, combined with internal guidance at validation, worsens MSE and both validation similarities (\cref{fig:ablation-regularization}(c)). This tests a joint change to training and sampling and does not isolate auxiliary supervision. We use a single final pixel head.

\begin{figure}[!htb]
\centering
\begin{minipage}[c]{0.64\linewidth}
\includegraphics[width=\linewidth]{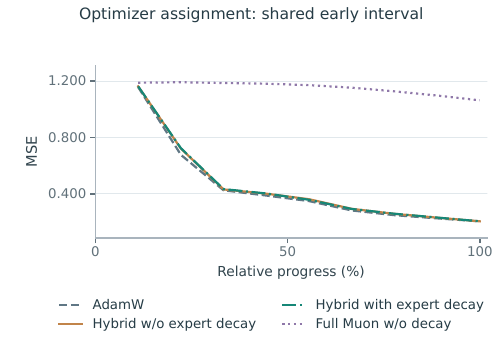}
\end{minipage}\hfill
\begin{minipage}[c]{0.33\linewidth}
\caption{\textbf{Optimizer assignment changes early adaptation.} Full Muon updates all eligible hidden matrices; the hybrid variants restrict it to routed experts. Curves cover the same early interval. Full Muon has validation only at initialization, so this control does not establish long-run quality or a runtime difference.}
\label{fig:ablation-optimizer-startup}
\end{minipage}
\par\vspace{10pt}
\begin{minipage}[c]{0.64\linewidth}
\includegraphics[width=\linewidth]{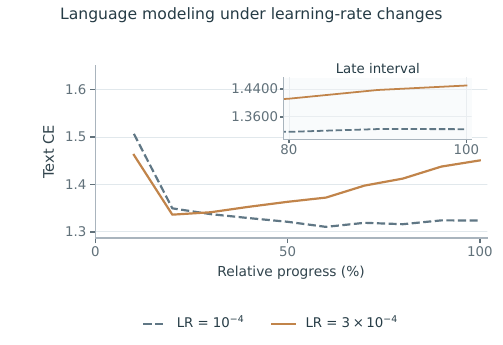}
\end{minipage}\hfill
\begin{minipage}[c]{0.33\linewidth}
\caption{\textbf{Image gains can conflict with language modeling.} Under the higher learning rate, text cross-entropy rises after an initial decrease. This is the language-side control for \cref{fig:ablation-regularization}(a); both trajectories retain their measured values.}
\label{fig:ablation-language}
\end{minipage}
\end{figure}

%% file: sections/semantic_comparison.tex
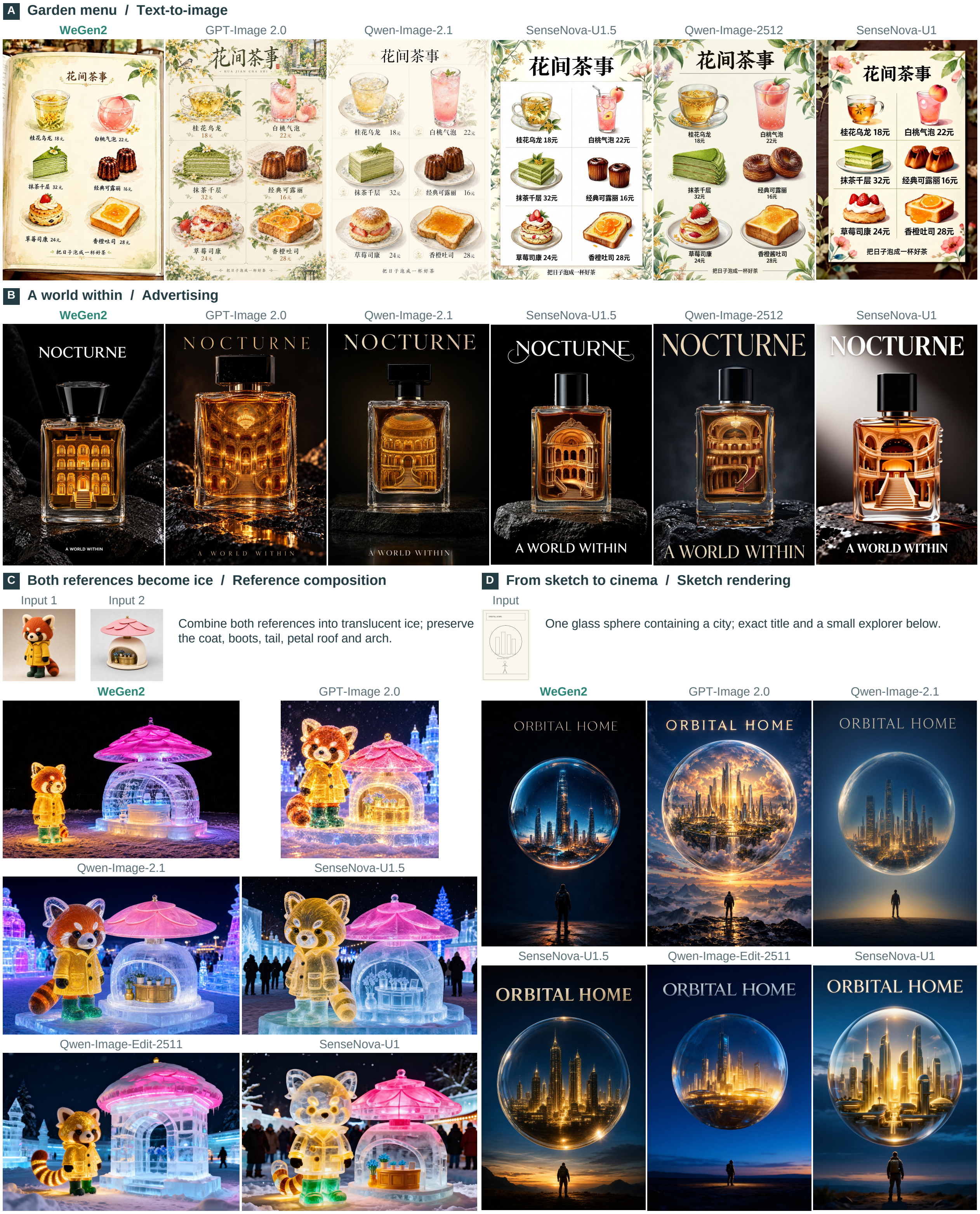
\begin{figure}[p]
\noindent\begin{minipage}{\textwidth}
\centering\captionsetup{hypcap=false,font=footnotesize,skip=3pt}
\input{figures/semantic_comparison/layout.tex}
\captionof{figure}{\textbf{Challenging native generation and editing (1/2).} Eight curated tasks span illustrated typography, miniature-world advertising, contrasting game environments, material conversion, sketch rendering, and reference-guided editing. Every case shows six model/tool outputs. All receive the same supplied prompts and references; we review two candidates per model and display the stronger one, including successful comparator outputs. Complete frames are placed proportionally in matched output panels without cropping or downsampling.}
\label{fig:semantic-comparison}
\end{minipage}
\end{figure}

\begin{figure}[p]
\noindent\begin{minipage}{\textwidth}
\centering\captionsetup{hypcap=false,font=footnotesize,skip=3pt,type=figure}
\ContinuedFloat
\input{figures/semantic_comparison/layout_page2}
\caption{\textbf{Challenging native generation and editing (2/2).} Comparators include GPT-Image 2.0, Qwen-Image-2.1, SenseNova-U1.5, Qwen-Image-2512 (generation) or Qwen-Image-Edit-2511 (editing)~\cite{qwenimage}, and SenseNova-U1~\cite{sensenova}. These selected qualitative examples do not estimate aggregate performance.}
\end{minipage}
\end{figure}
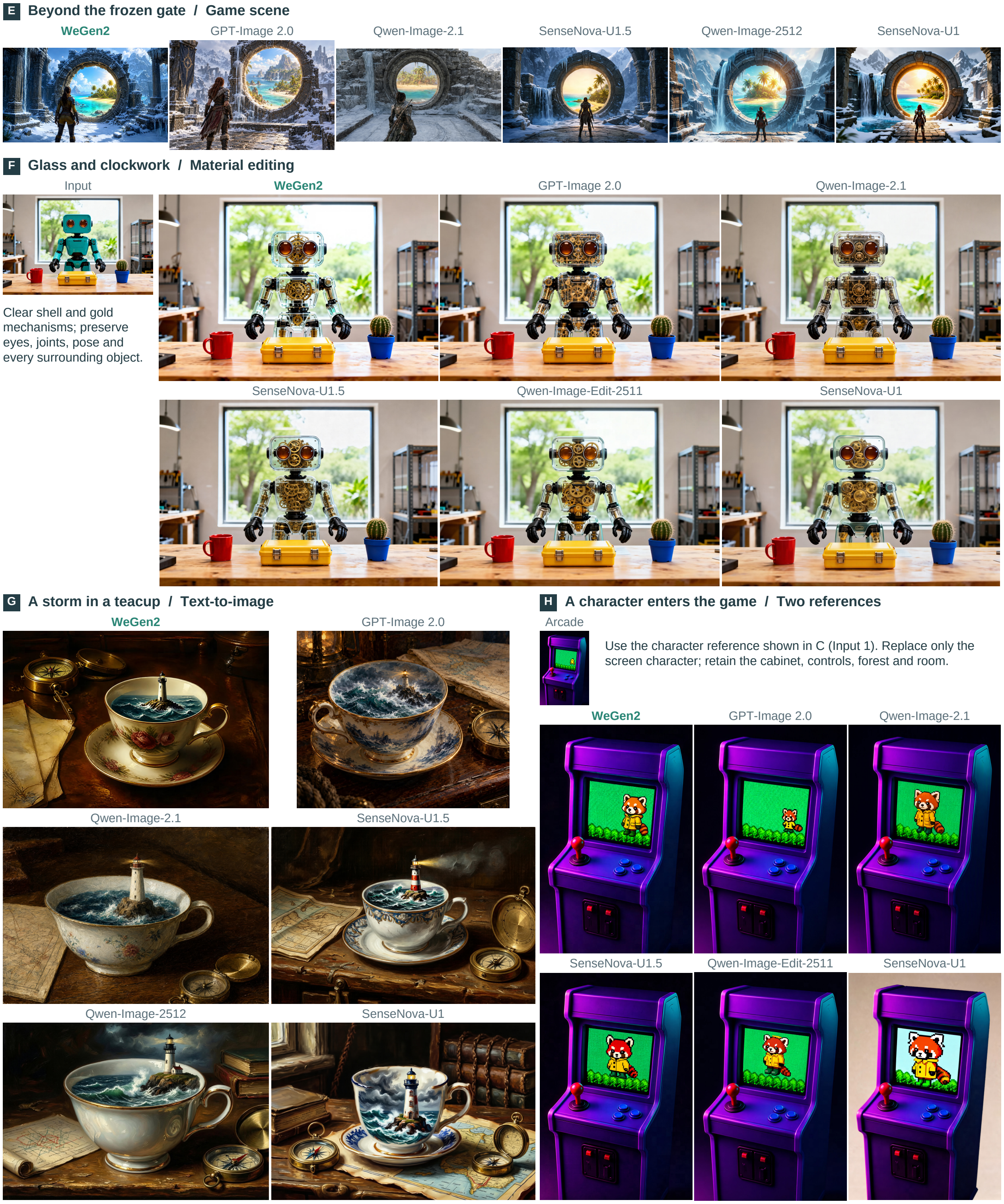

%% file: figures/semantic_comparison/layout.tex
\input{figures/semantic_comparison/layout_page1}

%% file: figures/semantic_comparison/layout_page2.tex
\begingroup
\setlength{\wegencomparisonwidth}{0.769977802442\textheight}
\ifdim\wegencomparisonwidth>\linewidth\setlength{\wegencomparisonwidth}{\linewidth}\fi
\begin{minipage}{\wegencomparisonwidth}
\input{figures/semantic_comparison/native_page2}
\end{minipage}
\endgroup

%% file: sections/limitations.tex
\section{Limitations and Broader Impact}
\label{app:limitations}
\paragraph{Scope of the evidence.}
The ablations are single-run development comparisons. They support the stated within-group trends, but do not establish scaling laws, equal-compute advantages, or the isolated contribution of every coupled change. Target-image CLIP similarity does not replace instruction or character-level evaluation. Published cross-model scores use different evaluation settings, and selected qualitative examples do not determine aggregate relative performance. The effect of caption-free video requires controls that separate visual history from additional frame supervision. Likewise, the early teacher comparison does not identify an optimal alignment schedule.

\paragraph{Architectural costs.}
Native pixel prediction still requires learning a visual representation. Two modality branches increase storage; generation uses more routed computation than understanding. Local expert orthogonalization leaves the model's other distributed communication requirements intact. Native image input modules and the compact pixel head need study on fine strokes, repeated structures, and unusual aspect ratios. Training cost and inference latency need direct measurement with matched inputs/outputs.

\paragraph{Use and impact.}
The model supports visual design and image manipulation, including realistic outputs that may be mistaken for documentary evidence. Deployment should identify synthetic content and assess representational bias and misleading use. Visual plausibility and legible text do not establish factual accuracy.

%% file: sections/conclusion.tex
\section{Conclusion}
We presented \model{}, a native unified model of visual creation as conditional pixel prediction from language and visual context. A-MoT preserves generation-specific access to image and timestep inputs, while A-MoE combines always-active shared experts with token-dependent routing. Training develops visual representations through early semantic alignment and prediction from visual history, then progresses in data composition and spatial resolution. The resulting 61B model supports detailed synthesis, bilingual typography, successive edits, and multi-reference composition. Benchmarks and development ablations characterize its capabilities and design tradeoffs; strict composition, knowledge-intensive construction, and long-sequence editing consistency remain areas for improvement. Controlled studies would clarify how the training schedule and visual-history supervision each contribute to context-preserving creation.

%% file: sections/appendix.tex
\input{sections/implementation_details}
\begingroup
\setlength{\parskip}{3pt plus 1pt}
\setlength{\LTpre}{6pt plus 2pt minus 1pt}
\setlength{\LTpost}{6pt plus 2pt minus 1pt}
\input{sections/benchmark_evaluation_details}

\input{sections/additional_design_ablations}
\input{sections/prompt_examples}

\input{sections/reproduction_note}

\endgroup
\input{sections/additional_visuals}

%% file: sections/implementation_details.tex
\section{Implementation Details}
\label{app:implementation}
This section gives the residual-update conventions, expert initialization, and sampling schedule used by \model{}. The main architecture and training objectives appear in \cref{sec:architecture,sec:training}. Across Alignment and Creation, PHT processes an estimated 4.65T packed multimodal tokens along the training trajectory of the reported checkpoint. This count excludes prior pretraining of the Qwen3-VL backbone.

\paragraph{Residual sources and update order.}
Both branches retain the input embedding and available Block AttnRes sums. Generation additionally exposes image and timestep features as independently weighted sources. The image source comes from the current noisy target, not a clean reference; its features vary across patches. The timestep source is shared across the patches of that image. Layer-specific maps project both sources to the decoder width. The first attention operation uses only the combined input embedding. In later layers, attention uses the preceding layer's projections; after attention, the current layer's projections replace them for the FFN. The next layer can then reuse these refreshed sources. This update occurs across network depth; a new denoising step recomputes the features from its own noisy image and timestep. Scoring vectors initially give uniform source weights.

\paragraph{Shared and routed experts.}
The shared expert contributes to every token without a router weight or an output gate. Its parameters are shared across tokens within one branch and layer, with separate copies for other branches and layers. Its output projection is initialized to zero. The router selects the token's routed experts, renormalizes their probabilities, and adds their weighted outputs to the shared output. Sequence-wise load balancing applies to the routed experts.

\paragraph{Task masks and target isolation.}
Text prediction is causal. Clean-image tokens attend bidirectionally within their image; response text can attend to that image, its prompt, and preceding response tokens. A noisy image attends bidirectionally within itself and to its permitted earlier context. Editing adds the source image, and multi-reference composition adds all ordered reference images. Visual-only training predicts frames from earlier clean frames, with causal ordering across frames. A clean frame used as history for a later target is masked from the prediction of that same frame. Thus the clean target cannot leak into its own denoising computation. Packed examples are mutually isolated. These conventions explain the task masks in Fig.~\ref{fig:training-schedule}; $T_i$, $C_i$, and $N_i$ index text, clean context, and noisy targets from zero within each task.

\paragraph{Resolution-dependent sampling.}
For an unshifted schedule coordinate $\bar t$ and positive image-size-dependent shift $\chi(N)$, where $N$ is the target image-token count, we use
\begin{equation}
 t=\frac{\bar t}{\bar t+(1-\bar t)/\chi(N)}.
\end{equation}
Both the predicted velocity and the integration increment use this shifted time. The sampling procedure and multi-turn inputs are described in \cref{app:prompts}.

%% file: sections/benchmark_evaluation_details.tex
\section{Benchmark Evaluation Protocol}
\label{app:benchmark_protocol}
We follow the released benchmark task requirements, metric definitions, and aggregation rules. This section records evaluation coverage and implementation differences needed to interpret the tables. Scores assess each benchmark's original task requirements.

\paragraph{Generation and coverage.}
Benchmark runs use EMA weights, 50 schedule points (49 Euler updates), text guidance 4.0, and image guidance 1.0. Unless noted below, outputs are $1024\times1024$. OneIG uses four outputs per prompt; the remaining benchmarks use one output per prescribed instruction or editing turn. We retain every included case and do not select outputs by quality. English and Chinese benchmark tracks are reported separately.

\paragraph{Scoring and implementation.}
Qwen-Image-Bench, OneIG, WISE\_Verified, and EdiVal use the released scoring criteria and components with local runtime adaptations. ImgEdit, GEdit, OmniContext, TIIF, PRISM, MICo, and UnicBench also use the released rubrics. 
Reviews score visible fulfillment of each criterion; missing components are not assigned estimated scores. 
Published reference rows retain their source-specific generation and evaluation settings. Invalid technical responses are retried under unchanged task requirements; valid low scores remain in the aggregates.

\paragraph{Qwen-Image-Bench.}
\label{app:qwen_protocol}
Both language tracks cover all 1000 tasks. Overall aggregates valid components hierarchically within each task, then averages tasks; unavailable native components follow the release's exclusion rule. The local scorer retains the released metric computation with a compatible recurrent-attention implementation. Incomplete structured scoring responses are retried with a larger output allowance; valid components remain fixed. Overall is 52.58 in English and 52.98 in Chinese.

\paragraph{OneIG-Bench.}
\label{app:oneig_protocol}
English covers 1120 prompts and Chinese covers 1320, with four samples per prompt. The released alignment, text, reasoning, style, and diversity subsets overlap; each dimension is computed on its designated subset. Overall is their unweighted mean before rounding. We follow the released language-specific text-scoring formulas and preserve full-size image inputs. All five dimensions are reported in \cref{tab:oneig}.

\input{sections/visual_review_details}

\paragraph{TIIF-Bench.}
\label{app:tiif_prism}
We use the complete released testmini split: 277 paired short and long descriptions, distinct from the larger 5000-prompt collection~\cite{tiif}. Short and long descriptions are separate benchmark tracks, each scored against its released evaluation questions. Question accuracy is pooled within each fine-grained dimension; Overall equally weights the nine semantic groups. The text column uses question-based evaluation, not the optional OCR metric. \Cref{tab:tiif} reports both complete tracks.

\input{sections/benchmark_prism_protocol}

\subsection{MICo and UnicBench}
\label{app:mico_unicbench}
\paragraph{MICo-Bench.}
All 897 cases use every ordered source image~\cite{mico}. The evaluation follows the released task and source-preservation criteria. The per-output score is
\begin{equation}
 S_{\mathrm{MICo}}=W\sqrt{\mathrm{PF}\,\mathrm{SR}}\sqrt{\mathrm{N}\,\mathrm{A}},
\end{equation}
where prompt following (PF), source resemblance (SR), naturalness (N), and freedom from defects (A) lie in $[0,10]$. The preservation weight $W\in[0,1]$ averages source-element preservation. We retain the released face-similarity criterion for human sources and the presence criterion for other sources. Overall pools all output scores on $[0,100]$. \Cref{tab:mico} reports Overall of 54.22 and all four category scores.

\paragraph{UnicBench.}
All 1100 sources are evaluated with their English and Chinese instructions, covering 22 subtasks~\cite{unicedit}. Outputs preserve source aspect ratios, with dimensions in multiples of 32 and at most $1024^2$ pixels. Ordinary cases use the geometric mean of instruction following (IF), non-edit consistency (NC), and visual quality (VQ). The 250 reasoning cases additionally include reasoning accuracy (RA). Overall averages these per-case scores over all 1100 cases; the RA column averages only its applicable subset. Our review follows the released rubrics. Both complete language tracks are reported.

\input{sections/benchmark_wise_protocol}
\input{sections/benchmark_edival_protocol}
\input{sections/benchmark_wegenbench_appendix}

%% file: sections/visual_review_details.tex
\paragraph{GEdit-Bench.}
\label{app:gedit_protocol}
We evaluate 605 of 606 instruction--reference pairs in each language~\cite{step1xedit}; one pre-existing exclusion of a sexualized body-alteration request applies to both language tracks. Semantic consistency (SC) is the minimum of edit success and non-target preservation; perceptual quality (PQ) is the minimum of naturalness and freedom from defects. Overall averages per-image $\sqrt{\mathrm{SC}\,\mathrm{PQ}}$ within categories, then equally weights the 11 categories. Images follow released area-based resizing to approximately $512^2$ pixels.
The full category results appear in \cref{tab:review_gedit_en,tab:review_gedit_zh}.

\begingroup
\footnotesize

\setlength{\LTleft}{0pt plus 1fill}\setlength{\LTright}{0pt plus 1fill}
\begin{longtable}{@{\extracolsep{\fill}}lrrrrrrr@{}}
\caption{\textbf{GEdit results by edit category (English).} Original and enhanced prompts use the same 605 of 606 instruction--reference pairs; one task is excluded from both conditions. Scores retain the released 0--10 definitions and equal weighting of the 11 category means.}\label{tab:review_gedit_en}\label{tab:review_gedit_bilingual}\\
\toprule
& & \multicolumn{3}{c}{Without PE} & \multicolumn{3}{c}{With PE}\\
\cmidrule(lr){3-5}\cmidrule(lr){6-8}
Category & $N$ & SC & PQ & Overall & SC & PQ & Overall\\\midrule
\endfirsthead
\caption[]{\textbf{GEdit results by edit category (English)} (continued).}\\
\toprule
& & \multicolumn{3}{c}{Without PE} & \multicolumn{3}{c}{With PE}\\
\cmidrule(lr){3-5}\cmidrule(lr){6-8}
Category & $N$ & SC & PQ & Overall & SC & PQ & Overall\\\midrule
\endhead
\midrule
\multicolumn{8}{r}{\footnotesize\itshape Continued on next page}\\
\endfoot
\bottomrule
\endlastfoot
Background & 40 & 8.43 & 8.43 & 8.42 & 8.82 & 8.22 & 8.50 \\*
Color & 40 & 8.88 & 8.68 & 8.74 & 9.15 & 8.43 & 8.62 \\
Material & 40 & 7.85 & 8.30 & 7.91 & 8.38 & 8.10 & 8.16 \\
Motion & 40 & 7.92 & 8.18 & 7.99 & 8.35 & 7.83 & 8.06 \\
Human appearance & 69 & 7.29 & 8.46 & 7.69 & 7.77 & 8.16 & 7.89 \\
Style & 60 & 8.28 & 8.00 & 8.12 & 8.82 & 8.12 & 8.45 \\
Subject addition & 60 & 7.97 & 8.47 & 7.95 & 8.08 & 8.02 & 8.02 \\
Subject removal & 57 & 7.02 & 8.16 & 6.97 & 7.98 & 8.26 & 8.04 \\
Subject replacement & 60 & 8.28 & 8.38 & 8.32 & 7.38 & 7.98 & 7.52 \\*
Text & 99 & 7.09 & 8.47 & 7.32 & 6.95 & 7.87 & 7.23 \\*
Tone & 40 & 7.55 & 8.18 & 7.74 & 8.47 & 8.25 & 8.32 \\*
\midrule
Category macro & 605 & 7.87 & 8.34 & 7.92 & 8.20 & 8.11 & 8.07 \\
\end{longtable}
\endgroup

\begingroup
\footnotesize

\setlength{\LTleft}{0pt plus 1fill}\setlength{\LTright}{0pt plus 1fill}
\begin{longtable}{@{\extracolsep{\fill}}lrrrrrrr@{}}
\caption{\textbf{GEdit results by edit category (Chinese).} Original and enhanced prompts use the same 605 of 606 instruction--reference pairs; one task is excluded from both conditions. Scores retain the released 0--10 definitions and equal weighting of the 11 category means.}\label{tab:review_gedit_zh}\\
\toprule
& & \multicolumn{3}{c}{Without PE} & \multicolumn{3}{c}{With PE}\\
\cmidrule(lr){3-5}\cmidrule(lr){6-8}
Category & $N$ & SC & PQ & Overall & SC & PQ & Overall\\\midrule
\endfirsthead
\caption[]{\textbf{GEdit results by edit category (Chinese)} (continued).}\\
\toprule
& & \multicolumn{3}{c}{Without PE} & \multicolumn{3}{c}{With PE}\\
\cmidrule(lr){3-5}\cmidrule(lr){6-8}
Category & $N$ & SC & PQ & Overall & SC & PQ & Overall\\\midrule
\endhead
\midrule
\multicolumn{8}{r}{\footnotesize\itshape Continued on next page}\\
\endfoot
\bottomrule
\endlastfoot
Background & 40 & 8.00 & 8.43 & 8.11 & 8.90 & 8.43 & 8.64 \\*
Color & 40 & 8.30 & 8.65 & 8.31 & 8.95 & 8.53 & 8.49 \\
Material & 40 & 6.88 & 8.10 & 7.04 & 7.90 & 7.97 & 7.73 \\
Motion & 40 & 7.05 & 8.32 & 7.10 & 8.72 & 8.10 & 8.37 \\
Human appearance & 69 & 6.88 & 8.38 & 7.36 & 7.70 & 8.33 & 7.95 \\
Style & 60 & 8.23 & 8.37 & 8.27 & 8.98 & 8.28 & 8.62 \\
Subject addition & 60 & 7.33 & 8.25 & 7.55 & 8.55 & 8.40 & 8.44 \\
Subject removal & 57 & 3.26 & 8.14 & 3.42 & 7.98 & 8.37 & 7.91 \\
Subject replacement & 60 & 6.67 & 8.18 & 7.03 & 7.73 & 8.23 & 7.86 \\*
Text & 99 & 7.09 & 8.33 & 7.42 & 7.23 & 7.84 & 7.39 \\*
Tone & 40 & 7.75 & 8.18 & 7.78 & 8.30 & 8.30 & 8.25 \\*
\midrule
Category macro & 605 & 7.04 & 8.30 & 7.22 & 8.27 & 8.25 & 8.15 \\
\end{longtable}
\endgroup

\paragraph{ImgEdit Basic.}
\label{app:imgedit_protocol}
We evaluate all 737 released metadata cases, while the benchmark report describes 734~\cite{imgedit}. Each output receives three reviews, averaged per image. The rubric uses three integer criteria on a 1--5 scale; the primary edit criterion caps the other two. Per-image and per-category rounding follow the released implementation. Overall equally weights the nine category means; the pooled image mean is reported separately. Reviews use original-resolution images. \Cref{tab:review_imgedit_en} reports every category.

\begingroup
\footnotesize

\setlength{\LTleft}{0.16\textwidth plus 1fill}\setlength{\LTright}{0.16\textwidth plus 1fill}
\begin{longtable}{@{\extracolsep{\fill}}lrrrr@{}}
\caption{\textbf{Category-level results: ImgEdit Basic (EN).} Both conditions cover all 737 cases, with three reviews per output, averaged per image. W/T/L denotes per-case PE wins/ties/losses.}\label{tab:review_imgedit_en}\\
\toprule
Category & $N$ & w/o PE & w/ PE & W/T/L\\\midrule
\endfirsthead
\caption[]{\textbf{Category-level results: ImgEdit Basic (EN)} (continued).}\\
\toprule
Category & $N$ & w/o PE & w/ PE & W/T/L\\\midrule
\endhead
\midrule
\multicolumn{5}{r}{\footnotesize\itshape Continued on next page}\\
\endfoot
\bottomrule
\endlastfoot
Add & 95 & 4.24 & 4.34 & 43/29/23 \\*
Adjust & 94 & 3.97 & 4.04 & 43/12/39 \\
Extract & 117 & 2.48 & 3.95 & 104/1/12 \\
Replace & 92 & 3.94 & 4.09 & 51/9/32 \\
Remove & 86 & 3.83 & 4.39 & 45/17/24 \\
Background & 94 & 3.37 & 4.02 & 66/10/18 \\
Style & 100 & 4.34 & 4.34 & 0/100/0 \\
Hybrid & 23 & 3.27 & 3.66 & 17/1/5 \\*
Action & 36 & 2.93 & 4.56 & 29/1/6 \\*
\midrule
Category macro & 737 & 3.60 & 4.15 & 398/180/159 \\*
Pooled image mean & 737 & 3.65 & 4.16 &  \\
\end{longtable}
\endgroup

\paragraph{OmniContext.}
\label{app:omnicontext_protocol}
We evaluate all 400 prompts, with 50 per category and all ordered references~\cite{omnigen2}. Prompt following (PF) uses the general rubric; subject consistency (SC) uses the scene-aware variant where applicable. Overall averages per-image $\sqrt{\mathrm{PF}\,\mathrm{SC}}$ within and across the eight categories, rather than taking the geometric mean of aggregate PF and SC. Reference preprocessing follows the release. \Cref{tab:review_omnicontext_en} reports all eight categories.

\begingroup
\footnotesize

\setlength{\LTleft}{0pt plus 1fill}\setlength{\LTright}{0pt plus 1fill}
\begin{longtable}{@{\extracolsep{\fill}}lrrrrrrr@{}}
\caption{\textbf{Category-level results: OmniContext (EN).} Original prompts and PE use the same 400 cases, with 50 per category. Overall averages per-image $\sqrt{\mathrm{PF}\,\mathrm{SC}}$.}\label{tab:review_omnicontext_en}\\
\toprule
& & \multicolumn{3}{c}{Without PE} & \multicolumn{3}{c}{With PE}\\
\cmidrule(lr){3-5}\cmidrule(lr){6-8}
Category & $N$ & PF & SC & Overall & PF & SC & Overall\\\midrule
\endfirsthead
\caption[]{\textbf{Category-level results: OmniContext (EN)} (continued).}\\
\toprule
& & \multicolumn{3}{c}{Without PE} & \multicolumn{3}{c}{With PE}\\
\cmidrule(lr){3-5}\cmidrule(lr){6-8}
Category & $N$ & PF & SC & Overall & PF & SC & Overall\\\midrule
\endhead
\midrule
\multicolumn{8}{r}{\footnotesize\itshape Continued on next page}\\
\endfoot
\bottomrule
\endlastfoot
Multi character & 50 & 6.78 & 7.00 & 6.67 & 8.42 & 8.22 & 8.23 \\*
Multi character object & 50 & 8.78 & 8.66 & 8.69 & 9.16 & 8.86 & 8.99 \\
Multi object & 50 & 8.30 & 8.62 & 8.36 & 8.98 & 8.64 & 8.78 \\
Scene character & 50 & 6.62 & 6.42 & 6.41 & 9.28 & 8.48 & 8.85 \\
Scene character object & 50 & 8.36 & 8.50 & 8.40 & 9.06 & 8.54 & 8.78 \\
Scene object & 50 & 8.52 & 8.40 & 8.44 & 8.82 & 8.70 & 8.74 \\*
Single character & 50 & 8.76 & 8.80 & 8.73 & 8.78 & 8.78 & 8.73 \\*
Single object & 50 & 8.84 & 9.00 & 8.85 & 8.60 & 8.78 & 8.59 \\*
\midrule
Category macro & 400 & 8.12 & 8.18 & 8.07 & 8.89 & 8.62 & 8.71 \\
\end{longtable}
\endgroup

%% file: sections/benchmark_prism_protocol.tex
\paragraph{PRISM-Bench.}
\label{app:prism_protocol}
Each language contains 700 prompts, with 100 in each of seven categories~\cite{prism}. Category-specific rubrics score alignment and aesthetics on $[0,10]$. We average both criteria over the prescribed images and multiply by ten to match the leaderboard scale. We follow the original task and category rubric. Full-track Overall is 86.03 in English and 86.77 in Chinese.

%% file: sections/benchmark_wise_protocol.tex
\subsection{WISE\_Verified}
\label{app:wise_protocol}
We use all 1000 prompts of WISE\_Verified~\cite{wise,wiseleaderboard}: 400 Culture prompts and 120 each for Time, Space, Biology, Physics, and Chemistry. Binary scores give a pooled percentage accuracy; equivalently, Overall weights Culture by 0.40 and each other category by 0.12. WISE\_Verified revises both tasks and evaluation relative to legacy WISE, so their scores are reported separately. We follow the released scoring inputs, binary parsing, retry rule, and aggregation, with a local inference backend. The complete result is 85.30.

%% file: sections/benchmark_edival_protocol.tex
\subsection{EdiVal-Bench}
\label{app:edival}
EdiVal-Bench~\cite{chen2025edival} contains 572 three-turn sessions across nine editing task types. Each output becomes the next turn's input; all 1716 intermediate outputs are evaluated. We generate at $1024\times1024$ and resize each output to $512\times512$ RGB with Lanczos resampling for the next turn, following the released multi-turn input convention.

Instruction following (IF) at turn $t$ is the proportion of sessions whose edits all succeed through that turn. Content consistency (CC) averages the applicable object- and background-consistency means. Following the benchmark, we compute $O_t=\sqrt{\mathrm{IF}_t\,\mathrm{CC}_t}$ on the percentage scale. The pooled score in our overview is $O=\sqrt{\overline{\mathrm{IF}}\,\overline{\mathrm{CC}}}$, with means over the three turns; it is not the mean of $O_t$. The separately reported image-quality reward does not enter this aggregate.

We use the released open scoring pipeline with local execution. Seven background-change instructions omit syntax required by its parser; for those syntax failures, evaluation uses the benchmark's equivalent bracketed annotation. Visual questions and scoring criteria remain unchanged. Pooled $O$ is 63.53, with mean IF of 47.90 and mean CC of 84.25. All turns and sessions enter the aggregate, including unsuccessful edits.

%% file: sections/benchmark_wegenbench_appendix.tex
\section{Additional Evaluation on WeGenBench}
\label{app:wegenbench}
WeGenBench~\cite{wegenbench2026} separates semantic alignment, aesthetics, and visual text rendering. It defines eight metrics, without a single benchmark-wide Overall. \Cref{tab:wegenbench_original,tab:wegenbench_additional} retain the published model names, inference modes, and numerical precision. Higher is better for every column; GNED is reported as a similarity score.

\input{sections/benchmark_wegenbench_original_table}

\paragraph{Coverage and metrics.}
We evaluate all 2000 General prompts, equally split between Chinese and English, and all 1972 Text prompts in the evaluated release: 1000 Chinese and 972 from Text-EN v2. The original report instead uses 2000 Text prompts. One image is generated per prompt with the settings in \cref{app:benchmark_protocol}. Aggregates weight cases equally, so the Text aggregate weights languages by their actual counts. We follow the benchmark's task and metric definitions. All metrics retain released scoring components with local runtime adaptations. The reported character $F_1$ belongs to the text-quality scoring pipeline, not the separate OCR pipeline. As prescribed by that pipeline, unparseable recognition outputs become empty strings and remain in the denominator. AM is unreported because its aesthetic anchor images were not released.

\paragraph{Results.}
WeGen2 scores 7.912 on General CoT, 0.750 on Text GNED, and 0.776 on character $F_1$. All prescribed cases enter each aggregate; \cref{tab:wegenbench_original,tab:wegenbench_additional} retain every available metric.

\input{sections/benchmark_wegenbench_additional_table}

\paragraph{Published references.}
\Cref{tab:wegenbench_original} reproduces the benchmark paper's comparison. \Cref{tab:wegenbench_additional} adds seven configurations from WeLM-Image~\cite{welmimage2026} and retains its four differing reference rows separately. Conflicting reports are not averaged, model versions are not interchanged, and unreported cells remain blank.

%% file: sections/benchmark_wegenbench_original_table.tex
\begingroup
\scriptsize
\setlength{\tabcolsep}{3pt}

\setlength{\LTleft}{0pt plus 1fill}\setlength{\LTright}{0pt plus 1fill}
\begin{longtable}{@{\extracolsep{\fill}}lrrrrrrrr@{}}
\caption{\textbf{WeGenBench: original published references and our results.} Reference rows reproduce WeGenBench~\cite{wegenbench2026}, Table~4. QA and the five text metrics use a 0--1 scale, CoT a 1--10 scale, and AM a 0--5 scale; all are higher-is-better. Inference-mode suffixes follow the source. NR denotes not reported. We evaluate 2000 General and 1972 Text prompts, using Text-EN v2 and QA/OCR evaluator (\cref{app:wegenbench}); the original report uses 2000 Text prompts. Rows give cross-protocol context, not an identical-protocol ranking.}\label{tab:wegenbench_original}\\
\toprule
& \multicolumn{2}{c}{Alignment} & Aesthetics & \multicolumn{5}{c}{Visual text rendering} \\
\cmidrule(lr){2-3}\cmidrule(lr){4-4}\cmidrule(lr){5-9}
Model & QA & CoT & AM & $\mathrm{Sim}_{\rm edit}$ & $\mathrm{Acc}_{\rm sen}$ & $\mathrm{Score}_{\rm qua}$ & GNED & $\mathrm{Char}_{\rm F1}$ \\
\midrule
\endfirsthead
\caption[]{\textbf{WeGenBench: original published references and our results} (continued).}\\
\toprule
& \multicolumn{2}{c}{Alignment} & Aesthetics & \multicolumn{5}{c}{Visual text rendering} \\
\cmidrule(lr){2-3}\cmidrule(lr){4-4}\cmidrule(lr){5-9}
Model & QA & CoT & AM & $\mathrm{Sim}_{\rm edit}$ & $\mathrm{Acc}_{\rm sen}$ & $\mathrm{Score}_{\rm qua}$ & GNED & $\mathrm{Char}_{\rm F1}$ \\
\midrule
\endhead
\midrule
\multicolumn{9}{r}{\footnotesize\itshape Continued on next page}\\
\endfoot
\bottomrule
\endlastfoot
\multicolumn{9}{c}{\emph{Closed-source models}} \\*
GPT-Image-2 & 0.97 & 8.95 & 2.84 & 0.50 & 0.57 & 0.88 & 0.52 & 0.56 \\*
Seedream-4.5 & 0.96 & 8.74 & 2.81 & 0.74 & 0.59 & 0.93 & 0.76 & 0.79 \\
Nano-banana-2 & 0.97 & 8.71 & 2.77 & 0.38 & 0.55 & 0.86 & 0.45 & 0.49 \\
\midrule
\multicolumn{9}{c}{\emph{Open-source models}} \\*
GLM-Image & 0.86 & 6.23 & 2.58 & 0.73 & 0.56 & 0.92 & 0.74 & 0.78 \\
FLUX.2-dev & 0.93 & 7.91 & 2.69 & 0.51 & 0.38 & 0.76 & 0.55 & 0.58 \\
Qwen-Image & 0.91 & 7.44 & 2.56 & 0.45 & 0.33 & 0.61 & 0.43 & 0.46 \\
Qwen-Image-2512 & 0.90 & 7.43 & 2.70 & 0.62 & 0.43 & 0.72 & 0.57 & 0.59 \\
Z-Image & 0.92 & 7.65 & 2.44 & 0.50 & 0.53 & 0.78 & 0.52 & 0.55 \\
Z-Image-Turbo & 0.90 & 7.26 & 2.67 & 0.67 & 0.50 & 0.87 & 0.69 & 0.73 \\
HunyuanImage-3.0-Inst. (image) & 0.95 & 8.26 & 2.65 & 0.63 & 0.56 & 0.88 & 0.66 & 0.69 \\
HunyuanImage-3.0-Inst. (think\_re.) & 0.95 & 8.32 & 2.74 & 0.56 & 0.56 & 0.90 & 0.57 & 0.63 \\
HunyuanImage-3.0-Inst.-D (image) & 0.93 & 8.00 & 2.62 & 0.66 & 0.50 & 0.85 & 0.67 & 0.70 \\
HunyuanImage-3.0-Inst.-D (think\_re.) & 0.94 & 8.08 & 2.70 & 0.57 & 0.54 & 0.89 & 0.57 & 0.63 \\
Ernie-Image-Turbo (pe) & 0.92 & 7.72 & 2.59 & 0.60 & 0.56 & 0.90 & 0.61 & 0.65 \\
Ernie-Image-Turbo (no-PE) & 0.92 & 7.87 & 2.65 & 0.70 & 0.56 & 0.89 & 0.71 & 0.75 \\
SenseNova-U1-8B-MoT & 0.92 & 7.72 & 2.38 & 0.68 & 0.52 & 0.90 & 0.71 & 0.74 \\
SenseNova-U1-8B-MoT-think & 0.93 & 7.81 & 2.41 & 0.68 & 0.51 & 0.88 & 0.70 & 0.72 \\*
HiDream-O1 & 0.87 & 6.11 & 2.30 & 0.49 & 0.54 & 0.78 & 0.56 & 0.57 \\*
\midrule
\textbf{\model{}} (w/o PE) & 0.859 & 7.316 & NR & 0.747 & 0.556 & 0.867 & 0.722 & 0.751 \\*
\textbf{\model{}} (w/ PE) & 0.891 & 7.912 & NR & 0.776 & 0.583 & 0.887 & 0.750 & 0.776 \\
\end{longtable}
\endgroup

%% file: sections/benchmark_wegenbench_additional_table.tex
\begingroup
\scriptsize
\setlength{\tabcolsep}{3pt}

\setlength{\LTleft}{0pt plus 1fill}\setlength{\LTright}{0pt plus 1fill}
\begin{longtable}{@{\extracolsep{\fill}}lrrrrrrrr@{}}
\caption{\textbf{WeGenBench: additional configurations and source-specific measurements.} Public results follow Table~12 of WeLM-Image~\cite{welmimage2026}, with the same metrics and scales as \cref{tab:wegenbench_original}. Rows add configurations absent from that table and retain measurements that differ between the two source reports; model groups follow the source report. Nine reference rows identical to \cref{tab:wegenbench_original} are omitted. Model names and suffixes follow this source; Nano-Banana-Pro and Nano-banana-2 are not merged. NR preserves missing source values. Our results are repeated for convenience; the protocol differences in \cref{app:wegenbench} still apply.}\label{tab:wegenbench_additional}\\
\toprule
& \multicolumn{2}{c}{Alignment} & Aesthetics & \multicolumn{5}{c}{Visual text rendering} \\
\cmidrule(lr){2-3}\cmidrule(lr){4-4}\cmidrule(lr){5-9}
Model & QA & CoT & AM & $\mathrm{Sim}_{\rm edit}$ & $\mathrm{Acc}_{\rm sen}$ & $\mathrm{Score}_{\rm qua}$ & GNED & $\mathrm{Char}_{\rm F1}$ \\
\midrule
\endfirsthead
\caption[]{\textbf{WeGenBench: additional configurations and source-specific measurements} (continued).}\\
\toprule
& \multicolumn{2}{c}{Alignment} & Aesthetics & \multicolumn{5}{c}{Visual text rendering} \\
\cmidrule(lr){2-3}\cmidrule(lr){4-4}\cmidrule(lr){5-9}
Model & QA & CoT & AM & $\mathrm{Sim}_{\rm edit}$ & $\mathrm{Acc}_{\rm sen}$ & $\mathrm{Score}_{\rm qua}$ & GNED & $\mathrm{Char}_{\rm F1}$ \\
\midrule
\endhead
\midrule
\multicolumn{9}{r}{\footnotesize\itshape Continued on next page}\\
\endfoot
\bottomrule
\endlastfoot
\multicolumn{9}{c}{\emph{Closed-source models}} \\*
Nano-Banana-Pro & 0.97 & 8.71 & 2.77 & 0.38 & 0.55 & 0.86 & 0.45 & 0.49 \\*
Qwen-Image-3.0 & 0.96 & 8.76 & 2.76 & 0.51 & 0.46 & 0.92 & 0.55 & 0.58 \\
Seedream-5.0-Pro & 0.97 & 8.87 & 2.57 & NR & NR & NR & NR & NR \\
\midrule
\multicolumn{9}{c}{\emph{Open-source models}} \\*
Boogu-Image-0.1-Base & 0.93 & 7.93 & 2.64 & 0.64 & 0.53 & 0.84 & 0.69 & 0.72 \\
Boogu-Image-0.1-Turbo & 0.93 & 8.01 & 2.54 & 0.55 & 0.51 & 0.86 & 0.65 & 0.70 \\
WeLM-Image & 0.95 & 7.96 & 2.65 & 0.76 & 0.64 & 0.84 & 0.74 & 0.73 \\
WeLM-Image-Turbo-8step & 0.95 & 8.02 & 2.69 & 0.70 & 0.58 & 0.86 & 0.61 & 0.64 \\
GLM-Image & 0.85 & 6.23 & 2.58 & 0.73 & 0.56 & 0.92 & 0.74 & 0.78 \\
HiDream-O1-Image & 0.87 & 6.11 & 2.30 & 0.49 & 0.54 & 0.79 & 0.56 & 0.57 \\
SenseNova-U1-8B-MoT & 0.93 & 7.72 & 2.41 & 0.68 & 0.51 & 0.88 & 0.70 & 0.72 \\*
SenseNova-U1-8B-MoT-CoT & 0.92 & 7.81 & 2.38 & 0.68 & 0.52 & 0.90 & 0.70 & 0.74 \\*
\midrule
\textbf{\model{}} (w/o PE) & 0.859 & 7.316 & NR & 0.747 & 0.556 & 0.867 & 0.722 & 0.751 \\*
\textbf{\model{}} (w/ PE) & 0.891 & 7.912 & NR & 0.776 & 0.583 & 0.887 & 0.750 & 0.776 \\
\end{longtable}
\endgroup

%% file: sections/additional_design_ablations.tex
\section{Additional Design Studies}
\label{sec:negative}
We also test whether attention gates and additional expert regularizers complement the adopted training signals. These additions offer no gain overall; the low-weight router-variance setting warrants longer evaluation.
\begin{figure}[!htb]
\centering
\includegraphics[width=\textwidth]{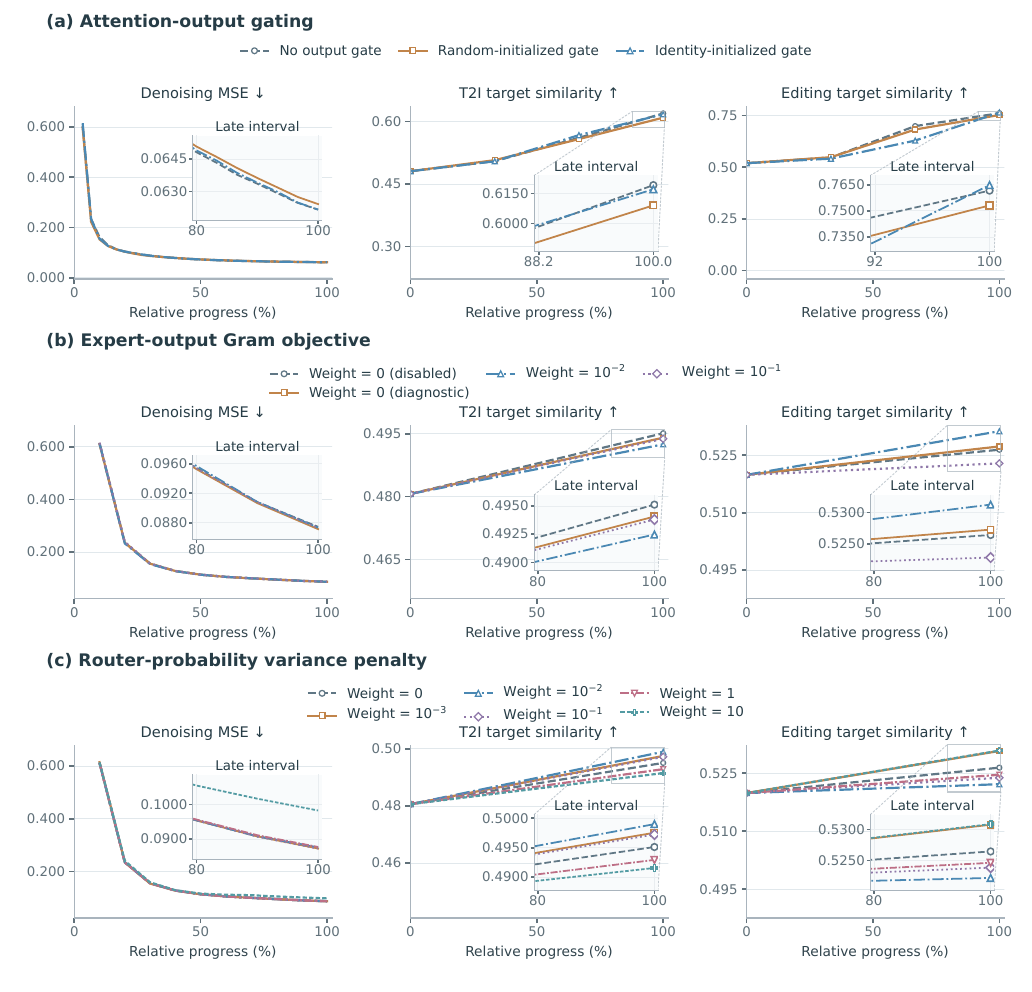}
\caption{\textbf{Alternative gates and specialization objectives.} Rows compare (a) random-initialized sigmoid and identity-initialized attention gates, (b) expert-output Gram penalties, and (c) router-variance penalties. Columns show denoising MSE and target-image similarity for generation and editing. The lowest tested variance weight improves all three metrics over the short interval; larger weights do not retain that joint benefit. The diagnostic-only Gram variant computes the statistic without applying its gradient. The five nonzero variance weights are $10^{-3}$, $10^{-2}$, $10^{-1}$, $1$, and $10$. The specialization runs do not establish long-run behavior.}
\label{fig:ablation-negative}
\end{figure}

\paragraph{Attention-output gating.}
Random-initialized sigmoid gating~\cite{gated} worsens all three image metrics; the identity-initialized variant largely preserves denoising MSE but exchanges lower T2I similarity for higher editing similarity (\cref{fig:ablation-negative}(a)). Neither gives a broad improvement over the ungated configuration. We omit this gate, which scales attention channels rather than selecting among the depth and conditioning sources used by A-MoT.

\paragraph{Expert-output Gram and router-variance losses.}
These objectives encourage less-correlated expert outputs and more concentrated per-token routing, respectively. Router variance acts across experts for each token; load balancing regulates expert usage across tokens. The off-diagonal cosine Gram penalty~\cite{specialization} offers no gain (\cref{fig:ablation-negative}(b)). The negative router-variance penalty is sensitive to its coefficient: the lowest tested weight improves all three metrics within the short comparison, while larger weights lose that joint benefit and the strongest weight worsens denoising substantially (panel (c)). Low-weight variance regularization remains a candidate for longer evaluation. Neither objective enters the final training setup.

%% file: sections/prompt_examples.tex
\section{Prompt Enhancement Examples}
\label{app:prompt_examples}
The recorded prompt pairs in \cref{tab:pe_prompt_examples} illustrate the inputs before and after prompt enhancement. Quantitative comparisons appear in \cref{app:pe_ablation}.
\input{sections/pe_prompt_examples}

%% file: sections/pe_prompt_examples.tex
\begingroup
\small
\renewcommand{\arraystretch}{1.05}
\begin{longtable}{@{}>{\raggedright\arraybackslash}p{0.27\textwidth}@{\hspace{12pt}}>{\raggedright\arraybackslash}p{\dimexpr0.73\textwidth-12pt\relax}@{}}
\caption{\textbf{Original and enhanced prompts.} Four recorded pairs, shown verbatim.}
\label{tab:pe_prompt_examples}\\
\toprule
\textbf{Original prompt (w/o PE)} & \textbf{Enhanced prompt (w/ PE)} \\
\midrule
\endfirsthead
\caption[]{\textbf{Original and enhanced prompts} (continued).}\\
\toprule
\textbf{Original prompt (w/o PE)} & \textbf{Enhanced prompt (w/ PE)} \\
\midrule
\endhead
\midrule
\multicolumn{2}{r}{\footnotesize\itshape Continued on next page}\\
\endfoot
\bottomrule
\endlastfoot
\multicolumn{2}{@{}l@{}}{\textbf{(a) Cultural subject}} \\*[2pt]
The round pastry most commonly shared during Mid-Autumn Festival family gatherings in mainland China & Traditional mooncakes shared during the Chinese Mid-Autumn Festival. Several round golden-brown pastries with ornate molded patterns on their tops sit on a small plate, with one cut open to reveal a dense smooth filling and a golden salted-egg yolk. Tea cups and a softly glowing full moon beyond the window provide restrained festive context. Focus on the complete round pastries. \\[5pt]
\midrule
\multicolumn{2}{@{}l@{}}{\textbf{(b) Optical phenomenon}} \\*[2pt]
Light dispersion from a glass prism & White light dispersing through a clear triangular glass prism. A narrow white beam enters one face, and a spread of colored rays exits the other, forming a continuous red-to-violet spectrum on a nearby white screen. A darkened optical-bench scene makes the prism edges, incoming beam and separated rainbow band clearly visible in a precise scientific illustration. \\[5pt]
\midrule
\multicolumn{2}{@{}l@{}}{\textbf{(c) Subject replacement}} \\*[2pt]
Replace the singer in the image with a person holding a colorful balloon. & Replace the singer in the image with a person holding a colorful balloon. Remove the singer completely, including the microphone and earpiece, so that no part of him remains, and put exactly one different person in his place holding up a large, bright multicolored balloon on a string, lit by the same warm stage light. Keep everything else unchanged. \\[5pt]
\midrule
\multicolumn{2}{@{}l@{}}{\textbf{(d) Multiple edits}} \\*[2pt]
Remove the laptop from the person's lap, and change the color of the couch to light blue. & Remove the laptop from the person's lap, and change the color of the couch to light blue. Make both changes: (1) remove the silver laptop from the lap of the man in the maroon T-shirt, so his jeans and the front of his T-shirt show where it was and his hands rest on his thighs; (2) recolour the whole pale sage-green sofa cover, including its skirt and armrests, to a clear light blue, keeping its folds and buttons. Keep the framing, camera view and every other object exactly as in the original; do not zoom, crop or re-arrange. \\[5pt]
\end{longtable}
\endgroup

%% file: sections/reproduction_note.tex
\section{Sampling}
\label{app:prompts}
Given text and optional clean-image references, we initialize a target image with Gaussian noise. The generation branch predicts clean pixels; \cref{eq:supp-flow} converts them to a velocity for classifier-free guidance~\cite{cfg}. For shifted times $t_0>\cdots>t_{J-1}$, Euler integration uses
\begin{equation}
 x_{t_{j+1}}=x_{t_j}-(t_j-t_{j+1})v^{\mathrm{cfg}}_\theta(x_{t_j},t_j,c).
\end{equation}
The context $c$ remains clean throughout this trajectory. By default, we sample with EMA weights in bfloat16 using 50 schedule points (49 Euler updates), text guidance 4.0, and image guidance 1.0. Guidance applies throughout sampling. The image-size-dependent timestep shift is described in \cref{app:implementation}. Neither an alignment teacher nor a latent autoencoder is required.

For successive edits, the preceding output becomes clean context for the next turn. The understanding branch processes the new instruction and ordered reference images, and the generation branch denoises a new target.

\input{sections/generation_plates}

%% file: sections/generation_plates.tex
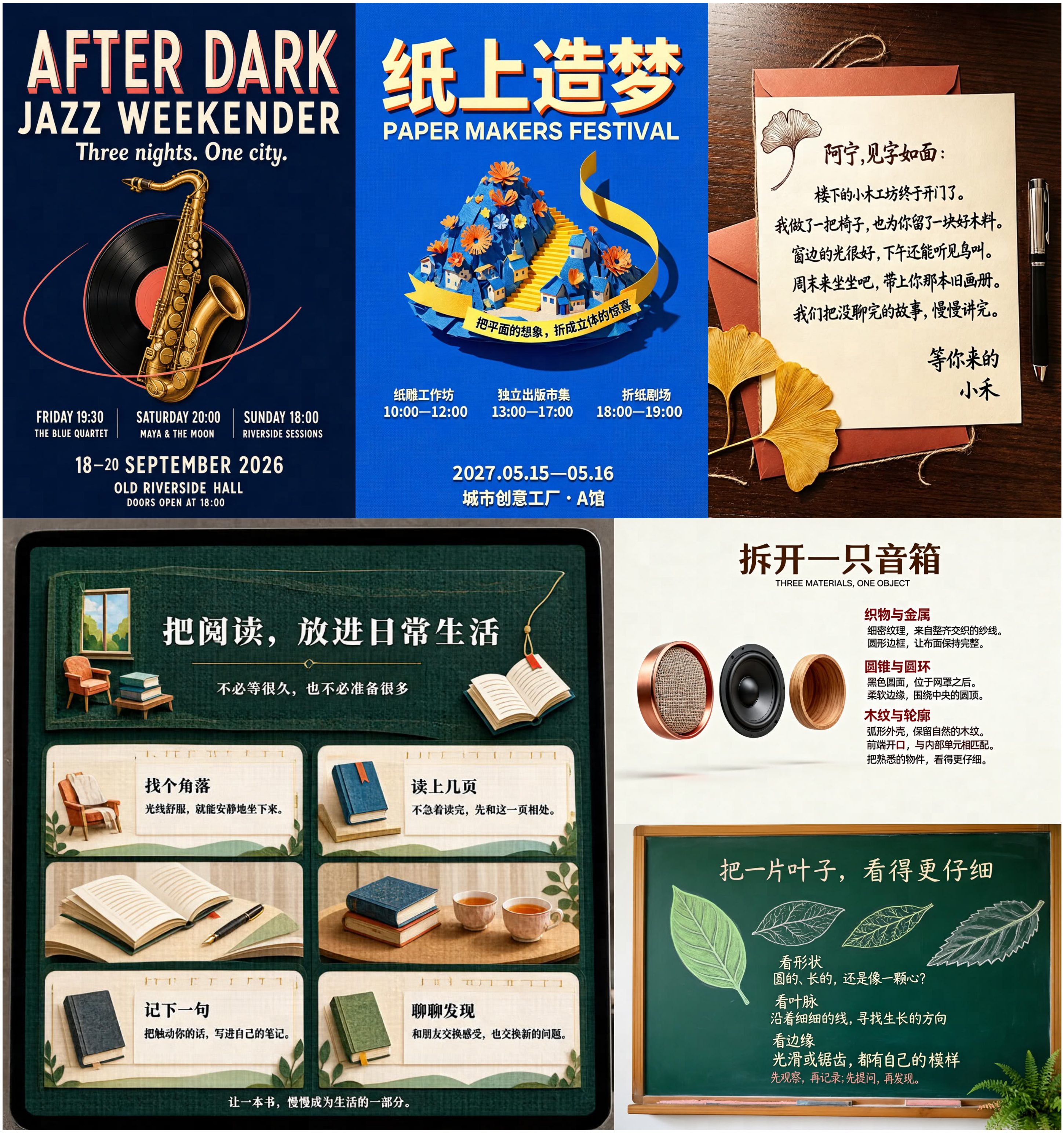
\begin{figure}[p]
\centering
\makebox[\linewidth][c]{%
\begin{minipage}{1.15\linewidth}
\input{figures/typography.tex}
\end{minipage}}
\caption{\textbf{Generating language as visual content.} Selected outputs integrate Chinese and English text into posters, a handwritten letter, a reading guide, a product diagram, and a botanical chalkboard. The task couples character formation with layout and the appearance of paper, ink, and chalk.}
\label{fig:typography}
\end{figure}

%% file: figures/typography.tex
\begingroup%
\setlength{\unitlength}{\dimexpr\linewidth/1000\relax}%
\begin{picture}(1000,1064.95726496)%
\put(0,0){\includegraphics[scale=\platescale]{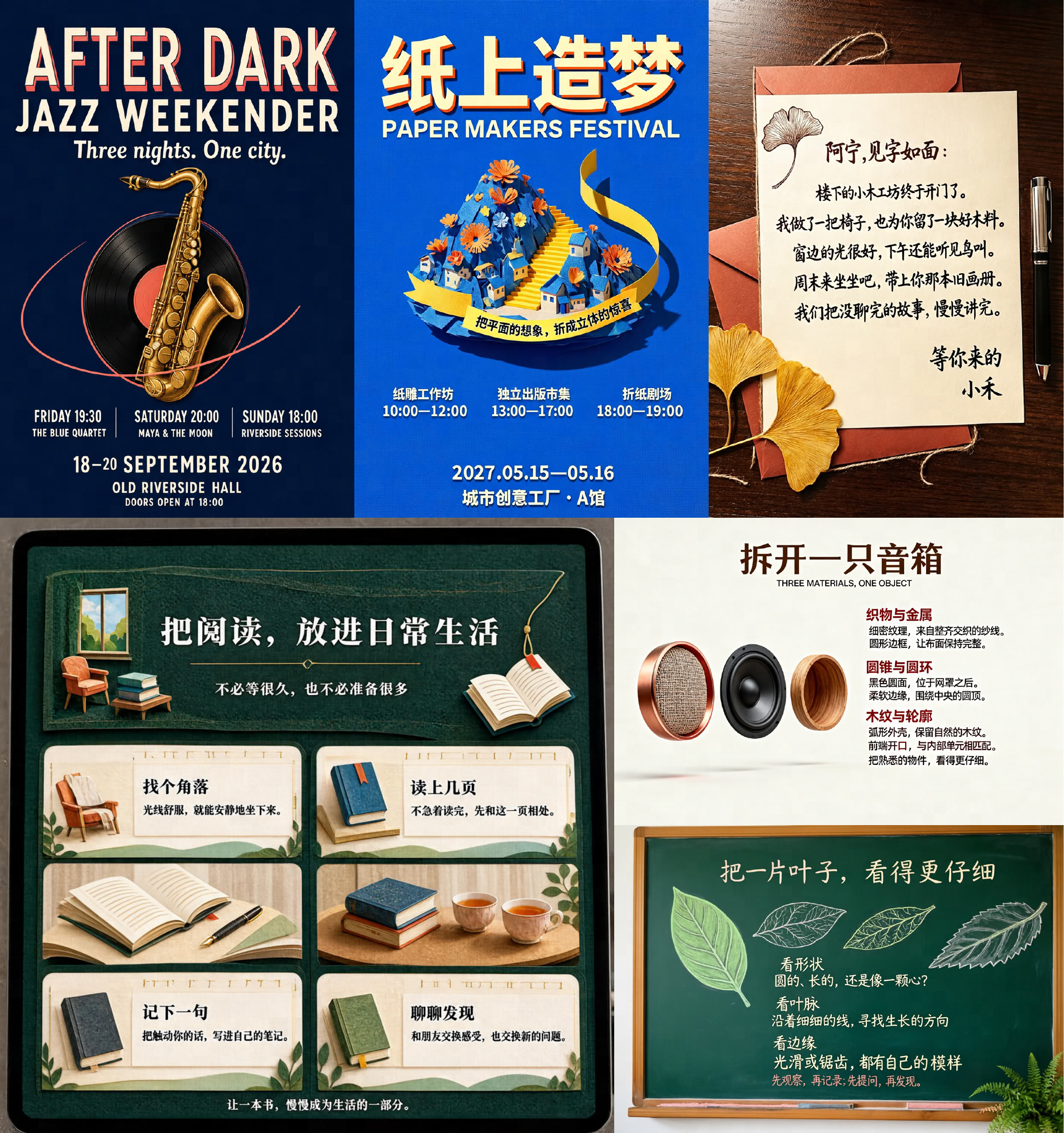}}%
\end{picture}%
\endgroup%

%% file: sections/additional_visuals.tex
\clearpage
\savegeometry{appendixbody}
\newgeometry{top=20mm,bottom=20mm,left=8mm,right=8mm,footskip=15.77362pt}
\section{Additional Generation and Editing Examples}
\label{app:additional-visuals}
\noindent\begin{minipage}{\textwidth}\centering\captionsetup{hypcap=false,font=footnotesize,skip=5pt}
\input{figures/appendix_visuals/generation_scenes}
\captionof{figure}{\textbf{Text-to-image generation: scenes and materials.} Complete generated frames show environments, miniature architecture, product staging, and visual art. Naturalistic lighting and material detail appear alongside woodcut and embroidered styles. All outputs are uncropped and unretouched.}
\label{fig:gallery-generation_scenes}
\end{minipage}\par
\clearpage
\noindent\begin{minipage}{\textwidth}\centering\captionsetup{hypcap=false,font=footnotesize,skip=5pt}
\input{figures/appendix_visuals/generation_design}

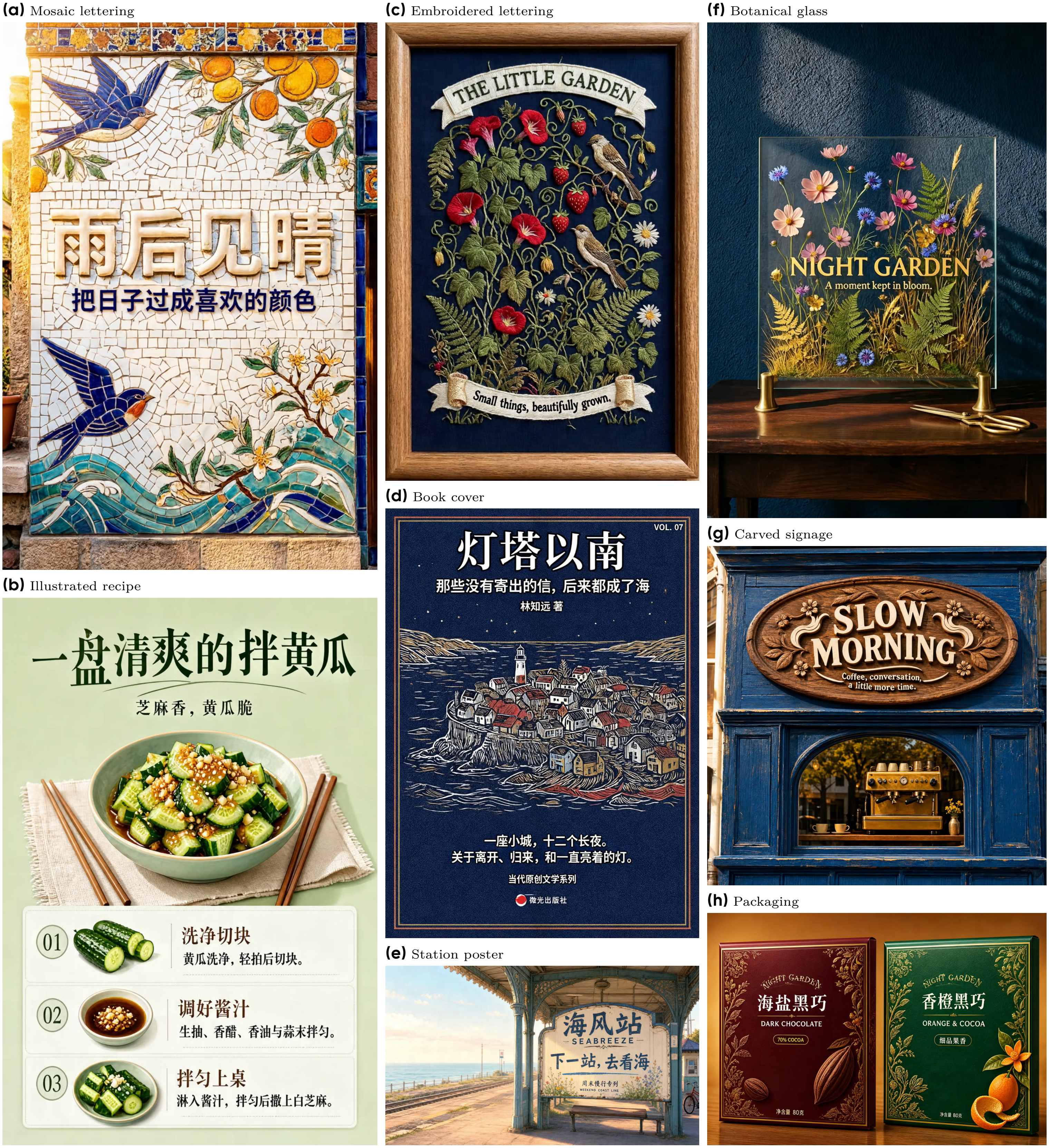
\captionof{figure}{\textbf{Text-to-image generation: design and lettering.} Chinese and English text is integrated into mosaics, embroidery, glass, signage, packaging, posters, and an illustrated recipe. These examples retain the generated lettering and full compositions.}
\label{fig:gallery-generation_design}
\end{minipage}\par
\clearpage
\noindent\begin{minipage}{\textwidth}\centering\captionsetup{hypcap=false,font=footnotesize,skip=5pt}
\input{figures/appendix_visuals/editing}

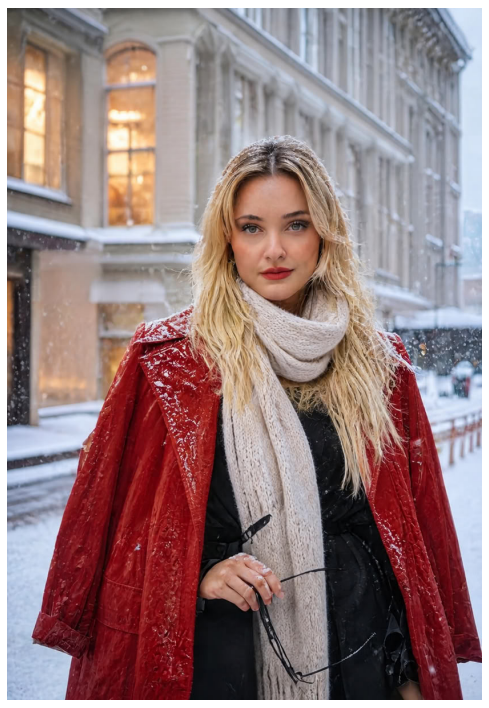
\captionof{figure}{\textbf{Image editing with compound instructions.} Each case pairs its input with the corresponding edited output. Instructions change materials, clothes, weather, or lighting while retaining scene content. Inputs and outputs use matching display panels; all frames are complete.}
\label{fig:gallery-editing}
\end{minipage}\par
\clearpage
\noindent\begin{minipage}{\textwidth}\centering\captionsetup{hypcap=false,font=footnotesize,skip=5pt}
\input{figures/appendix_visuals/references}
\captionof{figure}{\textbf{Composition from multiple visual references.} The actual reference images accompany each generated result. Tasks combine a person, car, and bag; replace shoes in a product flat lay; place a dog in a room; and replace a vase while changing illumination.}
\label{fig:gallery-references}
\end{minipage}\par
\clearpage
\noindent\begin{minipage}{\textwidth}\centering\captionsetup{hypcap=false,font=footnotesize,skip=5pt}
\input{figures/appendix_visuals/sequences}
\captionof{figure}{\textbf{Successive editing over four turns.} Every row shows the input and all four successive outputs, with a short description of each request. Each output becomes the next input. These sequences expose both the requested changes and any accumulated differences across turns.}
\label{fig:gallery-sequences}
\end{minipage}\par
\loadgeometry{appendixbody}

%% file: figures/appendix_visuals/generation_scenes.tex
\begingroup\setlength{\unitlength}{\dimexpr\linewidth/1000\relax}
\begin{picture}(1000,1014.9654)
\put(0,0){\includegraphics[scale=\platescale]{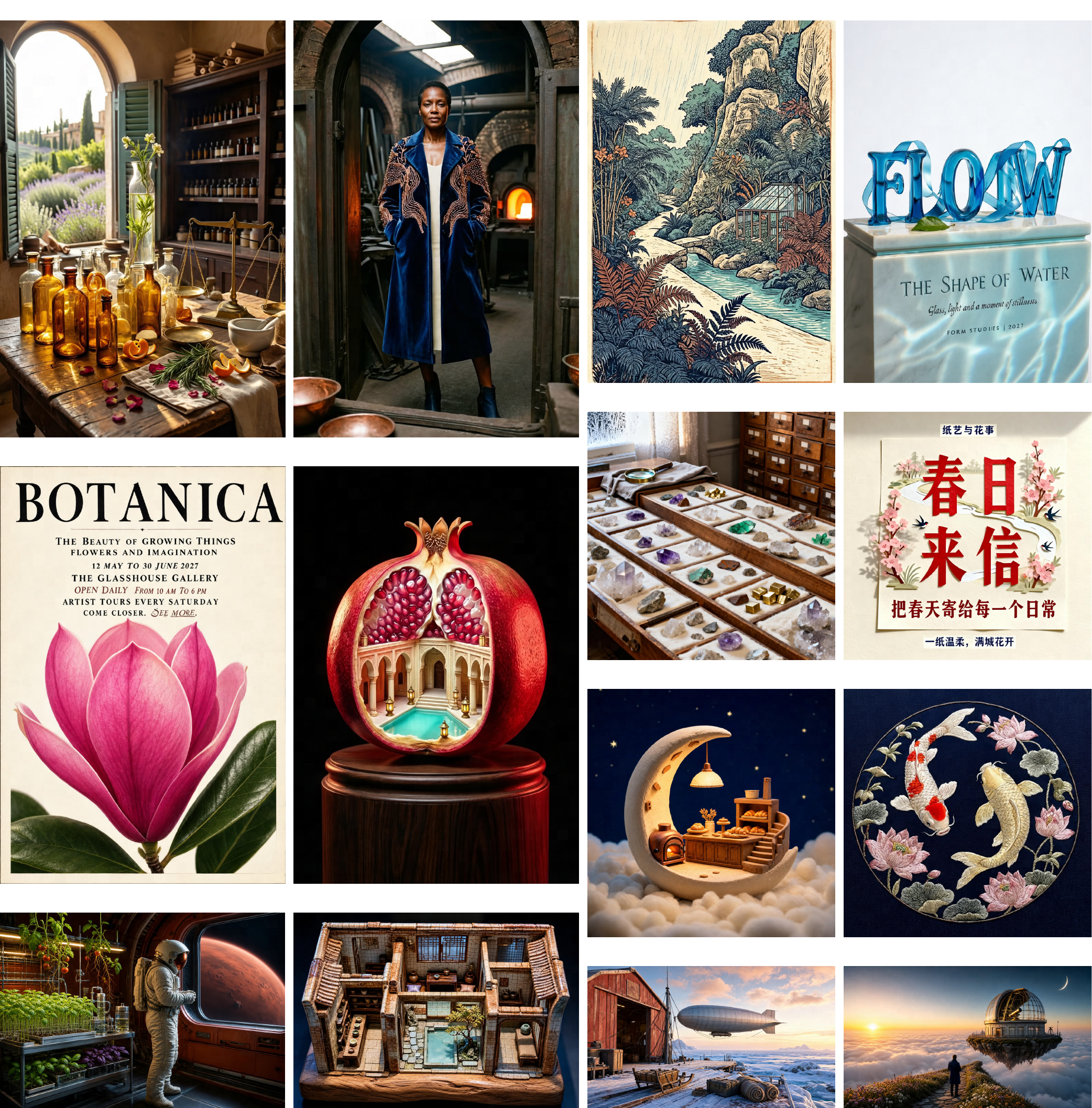}}%
\put(0.0000,1014.9654){\makebox(0,0)[lt]{\fontsize{7.1}{8.1}\selectfont \textbf{(a)} Perfumer's atelier}}%
\put(0.0000,606.3161){\makebox(0,0)[lt]{\fontsize{7.1}{8.1}\selectfont \textbf{(b)} Exhibition poster}}%
\put(0.0000,197.6668){\makebox(0,0)[lt]{\fontsize{7.1}{8.1}\selectfont \textbf{(c)} Orbital botany}}%
\put(269.1285,1014.9654){\makebox(0,0)[lt]{\fontsize{7.1}{8.1}\selectfont \textbf{(d)} Copper couture}}%
\put(269.1285,606.3161){\makebox(0,0)[lt]{\fontsize{7.1}{8.1}\selectfont \textbf{(e)} Pomegranate palace}}%
\put(269.1285,197.6668){\makebox(0,0)[lt]{\fontsize{7.1}{8.1}\selectfont \textbf{(f)} Courtyard miniature}}%
\put(538.2569,1014.9654){\makebox(0,0)[lt]{\fontsize{7.1}{8.1}\selectfont \textbf{(g)} Woodcut landscape}}%
\put(538.2569,656.3840){\makebox(0,0)[lt]{\fontsize{7.1}{8.1}\selectfont \textbf{(h)} Mineral archive}}%
\put(538.2569,402.5124){\makebox(0,0)[lt]{\fontsize{7.1}{8.1}\selectfont \textbf{(i)} Moon bakery}}%
\put(538.2569,148.6409){\makebox(0,0)[lt]{\fontsize{7.1}{8.1}\selectfont \textbf{(j)} Polar expedition}}%
\put(773.1285,1014.9654){\makebox(0,0)[lt]{\fontsize{7.1}{8.1}\selectfont \textbf{(k)} Glass lettering}}%
\put(773.1285,656.3840){\makebox(0,0)[lt]{\fontsize{7.1}{8.1}\selectfont \textbf{(l)} Paper-cut poster}}%
\put(773.1285,402.5124){\makebox(0,0)[lt]{\fontsize{7.1}{8.1}\selectfont \textbf{(m)} Embroidered koi}}%
\put(773.1285,148.6409){\makebox(0,0)[lt]{\fontsize{7.1}{8.1}\selectfont \textbf{(n)} Cloud observatory}}%
\end{picture}
\endgroup

%% file: figures/appendix_visuals/generation_design.tex
\begingroup\setlength{\unitlength}{\dimexpr\linewidth/1000\relax}
\begin{picture}(1000,1094.9531)
\put(0,0){\includegraphics[scale=\platescale]{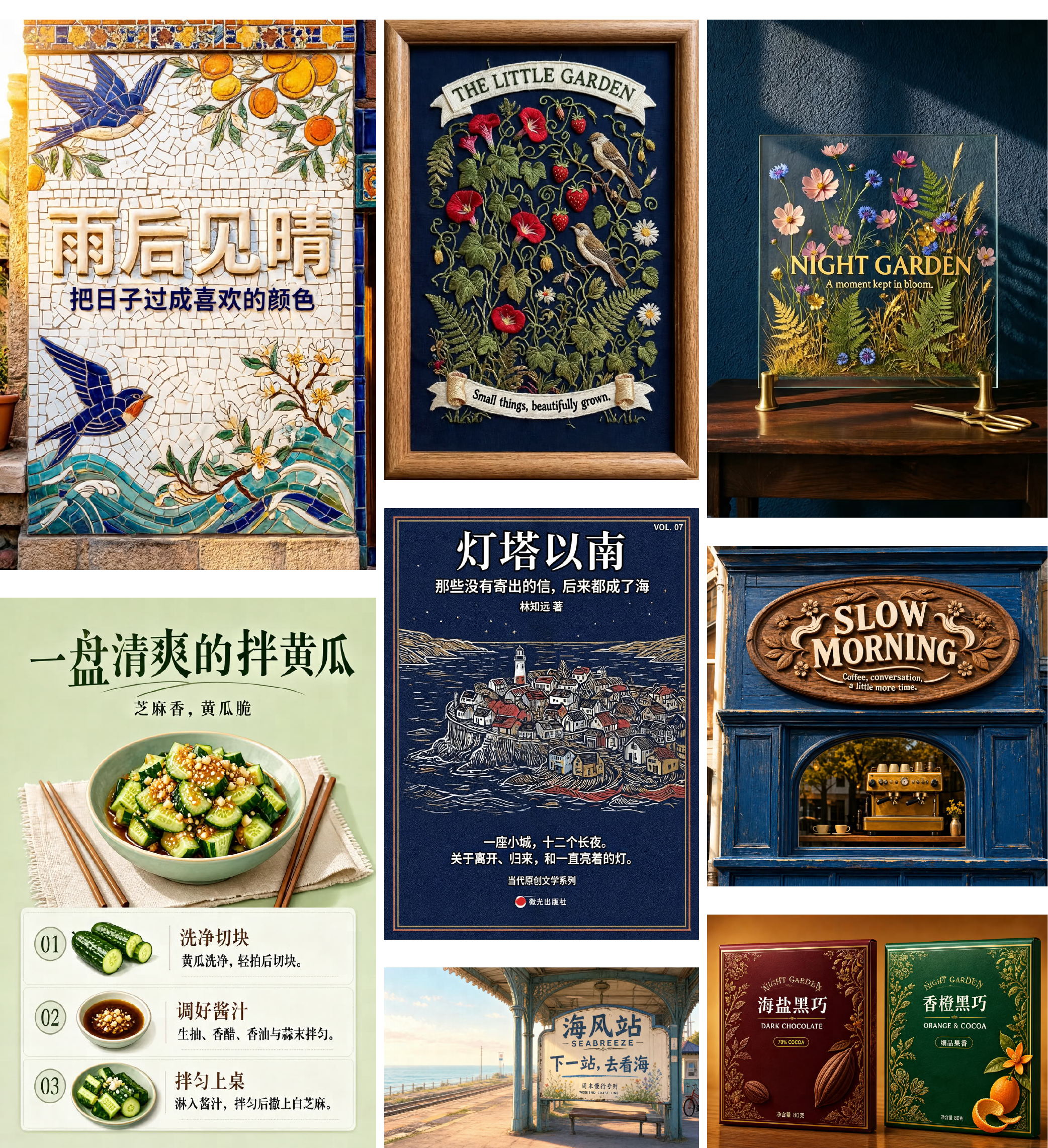}}%
\put(0.0000,1094.9531){\makebox(0,0)[lt]{\fontsize{7.1}{8.1}\selectfont \textbf{(a)} Mosaic lettering}}%
\put(0.0000,543.4765){\makebox(0,0)[lt]{\fontsize{7.1}{8.1}\selectfont \textbf{(b)} Illustrated recipe}}%
\put(366.8524,1094.9531){\makebox(0,0)[lt]{\fontsize{7.1}{8.1}\selectfont \textbf{(c)} Embroidered lettering}}%
\put(366.8524,629.0828){\makebox(0,0)[lt]{\fontsize{7.1}{8.1}\selectfont \textbf{(d)} Book cover}}%
\put(366.8524,190.5884){\makebox(0,0)[lt]{\fontsize{7.1}{8.1}\selectfont \textbf{(e)} Station poster}}%
\put(675.1320,1094.9531){\makebox(0,0)[lt]{\fontsize{7.1}{8.1}\selectfont \textbf{(f)} Botanical glass}}%
\put(675.1320,593.1460){\makebox(0,0)[lt]{\fontsize{7.1}{8.1}\selectfont \textbf{(g)} Carved signage}}%
\put(675.1320,241.2781){\makebox(0,0)[lt]{\fontsize{7.1}{8.1}\selectfont \textbf{(h)} Packaging}}%
\end{picture}
\endgroup

%% file: figures/appendix_visuals/editing.tex
\begingroup\setlength{\unitlength}{\dimexpr\linewidth/1000\relax}
\begin{picture}(1000,1010.5622)
\put(0,0){\includegraphics[scale=\platescale]{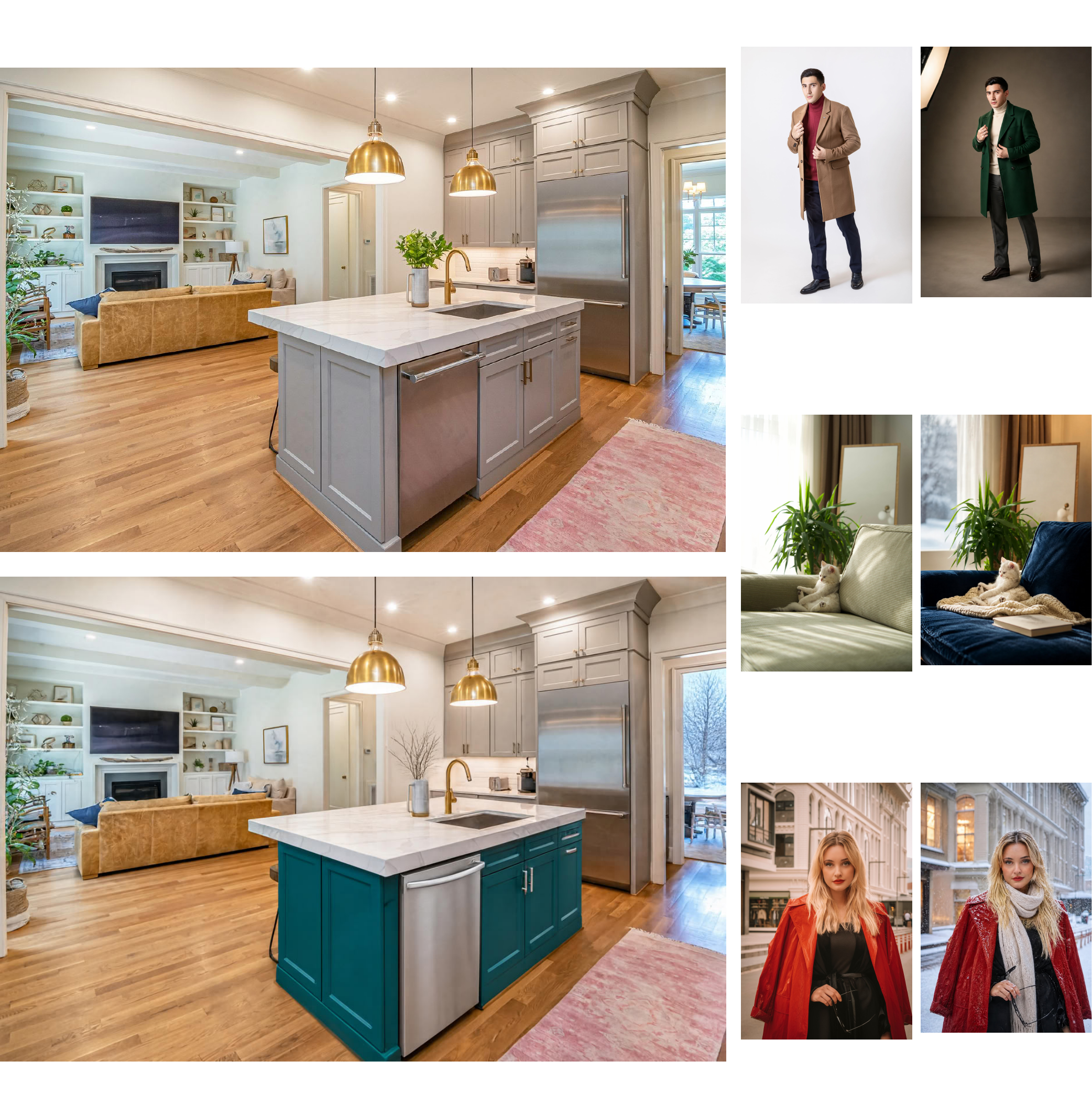}}%
\put(0.0000,1010.5622){\makebox(0,0)[lt]{\fontsize{8.2}{9.2}\selectfont \textbf{(a) Kitchen materials and weather}}}%
\put(0.0000,986.5622){\makebox(0,0)[lt]{\fontsize{7.4}{8.4}\selectfont Recolor the island; preserve appliances and room layout.}}%
\put(0.0000,965.5622){\makebox(0,0)[lt]{\fontsize{7.2}{8.2}\selectfont \textbf{Input}}}%
\put(0.0000,499.2118){\makebox(0,0)[lt]{\fontsize{7.2}{8.2}\selectfont \textbf{Edited}}}%
\put(0.0000,29.0000){\makebox(0,0)[lt]{\fontsize{7.3}{8.3}\selectfont The instruction also changes the window view and foliage.}}%
\put(678.8178,1010.5622){\makebox(0,0)[lt]{\fontsize{8.0}{9.0}\selectfont \textbf{(b) Clothing and studio light}}}%
\put(678.8178,987.5622){\makebox(0,0)[lt]{\fontsize{7.1}{8.1}\selectfont Input}}%
\put(843.4089,987.5622){\makebox(0,0)[lt]{\fontsize{7.1}{8.1}\selectfont Edited}}%
\put(678.8178,723.6755){\makebox(0,0)[lt]{\fontsize{7.2}{8.2}\selectfont Change the outfit colors and the}}%
\put(678.8178,706.6755){\makebox(0,0)[lt]{\fontsize{7.2}{8.2}\selectfont background.}}%
\put(678.8178,673.6755){\makebox(0,0)[lt]{\fontsize{8.0}{9.0}\selectfont \textbf{(c) A winter interior}}}%
\put(678.8178,650.6755){\makebox(0,0)[lt]{\fontsize{7.1}{8.1}\selectfont Input}}%
\put(843.4089,650.6755){\makebox(0,0)[lt]{\fontsize{7.1}{8.1}\selectfont Edited}}%
\put(678.8178,386.8867){\makebox(0,0)[lt]{\fontsize{7.2}{8.2}\selectfont Change the sofa, blanket, and window}}%
\put(678.8178,369.8867){\makebox(0,0)[lt]{\fontsize{7.2}{8.2}\selectfont view.}}%
\put(678.8178,336.8867){\makebox(0,0)[lt]{\fontsize{8.0}{9.0}\selectfont \textbf{(d) A cinematic snow scene}}}%
\put(678.8178,313.8867){\makebox(0,0)[lt]{\fontsize{7.1}{8.1}\selectfont Input}}%
\put(843.4089,313.8867){\makebox(0,0)[lt]{\fontsize{7.1}{8.1}\selectfont Edited}}%
\put(678.8178,50.0000){\makebox(0,0)[lt]{\fontsize{7.2}{8.2}\selectfont Add snow, a scarf, and warm window}}%
\put(678.8178,33.0000){\makebox(0,0)[lt]{\fontsize{7.2}{8.2}\selectfont light.}}%
\end{picture}
\endgroup

%% file: figures/appendix_visuals/references.tex
\begingroup\setlength{\unitlength}{\dimexpr\linewidth/1000\relax}
\begin{picture}(1000,1048.3910)
\put(0.0000,1048.3910){\makebox(0,0)[lt]{\fontsize{7.8}{8.8}\selectfont \textbf{(a) Replace products from a reference}}}%
\put(0.0000,1025.3910){\makebox(0,0)[lt]{\fontsize{7.2}{8.2}\selectfont References}}%
\put(95.5789,897.3910){\includegraphics[width=72.0000\unitlength]{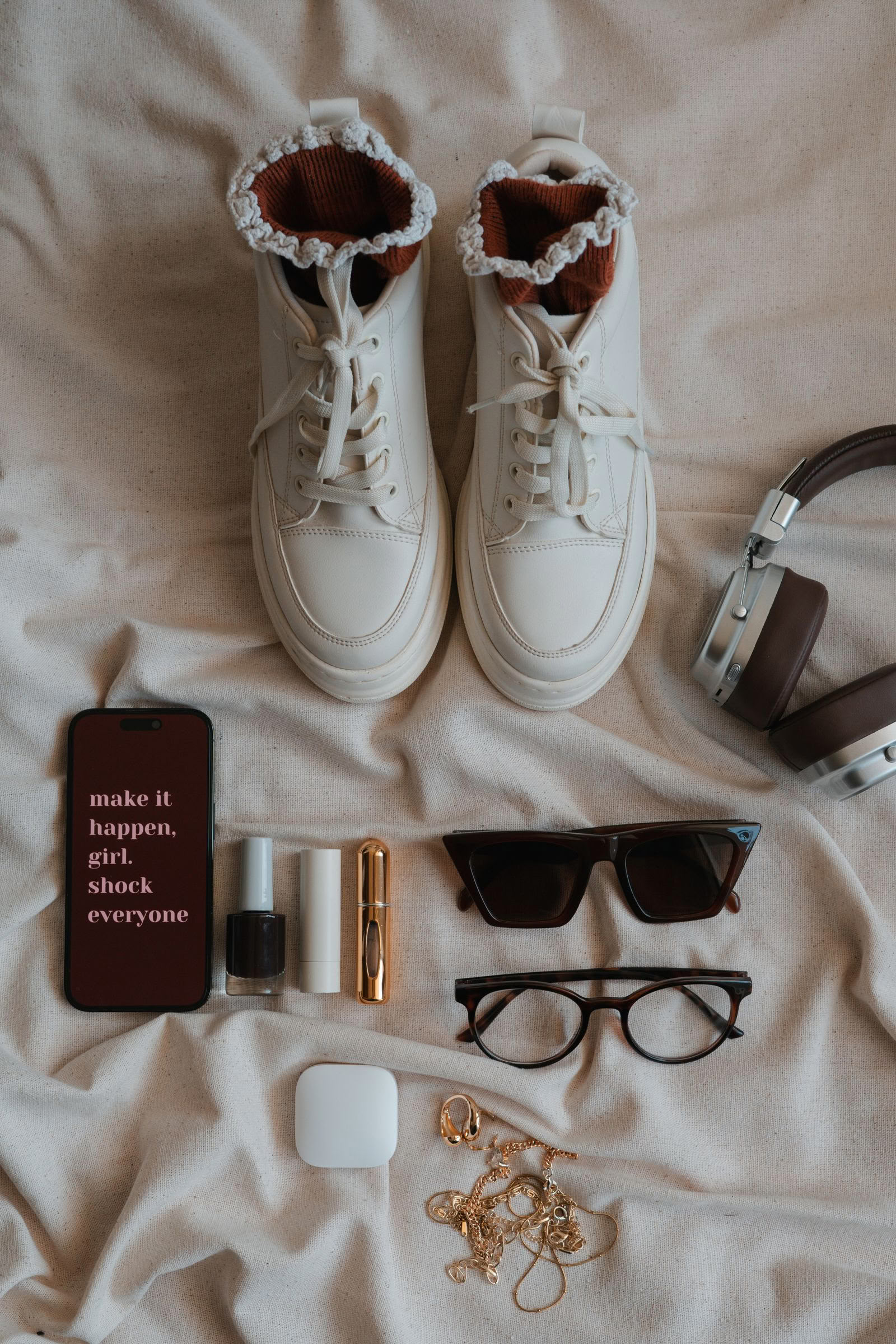}}%
\put(175.5789,897.3910){\includegraphics[width=144.0000\unitlength]{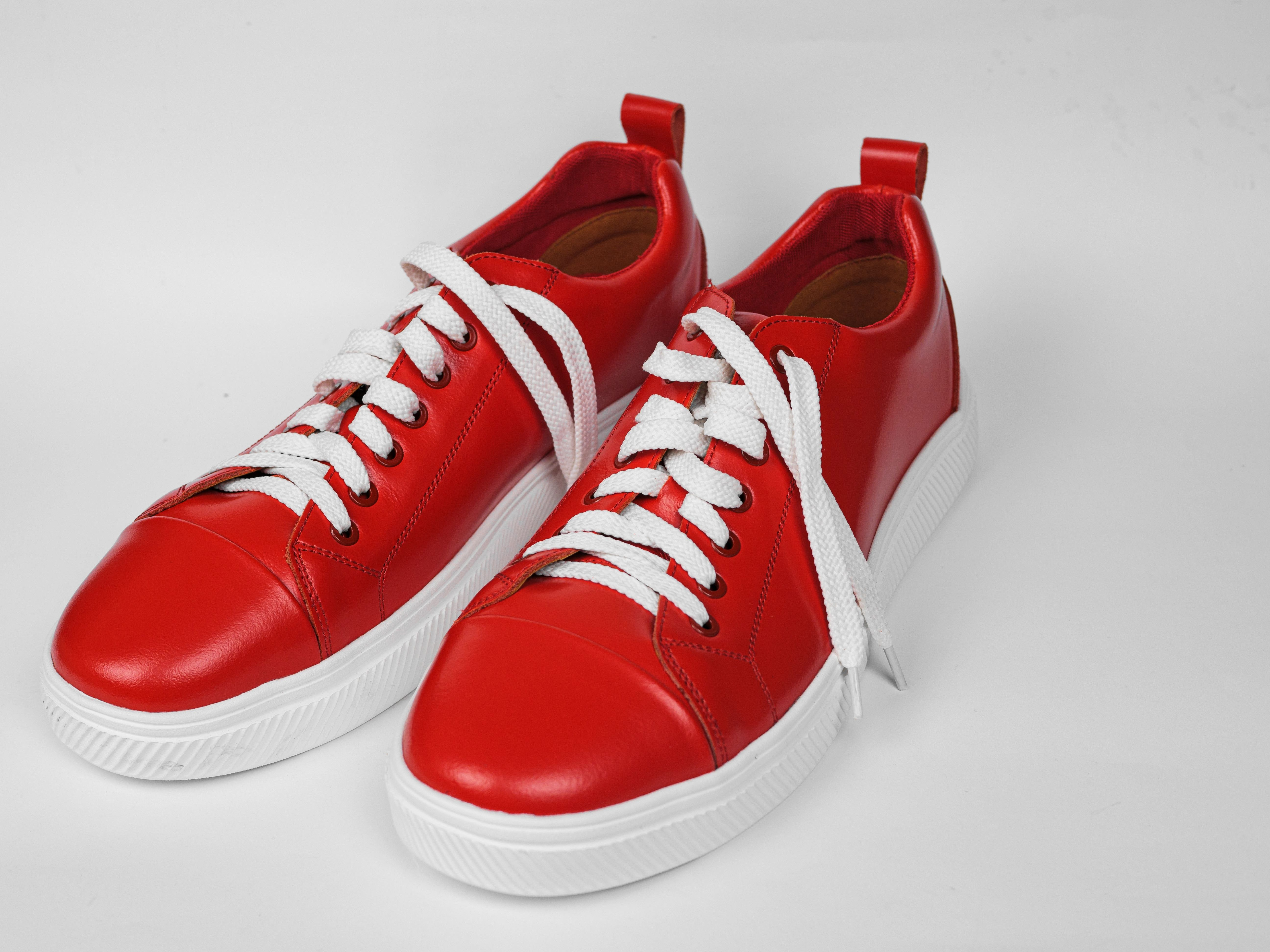}}%
\put(0.0000,889.3910){\makebox(0,0)[lt]{\fontsize{7.2}{8.2}\selectfont Output}}%
\put(0.0000,457.2331){\includegraphics[width=415.1579\unitlength]{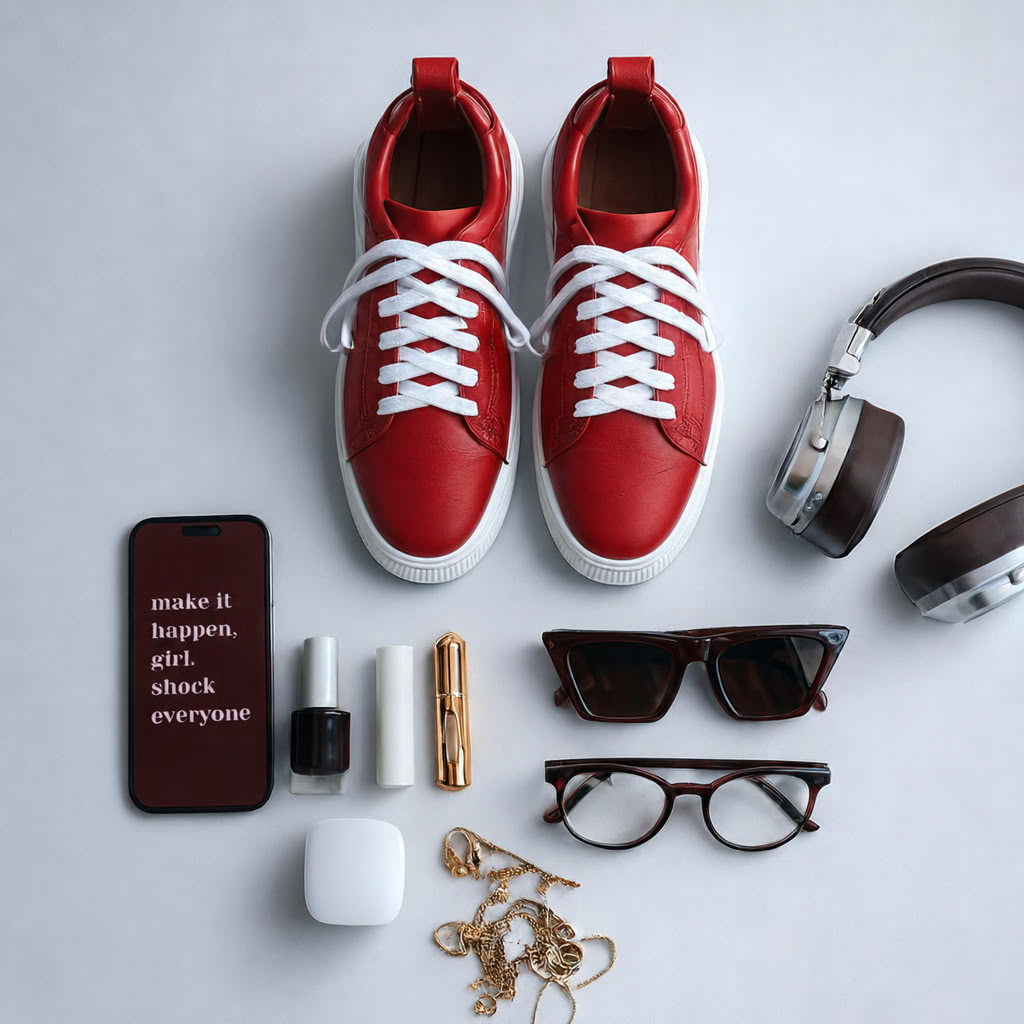}}%
\put(0.0000,435.2331){\makebox(0,0)[lt]{\fontsize{7.8}{8.8}\selectfont \textbf{(b) Place a subject in a new room}}}%
\put(0.0000,412.2331){\makebox(0,0)[lt]{\fontsize{7.2}{8.2}\selectfont References}}%
\put(86.6539,284.2331){\includegraphics[width=72.0000\unitlength]{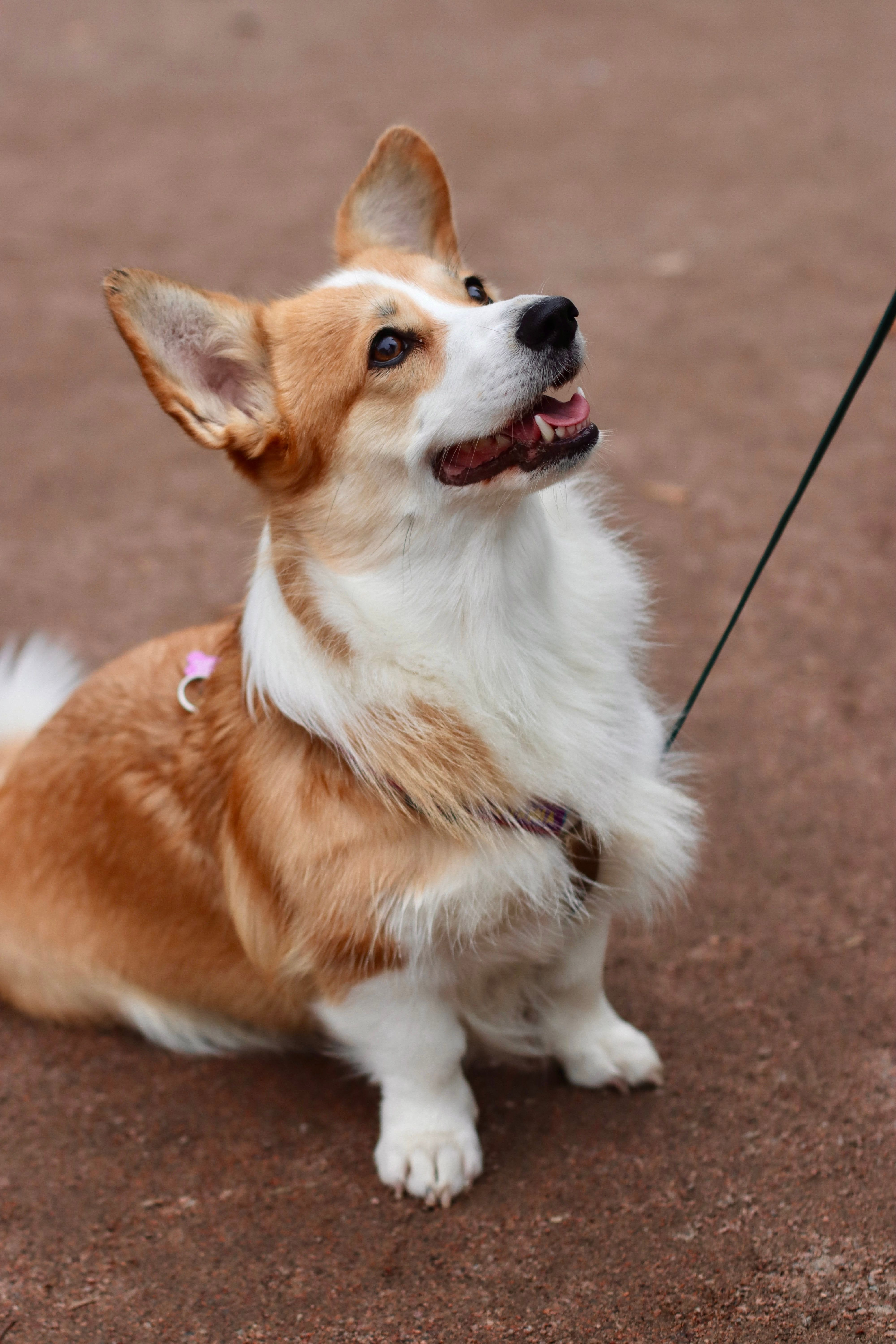}}%
\put(166.6539,284.2331){\includegraphics[width=161.8500\unitlength]{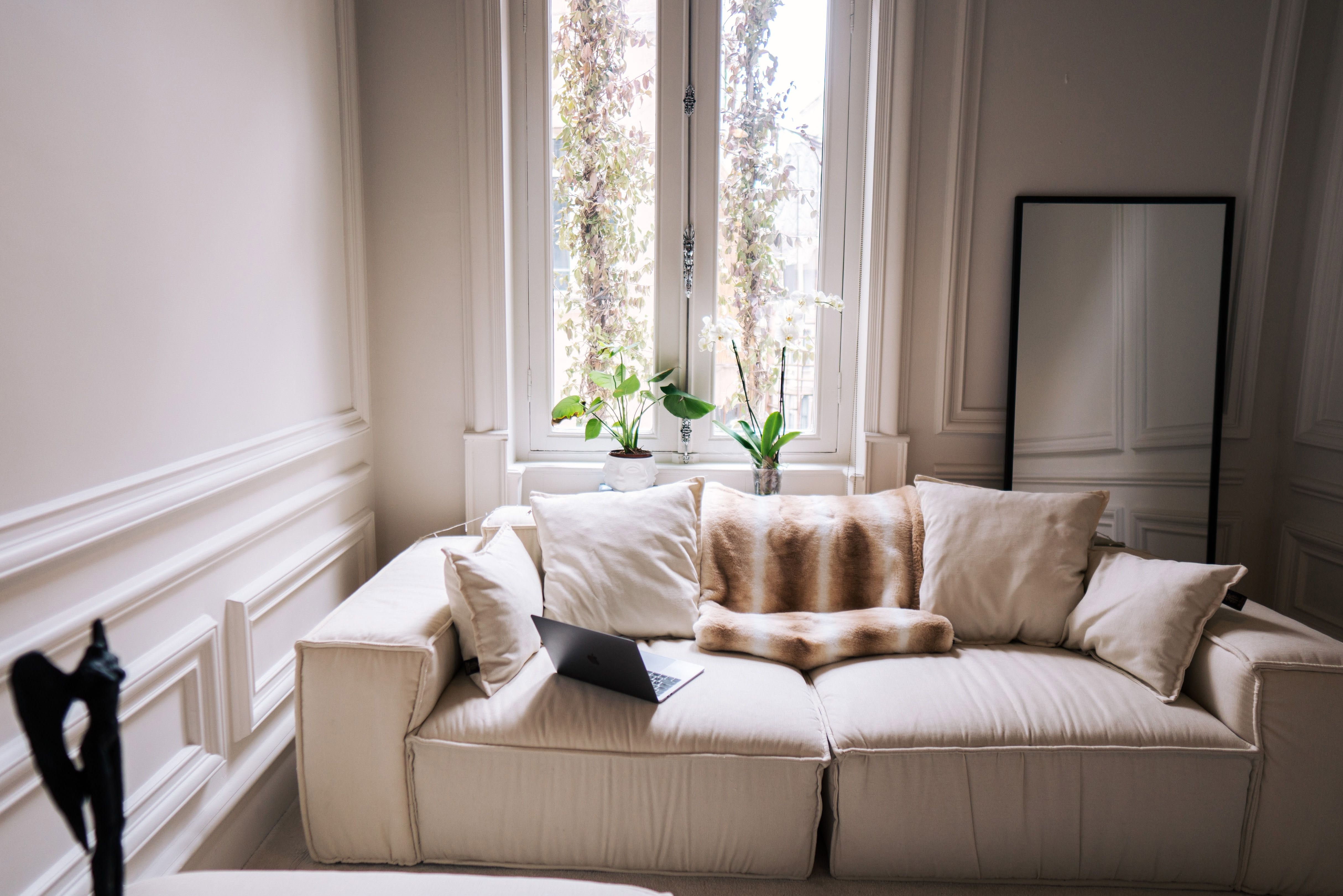}}%
\put(0.0000,276.2331){\makebox(0,0)[lt]{\fontsize{7.2}{8.2}\selectfont Output}}%
\put(0.0000,22.0000){\includegraphics[width=415.1579\unitlength]{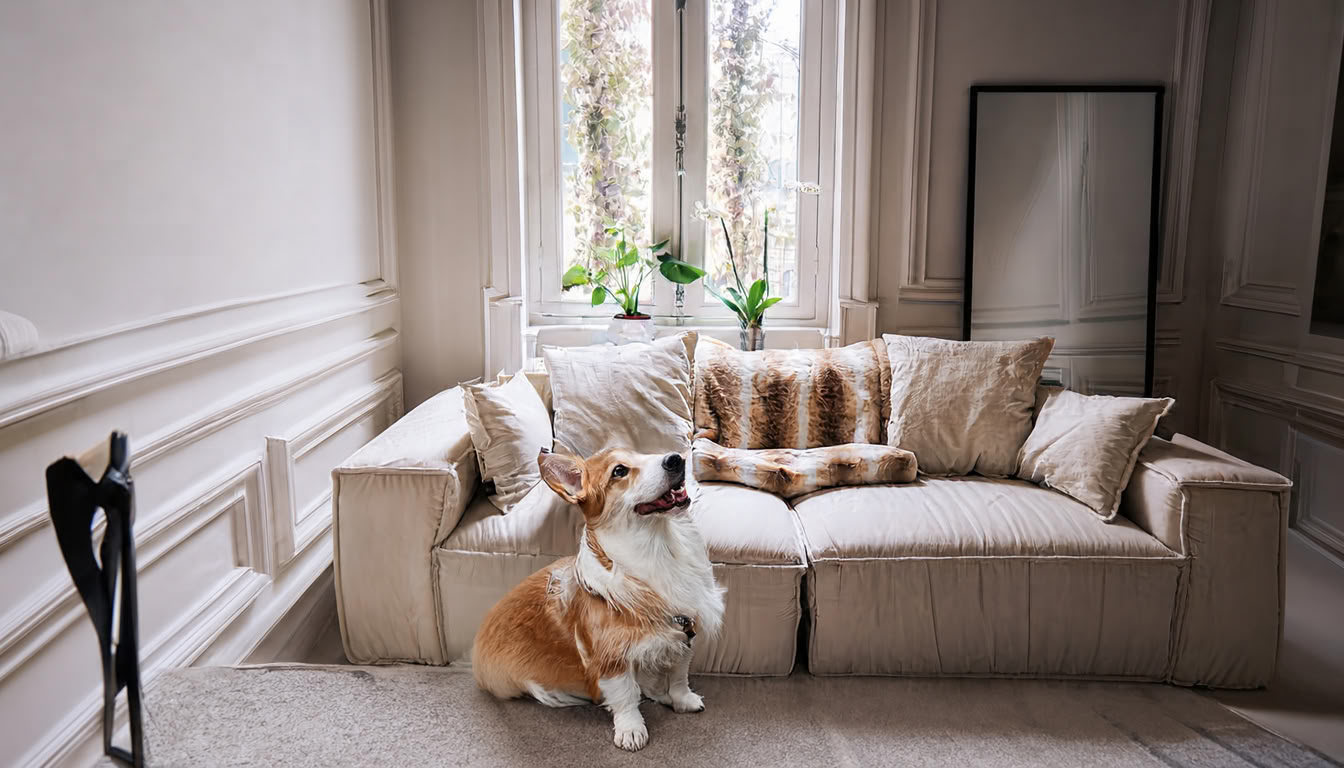}}%
\put(429.1579,1048.3910){\makebox(0,0)[lt]{\fontsize{7.8}{8.8}\selectfont \textbf{(c) Compose a person, car, and bag}}}%
\put(429.1579,1025.3910){\makebox(0,0)[lt]{\fontsize{7.2}{8.2}\selectfont References}}%
\put(549.0319,897.3910){\includegraphics[width=72.0000\unitlength]{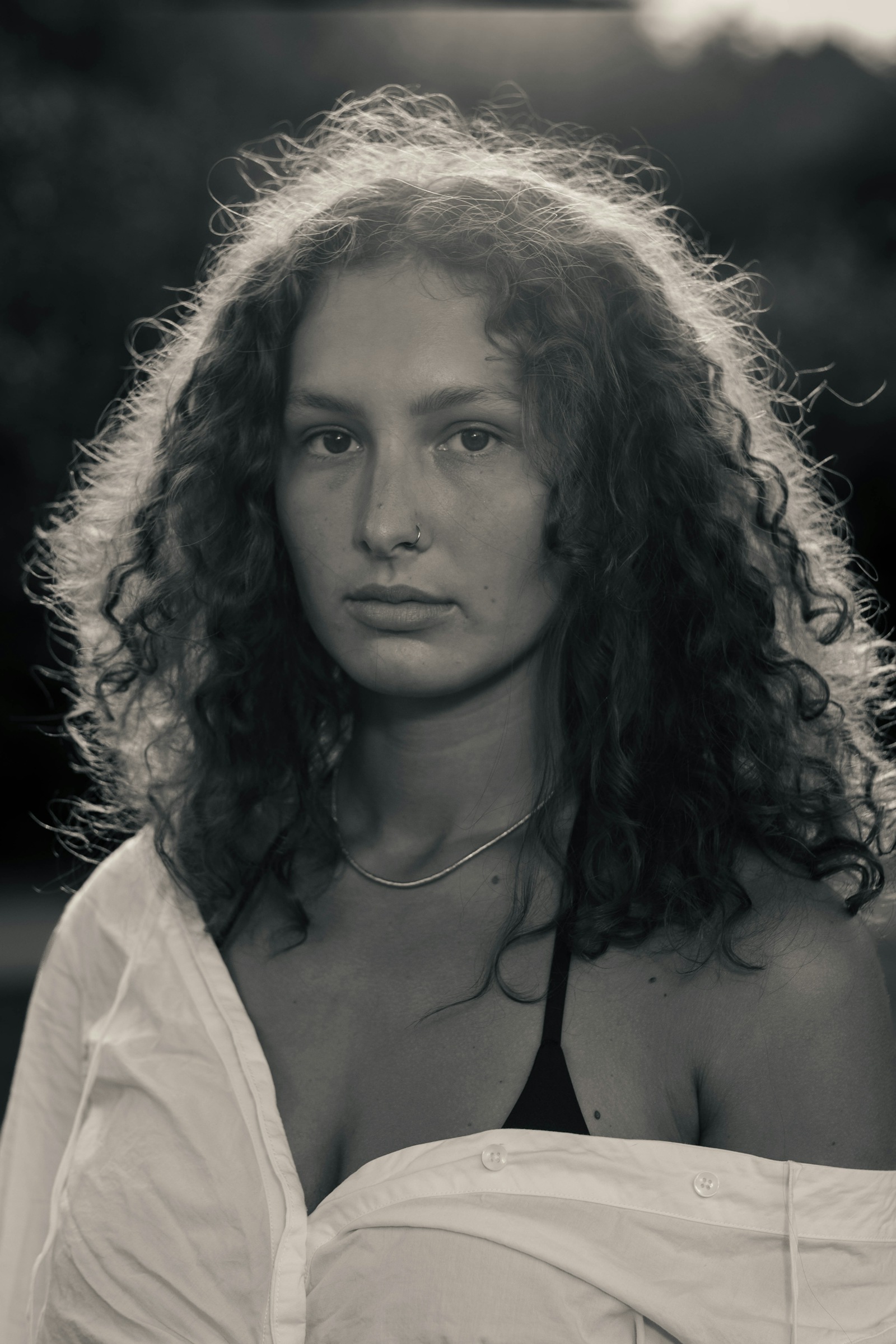}}%
\put(629.0319,897.3910){\includegraphics[width=81.0941\unitlength]{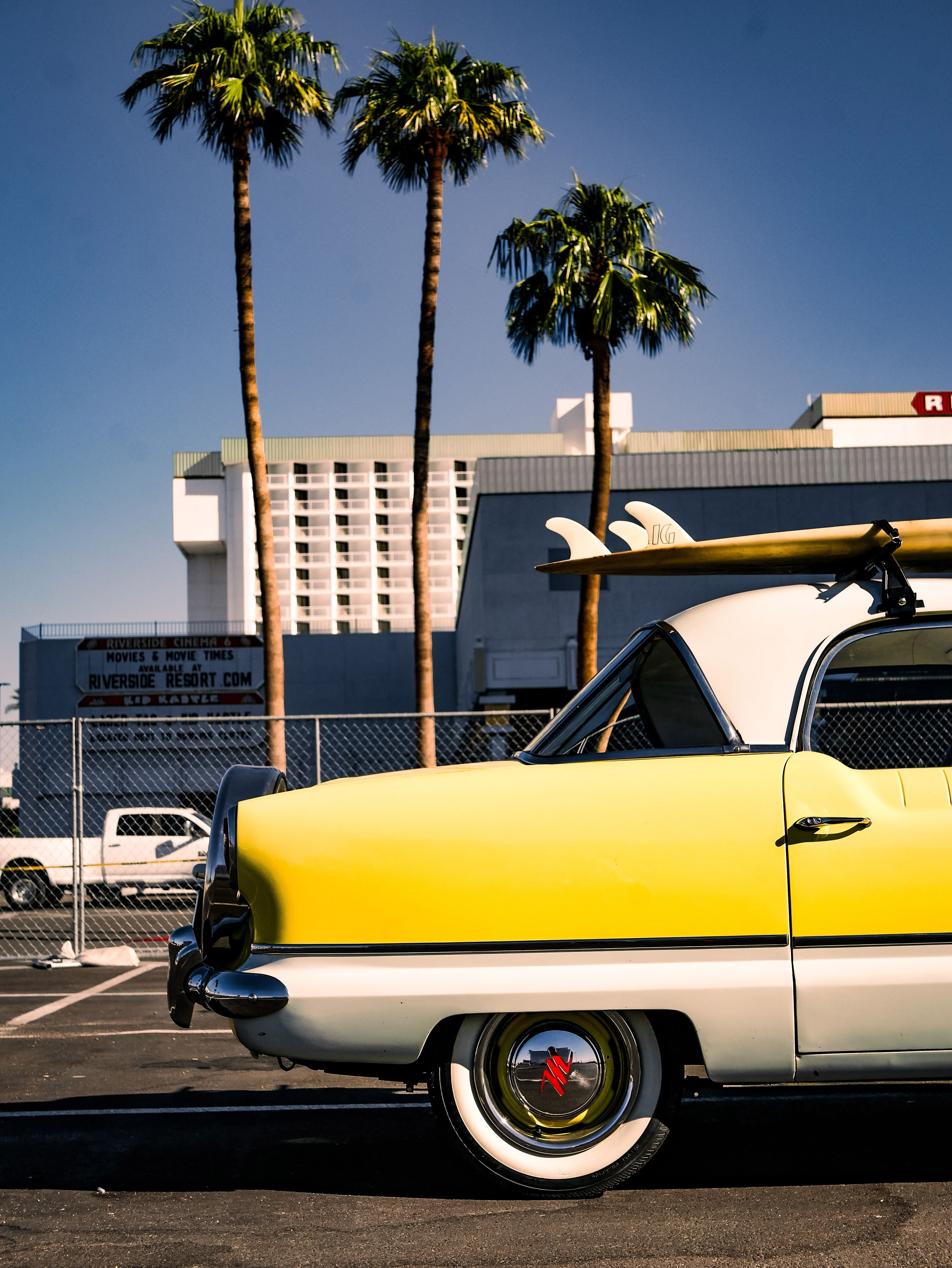}}%
\put(718.1260,897.3910){\includegraphics[width=162.0000\unitlength]{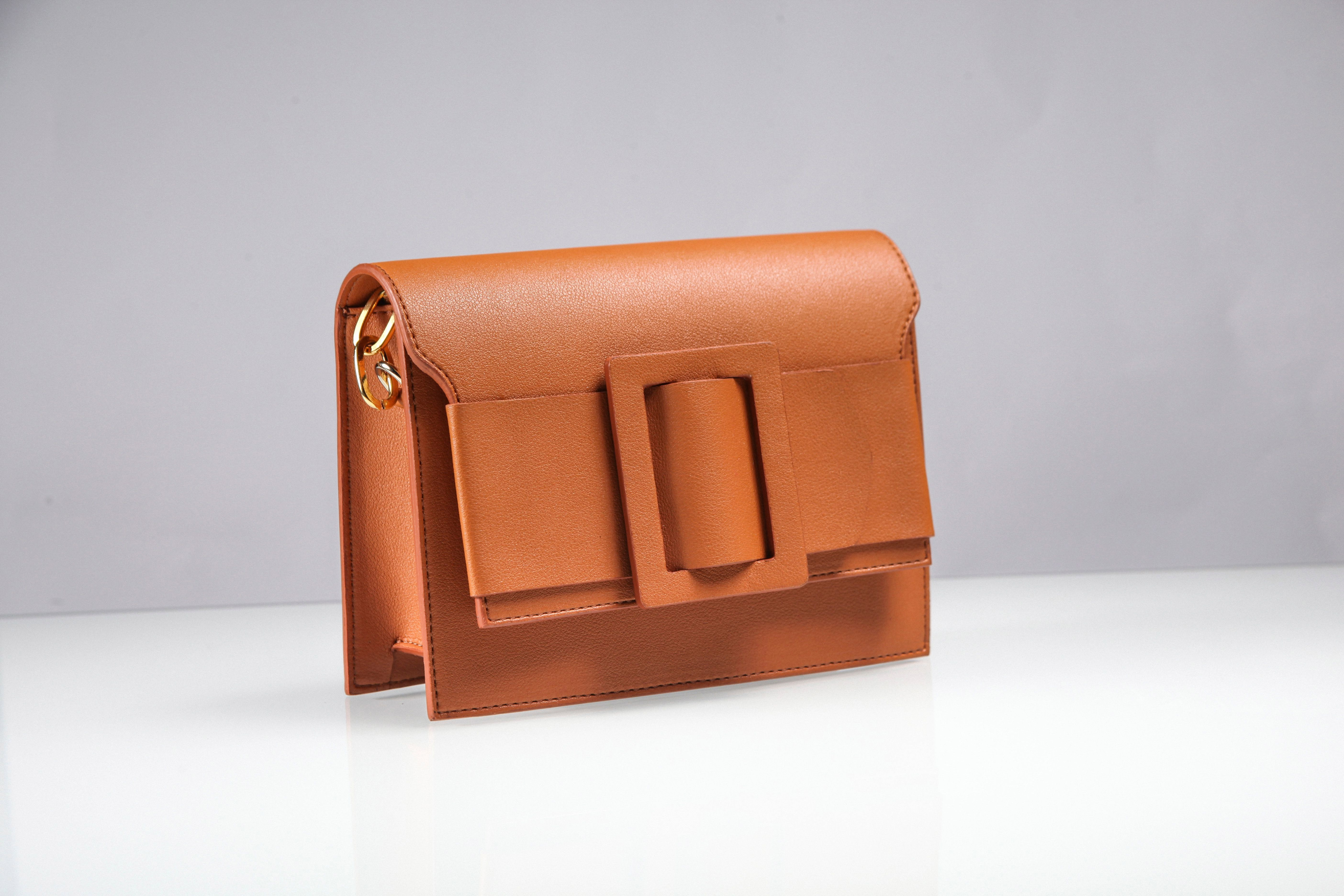}}%
\put(429.1579,889.3910){\makebox(0,0)[lt]{\fontsize{7.2}{8.2}\selectfont Output}}%
\put(429.1579,546.1955){\includegraphics[width=570.8421\unitlength]{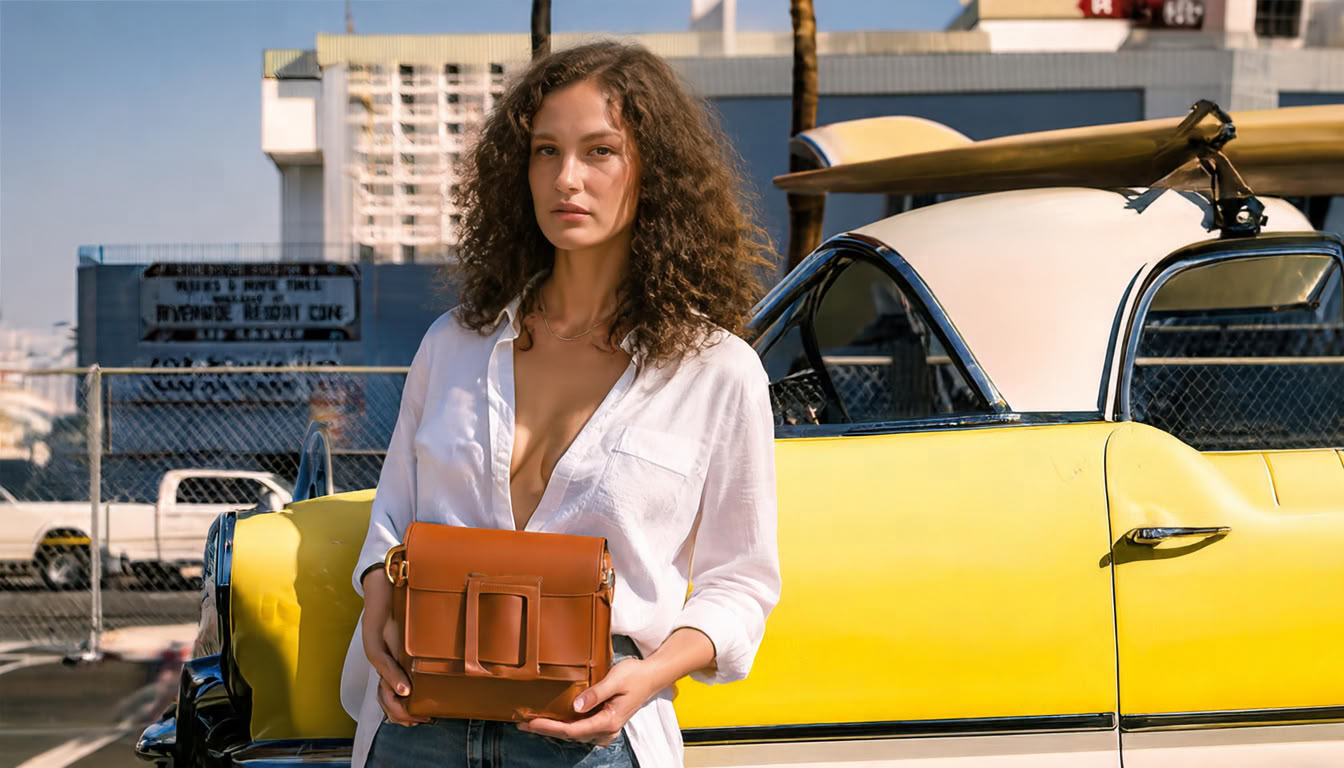}}%
\put(429.1579,524.1955){\makebox(0,0)[lt]{\fontsize{7.8}{8.8}\selectfont \textbf{(d) Replace an object and relight the room}}}%
\put(429.1579,501.1955){\makebox(0,0)[lt]{\fontsize{7.2}{8.2}\selectfont References}}%
\put(593.6043,373.1955){\includegraphics[width=161.9494\unitlength]{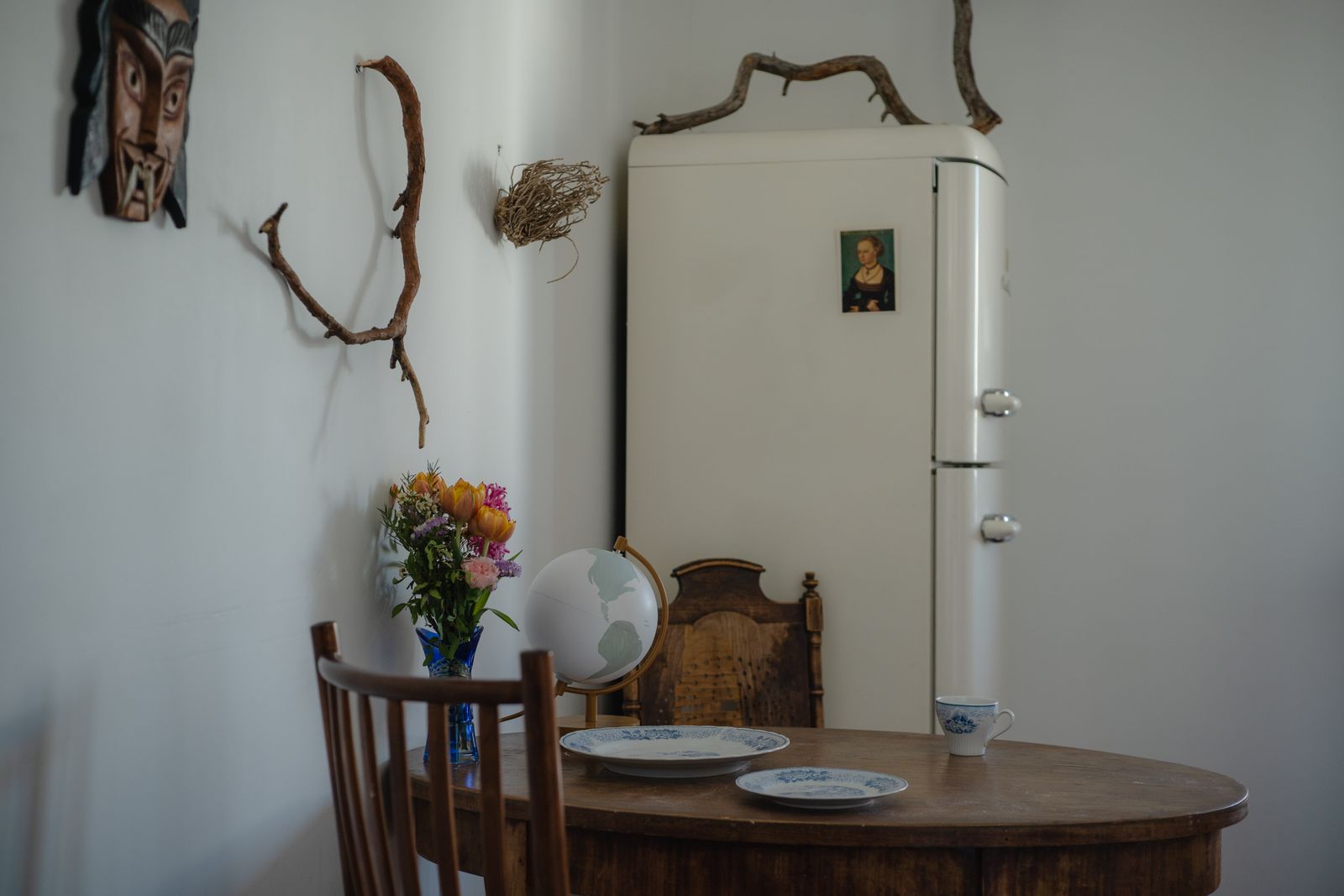}}%
\put(763.5536,373.1955){\includegraphics[width=72.0000\unitlength]{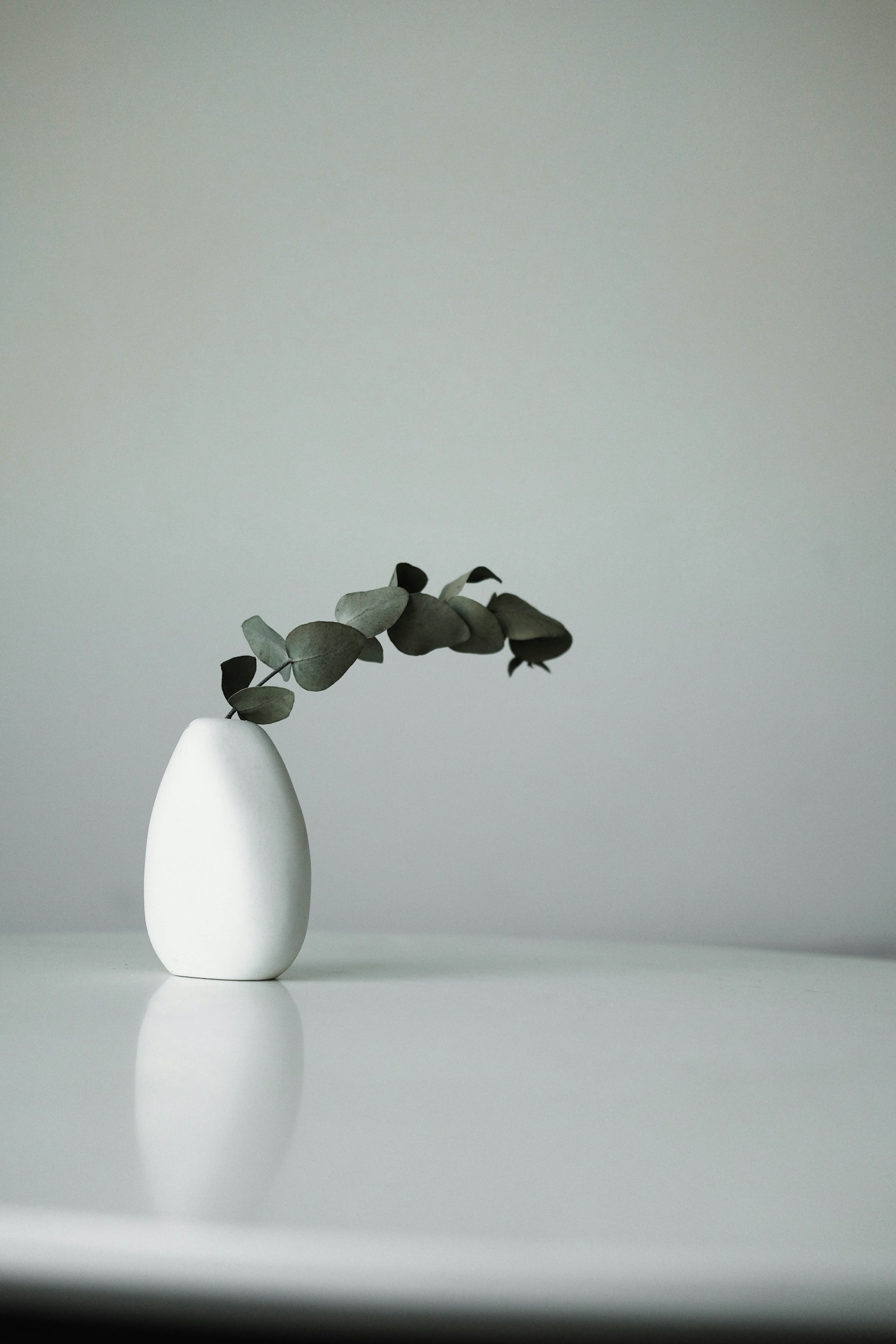}}%
\put(429.1579,365.1955){\makebox(0,0)[lt]{\fontsize{7.2}{8.2}\selectfont Output}}%
\put(429.1579,22.0000){\includegraphics[width=570.8421\unitlength]{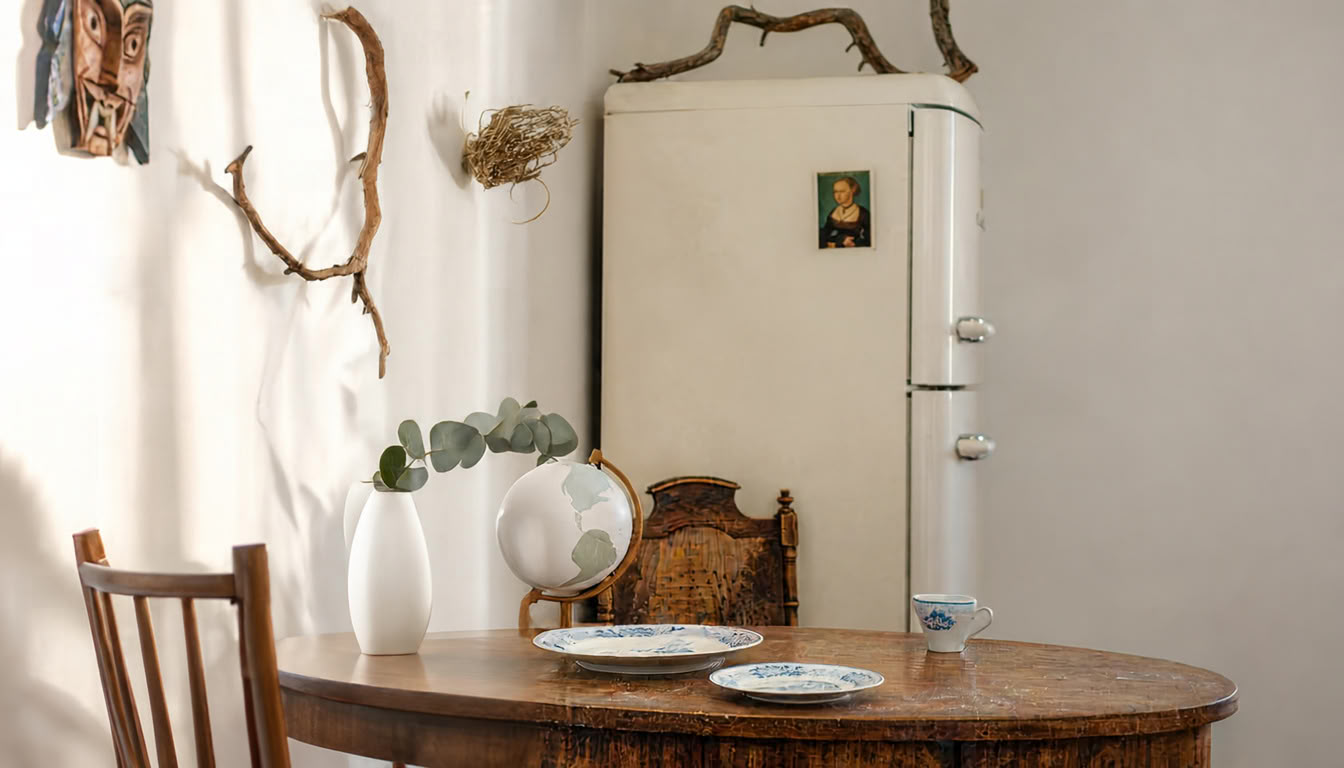}}%
\end{picture}
\endgroup

%% file: figures/appendix_visuals/sequences.tex
\begingroup\setlength{\unitlength}{\dimexpr\linewidth/1000\relax}
\begin{picture}(1000,1109.8462)
\put(0,0){\includegraphics[scale=\platescale]{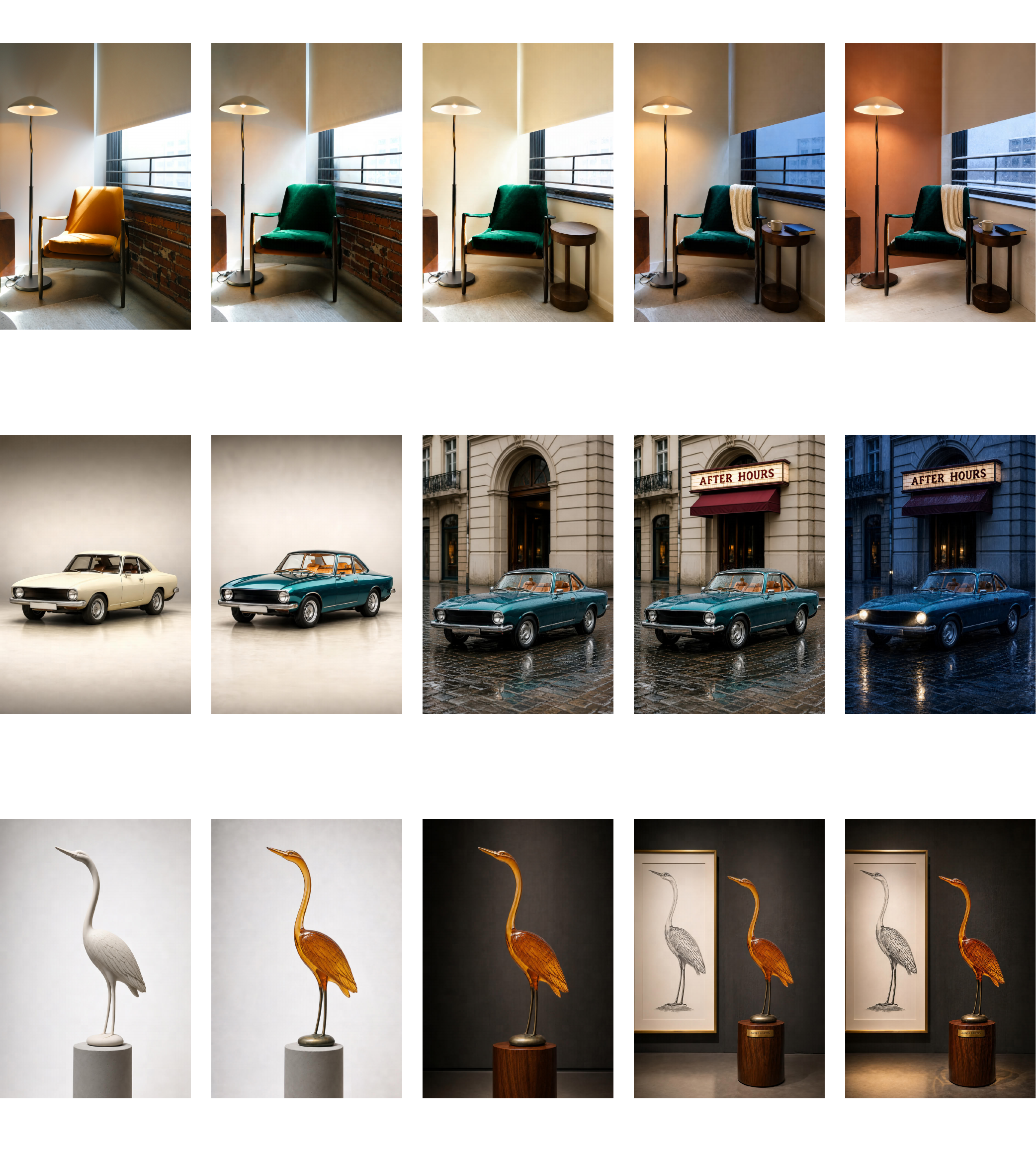}}%
\put(0.0000,1109.8462){\makebox(0,0)[lt]{\fontsize{8.2}{9.2}\selectfont \textbf{(a) A reading corner}}}%
\put(0.0000,1086.8462){\makebox(0,0)[lt]{\fontsize{7.4}{8.4}\selectfont Input}}%
\put(204.0000,1086.8462){\makebox(0,0)[lt]{\fontsize{7.4}{8.4}\selectfont Edit 1}}%
\put(408.0000,1086.8462){\makebox(0,0)[lt]{\fontsize{7.4}{8.4}\selectfont Edit 2}}%
\put(612.0000,1086.8462){\makebox(0,0)[lt]{\fontsize{7.4}{8.4}\selectfont Edit 3}}%
\put(816.0000,1086.8462){\makebox(0,0)[lt]{\fontsize{7.4}{8.4}\selectfont Edit 4}}%
\put(186.0000,929.8462){\makebox(0,0)[lt]{\fontsize{7.2}{8.2}\selectfont $\rightarrow$}}%
\put(390.0000,929.8462){\makebox(0,0)[lt]{\fontsize{7.2}{8.2}\selectfont $\rightarrow$}}%
\put(594.0000,929.8462){\makebox(0,0)[lt]{\fontsize{7.2}{8.2}\selectfont $\rightarrow$}}%
\put(798.0000,929.8462){\makebox(0,0)[lt]{\fontsize{7.2}{8.2}\selectfont $\rightarrow$}}%
\put(0.0000,782.8462){\makebox(0,0)[lt]{\fontsize{7.3}{8.3}\selectfont 1. Emerald velvet upholstery.   2. Ivory walls and a walnut side table.}}%
\put(0.0000,764.8462){\makebox(0,0)[lt]{\fontsize{7.3}{8.3}\selectfont 3. Cup, book, throw, and dusk lighting.   4. Terracotta walls and winter light.}}%
\put(0.0000,731.8462){\makebox(0,0)[lt]{\fontsize{8.2}{9.2}\selectfont \textbf{(b) A vintage coupe}}}%
\put(0.0000,708.8462){\makebox(0,0)[lt]{\fontsize{7.4}{8.4}\selectfont Input}}%
\put(204.0000,708.8462){\makebox(0,0)[lt]{\fontsize{7.4}{8.4}\selectfont Edit 1}}%
\put(408.0000,708.8462){\makebox(0,0)[lt]{\fontsize{7.4}{8.4}\selectfont Edit 2}}%
\put(612.0000,708.8462){\makebox(0,0)[lt]{\fontsize{7.4}{8.4}\selectfont Edit 3}}%
\put(816.0000,708.8462){\makebox(0,0)[lt]{\fontsize{7.4}{8.4}\selectfont Edit 4}}%
\put(186.0000,555.3846){\makebox(0,0)[lt]{\fontsize{7.2}{8.2}\selectfont $\rightarrow$}}%
\put(390.0000,555.3846){\makebox(0,0)[lt]{\fontsize{7.2}{8.2}\selectfont $\rightarrow$}}%
\put(594.0000,555.3846){\makebox(0,0)[lt]{\fontsize{7.2}{8.2}\selectfont $\rightarrow$}}%
\put(798.0000,555.3846){\makebox(0,0)[lt]{\fontsize{7.2}{8.2}\selectfont $\rightarrow$}}%
\put(0.0000,411.9231){\makebox(0,0)[lt]{\fontsize{7.3}{8.3}\selectfont 1. Teal paint and cognac leather.   2. Wet cobblestones outside a cinema.}}%
\put(0.0000,393.9231){\makebox(0,0)[lt]{\fontsize{7.3}{8.3}\selectfont 3. An AFTER HOURS marquee.   4. Blue-hour rain, headlights, and reflections.}}%
\put(0.0000,360.9231){\makebox(0,0)[lt]{\fontsize{8.2}{9.2}\selectfont \textbf{(c) A gallery sculpture}}}%
\put(0.0000,337.9231){\makebox(0,0)[lt]{\fontsize{7.4}{8.4}\selectfont Input}}%
\put(204.0000,337.9231){\makebox(0,0)[lt]{\fontsize{7.4}{8.4}\selectfont Edit 1}}%
\put(408.0000,337.9231){\makebox(0,0)[lt]{\fontsize{7.4}{8.4}\selectfont Edit 2}}%
\put(612.0000,337.9231){\makebox(0,0)[lt]{\fontsize{7.4}{8.4}\selectfont Edit 3}}%
\put(816.0000,337.9231){\makebox(0,0)[lt]{\fontsize{7.4}{8.4}\selectfont Edit 4}}%
\put(186.0000,184.4615){\makebox(0,0)[lt]{\fontsize{7.2}{8.2}\selectfont $\rightarrow$}}%
\put(390.0000,184.4615){\makebox(0,0)[lt]{\fontsize{7.2}{8.2}\selectfont $\rightarrow$}}%
\put(594.0000,184.4615){\makebox(0,0)[lt]{\fontsize{7.2}{8.2}\selectfont $\rightarrow$}}%
\put(798.0000,184.4615){\makebox(0,0)[lt]{\fontsize{7.2}{8.2}\selectfont $\rightarrow$}}%
\put(0.0000,41.0000){\makebox(0,0)[lt]{\fontsize{7.3}{8.3}\selectfont 1. Amber glass and bronze.   2. A walnut pedestal and charcoal wall.}}%
\put(0.0000,23.0000){\makebox(0,0)[lt]{\fontsize{7.3}{8.3}\selectfont 3. A framed study and plaque.   4. A warm spotlight and transmitted light.}}%
\end{picture}
\endgroup